\documentclass[journal]{IEEEtran}

\usepackage{graphicx}
\usepackage{cite}
\usepackage[T1]{fontenc}
\usepackage{xcolor}

\ifCLASSINFOpdf
\else
\fi
\usepackage{url}
\usepackage[colorlinks=true,linkcolor=blue,citecolor=blue,urlcolor=blue]{hyperref}
\newtheorem{definition}{Definition}[section]

\makeatletter
\def\subsubsection{\@startsection{subsubsection}{3}{\parindent}{0ex plus 0.1ex minus 0.1ex}{0ex}{\normalfont\normalsize\bfseries\itshape}}
\makeatother
\begin{document}
\bstctlcite{compactNoDash}
%
\title{Team Agents for Multi-User Collaboration:\\ Coordination Mechanisms and Governance}

%
%
%


\author{
\IEEEauthorblockN{
\textbf{Lingfei~Ren$^\dagger$, Jianxing~Liu$^\dagger$, Wan~Huang$^\dagger$, Siqi~Meng$^\dagger$, Yilin~Xiao$^{\dagger\ddagger}$} \\
\textbf{Yu~Liu, Lihong~Wang, Xixi~Rao, Xiangkun~Wang, Chaofan~Pan, Xuemei~Cao} \\
\textbf{Chuang~Zhou, Junnan~Dong, Shengyuan~Chen, Qinggang~Zhang, Xiao~Huang, Xin~Yang$^\ddagger$ }\\
\thanks{$\dagger$Equal contribution.}
\thanks{$\ddagger$Corresponding authors: Yilin Xiao and Xin Yang.}
\thanks{Jianxing Liu, Wan Huang, Siqi Meng, Yu Liu, Lihong Wang, Xixi Rao, Xiangkun Wang, Chaofan Pan, Xuemei Cao, Xin Yang, and Lingfei Ren are with the School of Computing and Artificial Intelligence, Southwestern University of Finance and Economics, China (e-mail: \{226085400031, 226081200005, 226085400041, 226085400015, 225085400033, 225085400009, 1250701Z1002, 1230701z1005, 1230701z1003\}@smail.swufe.edu.cn, \{yangxin, renlf\}@swufe.edu.cn).}
\thanks{Yilin Xiao, Chuang Zhou, Shengyuan Chen, and Xiao Huang are with The Hong Kong Polytechnic University, Hong Kong SAR, China (e-mail: \{yilin.xiao, chuang-qqzj.zhou\}@connect.polyu.hk, \{sheng-yuan.chen, xiao.huang\}@polyu.edu.hk).}
\thanks{Junnan Dong is with the Tencent YouTu Lab, Shanghai, China (e-mail: hansonjdong@tencent.com).}
\thanks{Qinggang Zhang is with the School of Artificial Intelligence, Jilin University, Changchun, China (e-mail: qinggangzhang@jlu.edu.cn).}
}}

\maketitle

\begin{abstract}
Large language model (LLM) agents fall short in group workflows because single-user designs overlook distributed knowledge, diverging goals, and asymmetric decision authority. Team agents use one or more software agents to help interdependent human members coordinate information, shared state, and joint action. Yet adding agents does not guarantee better teamwork: without cross-stage governance, they can lose attribution and approval status, leak private context across channels, and shift checking and repair onto humans. Prior surveys examine group interaction, agent communication, multi-principal authority, and privacy separately, rarely tracing cross-stage transitions or evaluation boundaries. This survey makes three contributions. First, we formalize the multi-user setting, team agent, and team-agent task. We distinguish the number of human users from the number of software agents and organize the literature around six themes. Second, we compare mechanisms for information sharing, team memory, requirement processing and task planning, collaborative execution, privacy and permission governance, and result verification and feedback reuse. We distinguish evidence from real teams, single-human studies, simulated multi-user settings, and pure-agent benchmarks, and catalog selected code and data resources. Third, we examine how locally successful mechanisms can fail across stages and outline open problems in decision-state tracking, permission continuity, commitment stability under replanning, and joint human--machine cost evaluation. This synthesis provides a basis for designing, governing, and evaluating team agents. All the related resources, including research papers, open-source data, and projects, are collected for the community in \textcolor{blue}{\url{https://github.com/hw082/awesome-team-agents}}.
\end{abstract}

\begin{IEEEkeywords}
Multi-user collaboration, team agents, human--AI collaboration, collaborative systems, LLM agents.
\end{IEEEkeywords}

\section{Introduction}
\label{sec:introduction}

\IEEEPARstart{L}{arge} language model (LLM) agents are being studied as participants in group conversation and coordinators of work involving several people~\cite{yeo2026group,yang2026multiuserlargelanguagemodel}. For example, the Multi-User Chat Assistant (MUCA) tracks discussion topics and summarizes members' contributions to support group conversation~\cite{mao2024multi}. A response can help its requester yet omit a colleague's constraint, disclose private context, or initiate work that requires someone else's agreement. Agent design and evaluation must therefore account for who has information and who can authorize action. 

Supporting multi-user teamwork raises three challenges beyond single-user assistance. (i) \textbf{Distributed knowledge and unconfirmed commitments}: Group discussions can favor already shared information over knowledge held by individual members~\cite{stasser1985pooling}. An assistant that summarizes only what has already been discussed may therefore miss the one constraint that would change the team's decision. Grounding concerns the interaction through which people establish sufficient mutual understanding for their current purposes~\cite{clark1991grounding}, and team cognition directs attention to coordination as it unfolds between participants~\cite{cooke2013interactive}. Even when a relevant fact has surfaced, the agent still needs to distinguish a member's suggestion from a binding commitment~\cite{grosz1996sharedplans}. (ii) \textbf{Asymmetric privacy and decision authority}: Members differ in disclosure permissions and decision authority~\cite{yang2026multiuserlargelanguagemodel}. Even participation prompts can be public or private~\cite{do2022should}. A helpful reply to one member can leak restricted context through summaries or internal agent channels~\cite{Yagoubi_2026}. (iii) \textbf{Evaluating gains across stages}: In group discussion, LLM facilitation increased coverage of predefined facts without a significant improvement in optimal solution selection~\cite{alsobay2026bringing}. Interface design also shapes how members divide editing and checking work~\cite{chen2025meetmap}, and fewer large-model calls can coexist with higher end-to-end latency~\cite{shen2026groupgpttokenefficientprivacypreservingagentic}.

Consider a project team revising a delivery date. One member can explain privately why the proposed date is infeasible, another must approve any change, and a third needs the confirmed date to schedule dependent work. We use the term team agent for a system in which one or more software agents help human members solve such an interdependent problem. 

\begin{figure*}[!t]
  \centering
  \includegraphics[width=\textwidth]{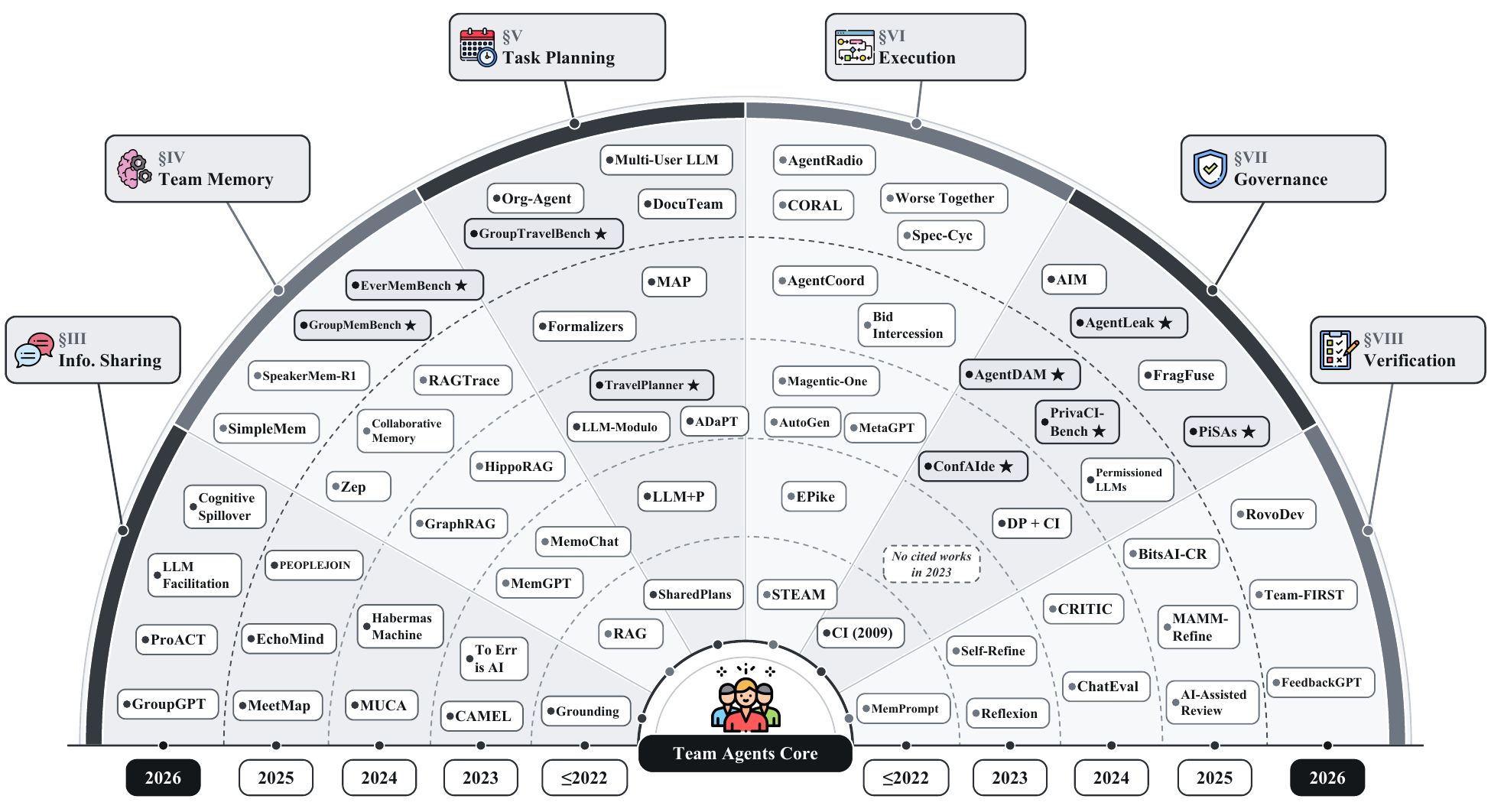}
  \caption{Representative works across the six themes are arranged by publication year, from the center outward ($\le 2022$ to 2026); stars ($\star$) mark benchmarks.}
  \label{fig:evolution-landscape}
\end{figure*}

Existing systems address different parts of this problem. The Habermas Machine uses members' critiques to revise a candidate group statement~\cite{tessler2024ai}, while MeetMap studies how people organize and revise AI-generated representations of a discussion~\cite{chen2025meetmap}. Recent 2025--2026 studies further target multi-user memory with access control and organizational roles~\cite{rezazadeh2025collaborative,zhuang2026org}, as well as group travel planning~\cite{cheng2026grouptravelbenchbenchmarkingllmagents}, proactive intervention~\cite{yang2026proact}, and document revision with multiple agents~\cite{lee2026docuteam}. Complementary work examines runtime privacy control, multi-user preference checking, and collaborative review~\cite{shen2026groupgpttokenefficientprivacypreservingagentic,johnson2026aimprivacyawareinteroperablememory,Lee_2025,tantithamthavorn2026rovodev}. At the level of software coordination, MetaGPT uses shared artifacts and role-based subscriptions to support handoffs~\cite{hong2024metagpt}. These efforts span separate research communities and evaluate different outcomes; Fig.~\ref{fig:evolution-landscape} maps representative works across the six themes through 2026.

Existing surveys and problem formulations address parts of this space from separate perspectives: group conversational-agent reviews organize interaction designs~\cite{yeo2026group}, communication-centered surveys analyze agent-to-agent coordination~\cite{yan2025beyond}, multi-user formulations model conflicting principals and authority~\cite{yang2026multiuserlargelanguagemodel}, and data-centric privacy reviews highlight compositional and cross-session risks~\cite{lahjouji2026agentsknowmuchdatacentric}. Planning surveys examine how LLMs translate requirements into formal specifications~\cite{tantakoun2025formalizers}. Across these perspectives, an unresolved question is how a member's proposal becomes an authorized team commitment. We therefore trace how attribution and approval survive the transition from discussion to execution, how permissions constrain handoffs, and which team-outcome claims rest on studies with multiple human participants.

We include single-user and multi-agent studies when they inform mechanisms relevant to multi-user collaboration. Pretraining and standalone single-agent problem solving remain outside our primary scope. Our contributions are threefold:
\begin{itemize}
\item We formalize the multi-user setting, team agent, and team-agent task, separating human-member count from software-agent count, and organize team-agent research into six collaborative themes (Section~\ref{sec:six-themes}).
\item We compare mechanisms across all six themes while separating real human teams, single-human studies, simulated multi-user settings, and pure-agent benchmarks so computational gains are not conflated with member understanding, workload, or acceptance (Sections~\ref{sec:sharing}--\ref{sec:f-results-verification}; summarized in Table~\ref{tab:core-evidence}), alongside selected code and data resources and a cross-theme mechanism comparison (Appendices~\ref{app:open-source-resources} and~\ref{app:mechanism-comparison}).
\item We analyze why locally accurate components fail across stages and pose testable questions on tracking decision status, permission continuity, commitment stability, and measuring human and machine effort (Section~\ref{sec:open-challenges}).
\end{itemize}

\section{Core Definitions and Overview}
\label{sec:six-themes}
\subsection{Core Definitions}

\begin{definition}[Multi-User Setting]
Let $U=\{u_1,\ldots,u_m\}$ denote the human users in a shared context, with $m\geq 2$. Let $D\subseteq U\times U$ contain the pairs of distinct users $(u_i,u_j)$ for which a contribution or decision by $u_i$ can affect $u_j$'s options or outcomes. We study settings with $D\neq\emptyset$. Users may differ in knowledge, preferences, roles, and authority.
\end{definition}

\begin{definition}[Team Agent]
A team agent is a system of software agents $\mathcal{A}=\{a_1,\ldots,a_k\}$ that helps users in $U$ solve an interdependent problem. It may use one shared agent ($k=1$) or multiple cooperating or per-user agents ($k>1$).
\end{definition}

\begin{definition}[Team-Agent Task]
Let $U_T\subseteq U$ denote the users whose contributions are required for task $T$. A team-agent task requires $|U_T|\geq 2$ and at least one dependency $(u_i,u_j)\in D$ between members of $U_T$ arising from $T$. The system $\mathcal{A}$ helps them reach a joint decision or produce a shared deliverable, even when preferences differ.
\end{definition}
\subsection{Overview}

\begin{figure*}[!t]
  \centering
  \includegraphics[width=\textwidth]{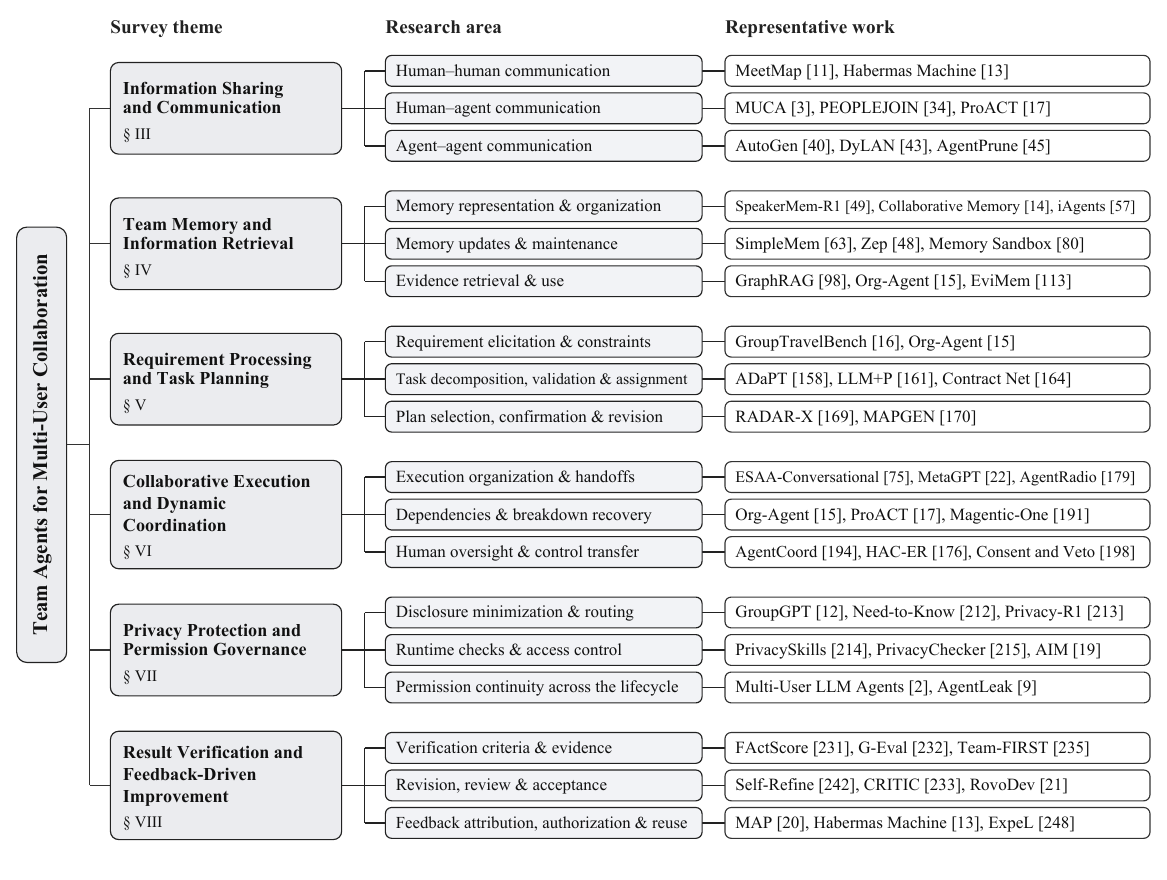}
  \caption{Taxonomy of team agents for multi-user collaboration, organized around the six themes of this survey.}
  \label{fig:team-agent-taxonomy}
\end{figure*}

Fig.~\ref{fig:team-agent-taxonomy} summarizes the six collaborative themes covered in this survey. The first four themes trace the workflow of interdependent teamwork, whereas privacy governance and result verification cut across all stages. Across these themes, we ask whose information shapes a decision, who can authorize or revise it, and who bears the cost of checking the outcome.

\begin{itemize}
\item Section~\ref{sec:sharing} covers human--human, human--agent, and agent--agent information sharing, focusing on elicitation, routing, and grounding.
\item Section~\ref{sec:team-memory} reviews memory and retrieval: structuring, updating, and separating records from obsolete states.
\item Section~\ref{sec:requirements-planning} turns to requirement processing and task planning, from member preferences and constraints to candidate plans and confirmed commitments.
\item Section~\ref{sec:d-execution} examines collaborative execution and dynamic coordination, including task handoffs, dependency tracking, conflict handling, and runtime repair.
\item Section~\ref{sec:privacy-governance} analyzes privacy and permission governance, testing whether audience limits and delegated authority hold across storage, handoffs, and tool use.
\item Section~\ref{sec:f-results-verification} covers result verification and feedback-driven improvement, from collaborative review and iterative correction to team-level feedback reuse.
\end{itemize}

Section~\ref{sec:open-challenges} discusses Table~\ref{tab:core-evidence} and open challenges, and Section~\ref{sec:conclusion} concludes. Appendices~\ref{app:open-source-resources} and~\ref{app:mechanism-comparison} list open resources and compare representative mechanisms.

\section{Information Sharing and Communication Mechanisms in Teams}
\label{sec:sharing}

\begin{figure}[!t]
\centering
\includegraphics[width=\columnwidth]{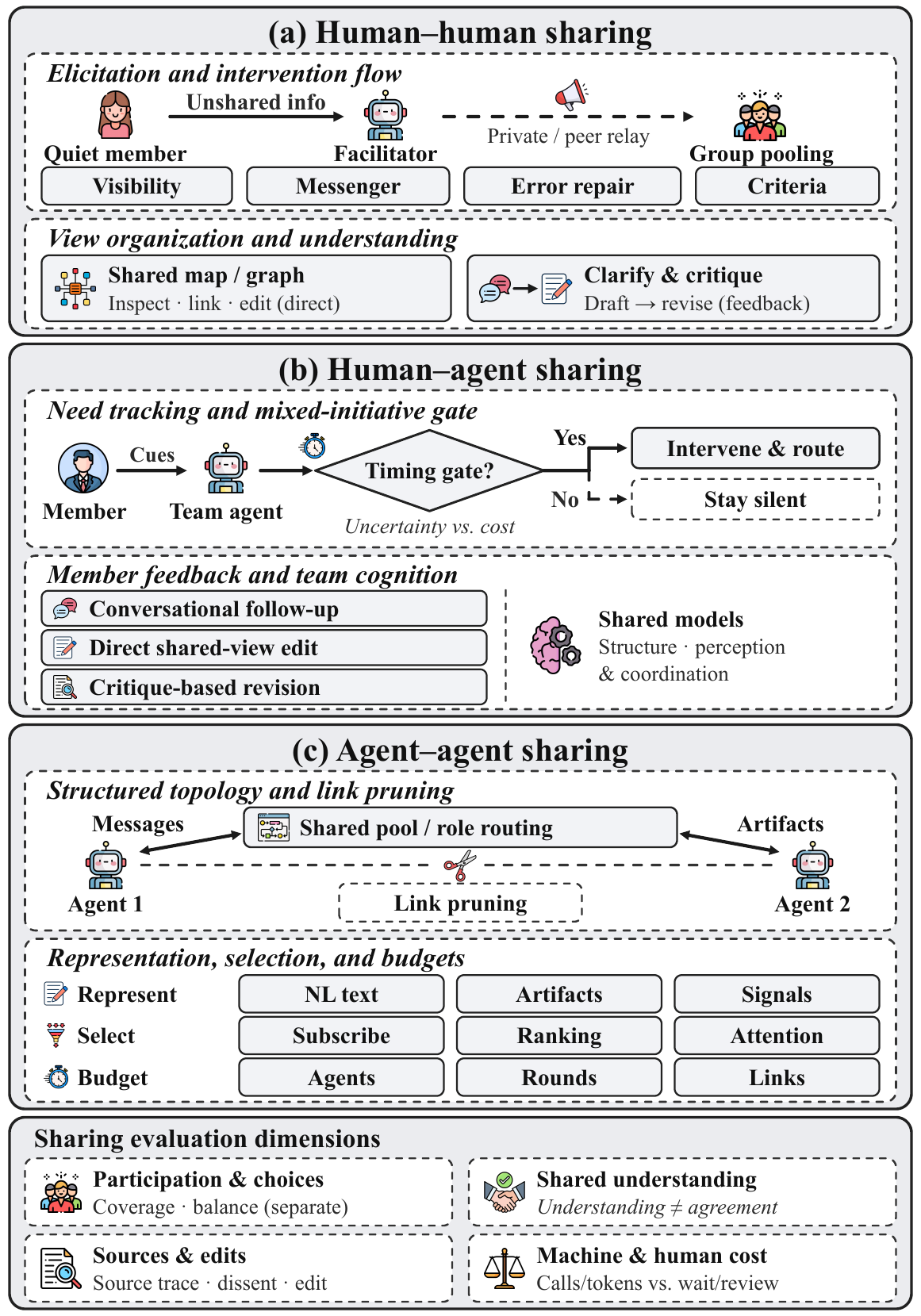}
\caption{Communication relationships and mechanisms for information sharing in teams. Panels (a)--(c) summarize interaction flows and key aspects across human--human, human--agent, and agent--agent sharing; the bottom bar lists sharing evaluation dimensions.}
\label{fig:relations}
\end{figure}

Information sharing concerns how distributed team knowledge,
views, and intentions reach recipients and become usable.
Group discussions favor shared and preference-consistent
information, often leaving unique information
underrepresented~\cite{stasser1985pooling}.
Agents can help elicit, route, and clarify this information.
Grounding requires evidence of understanding appropriate
to the communication goal~\cite{clark1991grounding}.
We distinguish information entering discussion, member
understanding, opinion convergence, and task improvement,
alongside communication costs and content retention.
For task $T$, we represent observed communication by a directed graph \begin{equation} \mathcal{G}_T=(\mathcal{V},\mathcal{E}_T),\quad \mathcal{V}=U\cup\mathcal{A},\quad \mathcal{E}_T\subseteq\mathcal{V}\times\mathcal{V}, \label{eq:sharing-graph} \end{equation} where an edge $(x,y)\in\mathcal{E}_T$ records at least one message from $x$ to $y$. Endpoint types distinguish the three relationships in Fig.~\ref{fig:relations}. A dependency $(u_i,u_j)\in D$ can exist without a direct edge if an agent relays the information.
Prior surveys cover group interaction and LLM agent
communication~\cite{yeo2026group,yan2025beyond}.

\subsection{Information Sharing Among Humans}
\label{sec:sharing-hh}

Facilitators elicit input, route prompts, and organize views. 

\subsubsection{Information Elicitation and Participation Opportunities}

Questions and prompts elicit unshared information. LLM facilitation increased predefined fact coverage over no facilitation without significantly improving optimal solution selection~\cite{alsobay2026bringing}. GroupfeedBot managed discussion time, prompted quiet members,
and presented extracted keywords as hashtags.
In a preliminary comparison, its group used more unique lexical morphemes than the basic-chatbot group. This measure approximates discussion breadth and does not directly quantify how much unique information was shared~\cite{kim2020bot}.
Targeted invitations address language barriers or low participation. Automated invitations increased non-native speakers' word share but raised concerns about interruption fairness~\cite{li2023improving}. DebateBot improved contribution distribution and perceived communication fairness. Total message volume showed no statistically significant change~\cite{kim2021moderator}.

\subsubsection{Recipients and Intervention Methods}

Intervention design separates where a prompt appears, whom it addresses, and who delivers it. Private reminders supported low contributors, while peer-relayed reminders were perceived as less disruptive and embarrassing than direct agent reminders~\cite{do2022should}. 
To Err is AI examines false-positive and false-negative detections of low contribution. Without repair, false positives yielded higher quality-weighted participation but lower agent acceptance and poorer discussion experiences than false negatives; qualitative accounts linked increased contributions to pressure. Evidence that repair moderated these effects remained inconclusive, with the corresponding interaction tests not reaching conventional significance~\cite{do2023err}. 
Explaining intervention criteria and changing those criteria are also different mechanisms. Algorithm explanations improved self-rated understanding of detection criteria over accuracy disclosure and simulated sensitivity adjustment, though not significantly over baseline. Because that interface left the algorithm unchanged, it separated interface controls from actual detection control~\cite{do2023inform}.

\subsubsection{Organizing Views and Supporting Mutual Understanding}

One clarification approach combines speech recognition, word frequency, and fixed question templates. The condition targeting difficult words with fluent, polite questions increased non-native speakers' active participation relative to the low-level condition (targeting simpler words with less fluent questions) and the no-agent condition. This comparison varies word difficulty and question formulation together, without isolating either factor. Non-native speakers' self-rated understanding rose from before to after high-level interruptions. Final ratings did not differ significantly across conditions~\cite{duan2021bridging}.

Shared representations make selected discussion content available for inspection and revision, but differ in who organizes it. EchoMind uses a facilitator-maintained graph; in excerpt checks, its generated positions covered 49 of 52 annotated key points, with some omissions and misinterpretations~\cite{chen2025echomind}. The MeetMap study compared AI-generated nodes linked by people with AI-generated maps edited by people: the former prompted more creation and linking, while the latter prompted more revision, review, and source checking, without a significant difference in overall task load~\cite{chen2025meetmap}. Automation redistributes human work; the interface determines who can inspect and revise the representation.

The Habermas Machine selected candidate statements using predicted member preferences and revised them using member critiques. Members preferred revised statements; separate text analyses suggested greater representation of minority positions. The AI--human comparison did not isolate revision effects because feedback procedures differed. AI mediation reduced disagreement more than unmediated opinion exposure, although exploratory findings suggested that convergence need not be AI-specific~\cite{tessler2024ai}. Unlike direct editing of a shared map, this mechanism gives members control through feedback while leaving exact wording changes to the model.

\subsection{Information Sharing Between Humans and Agents}
\label{sec:sharing-ha}

Here we examine initiative, feedback, and team cognition.

\subsubsection{Identifying Information Needs and Interaction Initiative}

Mixed-initiative interaction weighs uncertainty about intent, action benefits, and interruption costs~\cite{horvitz1999principles}. 
MUCA combines topic tracking, member summaries, and strategy arbitration. In a counterbalanced comparison involving two four-person groups, MUCA received higher conciseness and usefulness ratings, although some participants reported insufficient intervention~\cite{mao2024multi}.
GroupGPT gates large-model responses with a local small model, reducing large-model calls. Its complete system, including privacy rewriting and multimodal processing, had higher latency than the LLM-only baseline~\cite{shen2026groupgpttokenefficientprivacypreservingagentic}.
When information is distributed across members, PEOPLEJOIN evaluates how agents decide whom to ask and what to ask. In PEOPLEJOIN-QA with GPT-4-Turbo, Reactive achieved higher answer-matching scores with fewer messages than MessageAllOnce, which asks each person the user's original question once. Overly specific questions sometimes led simulated collaborators to misjudge relevance~\cite{jhamtani2025llm}.
ProACT diagnoses coordination breakdowns before choosing silence or intervention and routing to relevant skills. Offline evaluations across backbone models found more appropriate interventions than direct answering~\cite{yang2026proact}. 
An intervention can be well timed yet fail to elicit relevant information. Evaluating initiative therefore requires examining both when an agent intervenes and whether its intervention resolves the information need at an acceptable cost to members.

\subsubsection{Information Presentation and Member Feedback}

A scripted Wizard-of-Oz (WoZ) experiment compared augmenting team memory (ATM) with changes in intra- and extra-team information (IET). IET directly supplied information for resolving disruptions and resolved them more effectively. ATM prompted members to find and exchange information, yielding more action coordination communication and higher perceived situation awareness than IET~\cite{schelble2026should}.
PEOPLEJOIN, MeetMap, and the Habermas Machine illustrate three feedback modes~\cite{jhamtani2025llm,chen2025meetmap,tessler2024ai}. Members can clarify missing information in follow-up dialogue, edit one detail directly, or check how the model interprets their critique when revising a draft.

\subsubsection{Human--Agent Communication and Team Cognition}

Grounding concerns mutual understanding; team cognition also includes task and role knowledge and interactive coordination~\cite{clark1991grounding,cooke2013interactive}.
Structural similarity of human members' mental models did not differ significantly between all-human and two-human/one-agent teams. Within mixed teams, members rated team cognition with their agent teammate lower than with their human teammate~\cite{schelble2022let}. In a team problem-solving task, scheduled voice prompts shifted subsequent discussion toward the task objects they mentioned~\cite{riedl2026cognitive}.
As measures of shared mental models vary~\cite{andrews2023role}, we distinguish structural similarity, subjective perceptions, and interaction measures.

\subsection{Information Sharing Among Agents}
\label{sec:sharing-aa}

Specialized agents in a team assistant or agents serving different members may exchange messages, artifacts, and learned signals. These studies illustrate communication mechanisms but offer no direct evidence of benefits to human teams.

\subsubsection{Message Representation and Content Organization}

CAMEL organizes natural-language exchanges through role prompts, with reported role reversal and repetitive loops~\cite{li2023camel}. AutoGen uses message passing and automated replies to connect language, code, and execution feedback~\cite{wu2023autogen}.
MetaGPT distributes requirements and interface documents through a shared message pool and role subscriptions. ChatDev combines within-phase dialogue, extracted outputs for subsequent phases, and nested clarification~\cite{hong2024metagpt,qian2024chatdev}. Such artifacts support execution and handoffs, whereas discussion maps support human inspection and editing~\cite{chen2025echomind,chen2025meetmap}.
In reinforcement learning, DIAL passes gradients through communication channels during centralized training and constrained discrete messages during decentralized execution~\cite{foerster2016learning}. When learned signals are opaque, members need an interpretable record of the inputs behind decisions they must review or challenge.

\subsubsection{Communication Structure and Recipient Selection}

AutoGen provides configurable routing and turn taking~\cite{wu2023autogen}. The Dynamic LLM-Powered Agent Network (DyLAN) ranks responses to adjust participation and stops early when agent answers meet its agreement criterion~\cite{liu2023dynamic}.
MetaGPT filters messages by role subscriptions~\cite{hong2024metagpt}. Targeted Multi-Agent Communication (TarMAC) separates addressing signatures from content, using receiver queries and soft attention to aggregate relevant messages~\cite{das2019tarmac}. Subscriptions filter content, DyLAN selects participants, and TarMAC weights received information. In~(\ref{eq:sharing-graph}), downweighting a received message leaves its edge in $\mathcal{E}_T$ and does not imply bandwidth savings.

\subsubsection{Communication Budgets and Information Retention}

Budgets can be controlled through participation, rounds, or links. DyLAN combines participant selection and early stopping~\cite{liu2023dynamic}; AgentPrune removes within-round spatial and cross-round temporal links. With five GPT-4 agents in AutoGen on HumanEval, AgentPrune reduced input tokens and improved performance while increasing output tokens~\cite{zhang2025cut}.
Lower input-token counts alone cannot establish lower total communication cost. For team use, evaluation should also examine whether pruning preserves sources, minority views, and uncertainty, and how much verification members must perform.

\subsection{Evaluation Dimensions and Research Evidence}
\label{sec:sharing-eval}

Studies of team information sharing differ in who participates, how the assistant is implemented, and whether outcomes are assessed during interaction or through offline judging (Table~\ref{tab:core-evidence}).
\textbf{Participation, fact coverage, and decision performance} should be measured separately, alongside participation balance and member experience~\cite{alsobay2026bringing,li2023improving,do2023err}.
Comprehension tests and self-reports should identify their target: discussion content or algorithmic criteria. Mental-model similarity measures structure, statement preference measures acceptance, and pre--post stance comparisons measure opinion change~\cite{duan2021bridging,do2023inform,schelble2022let,tessler2024ai}.
Automation can shift creation work toward review without a significant reduction in overall task load. Evaluation should consider editing rights and whether checking sources results in corrections to the shared representation~\cite{chen2025echomind,chen2025meetmap}.
GroupGPT's token savings were extrapolated from logs; full-system latency exceeded the LLM-only baseline~\cite{shen2026groupgpttokenefficientprivacypreservingagentic}. Call counts, input/output tokens, and latency should be judged with human waiting, comprehension, and verification effort~\cite{liu2023dynamic,zhang2025cut}.

 These mechanisms can also be examined along an illustrative cross-relationship path, from a member's contribution through agent reformulation and inter-agent routing or compression to presentation to another member. Future studies could follow this path to test what is selected across transitions and which reasons and uncertainties survive reformulation. They could also examine whether recipients can trace claims to their sources and request clarification or correct errors introduced during reformulation or relay.

\section{Team Memory and Information Retrieval}
\label{sec:team-memory}

\begin{figure}[!t]
\centering
\includegraphics[width=\columnwidth]{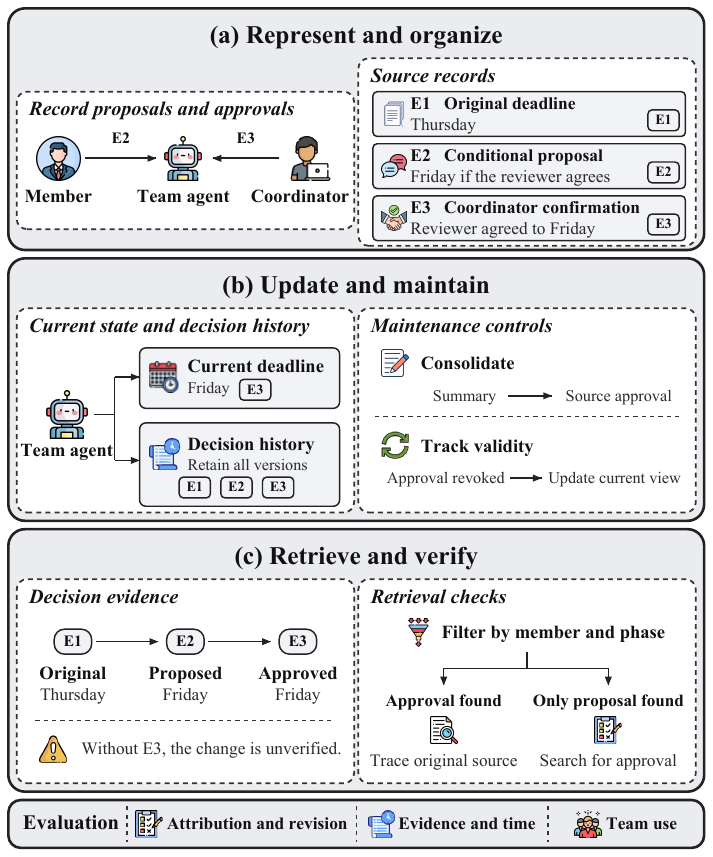}
\caption{How a team decision becomes retrievable. Panels (a)--(c) trace source records E1 (original deadline), E2 (conditional proposal), and E3 (confirmation) across representation, maintenance, and evidence-backed retrieval; the bottom bar lists evaluation dimensions.}\label{fig:b-memory-lifecycle}
\end{figure}

Team memory retains information that members and their agents can consult and revise across interactions and stages of joint work. It includes individual contributions, shared resources, decisions and their rationale, and task state. A new member looking up a report deadline may find the original date, a proposed extension, and the formal approval. Answering when the report is due requires identifying the decision still in effect. Tracing how the new deadline was confirmed also requires connecting the proposal to the approval. We compare recording units, update rules, and retrieval methods in terms of attribution, decision status, and traceable evidence. General memory and retrieval studies inform the mechanism
comparisons; multi-party benchmarks and team studies provide
evidence about collaborative use. Fig.~\ref{fig:b-memory-lifecycle} illustrates the path
from source records to an evidence-backed answer.
\subsection{Representing and Organizing Team Memory}

\subsubsection{\textbf{Choosing the Unit of Memory}}
Suppose a member says, \textquotedblleft If the reviewer agrees, let us make it Friday.\textquotedblright\ The transcript preserves the speaker, wording, and condition. To determine when the extension was proposed or approved, Chronos extracts events with time ranges and retains the original dialogue turns~\cite{sen2026chronos}. Amory assembles temporally or logically related fragments into narratives that preserve the course of the discussion~\cite{zhou2026amory}. For frequent deadline queries, the system can maintain a current value from confirmation records. Zep illustrates how to represent changing facts through validity intervals~\cite{rasmussen2025zep}. A current-value record supports routine lookup, while source turns and event histories allow members to check how that value was established.

SpeakerMem-R1 stores personal records and group events in a derived track and links them to speaker-attributed original messages through source identifiers~\cite{zheng2026speakermem}. If Friday was entered prematurely, the original remark can establish the condition and a separate confirmation can establish approval. If only the proposal is found, the answer can mark approval as unverified. The paper's ablations examine both tracks in multi-party question answering. Whether members can use those links to correct the record remains a question for a study of actual use.
MemoChat groups material by theme~\cite{lu2023memochat}. For a specific condition, the structured facts in TRA (Title-Relations-Attributes) supply finer units~\cite{kim2026retrieval}. Dialogue segments retain the context needed to verify those details~\cite{elvir2017remembering}.

AgentSM represents prior or synthesized execution traces as structured programs to guide text-to-SQL reasoning~\cite{biswal2026agentsm}. Reusing a procedure depends on whether the original conditions still hold. Observations preserve experience and trajectory prompts retain operational cues~\cite{park2023generative,yang2025coarse}. SAMem instead uses state-specific reasoning thoughts as memory units, aligning retrieval with the \mbox{current decision context}~\cite{wang2026samem}.

\subsubsection{\textbf{Shared Views and Distributed Records}}
Shared memory can retain provenance at write time and construct a view based on visibility at read time. Collaborative Memory decides which fragments to expose through relationships among users, agents, and resources~\cite{rezazadeh2025collaborative}. Visibility and correctness require separate checks. The AIM multi-user memory study identifies a risk: users can create or alter public memories with factually incorrect information~\cite{johnson2026aimprivacyawareinteroperablememory}. In iAgents, two users' agents identify missing information and exchange clues from their respective memories~\cite{liu2024autonomous}.

Recipients need to distinguish the original contributor from the agent that forwarded a record and identify its task. Intrinsic Memory Agents illustrate how role-specific context can differentiate agents in a multi-agent system~\cite{yuen2025intrinsic}. MAPLE separates memory by agent function~\cite{piskala2026maple}. User, agent, and session scopes constrain access~\cite{alake2026oracle}. Memory as Asset considers reuse in terms of ownership and controlled sharing~\cite{pan2026memory}. The CareCall follow-up study illustrates why the current purpose and setting matter when reusing historical information~\cite{jo2024understanding}. Access shapes retrieval. Section~\ref{sec:privacy-governance} discusses access governance.

\subsection{Updating and Maintaining Team Memory}

\subsubsection{\textbf{Deciding When and What to Write}}
SimpleMem screens dialogue for new information and consolidates related entries~\cite{liu2026simplemem}. Reflexion turns task feedback into verbal reflections for later attempts~\cite{shinn2023reflexion}, an approach related to extracting experience from task trajectories~\cite{fu2024msi}. Adaptive memory distillation uses anticipated utility to select what to retain~\cite{ma2026deserves}. A rarely consulted approval can be the sole supporting record for a decision, so write criteria should also account for its source~and~status.

For team decisions, consolidation should preserve the link between a summary and the approval it reports. Rolling summaries integrate new turns into an existing account~\cite{wang2025recursively}, and staged consolidation can reduce duplication~\cite{fang2026lightmem}. Temporal hierarchies retain context at different time scales~\cite{li2026timem}. Agentic Memory learns when to store, summarize, or discard material~\cite{yu2026agentic}. An external memory architecture pairs dynamic retrieval with relevance-based pruning~\cite{shinwari2026memory}.

\subsubsection{\textbf{Changed Facts and Coexisting Views}}
In a virtual-patient experiment with predefined fact slots, overwriting yielded higher fact recall accuracy than appending with or without recency reranking~\cite{butts2026consistent}. Overwriting reduces competition from old values in current-state lookup. When readers also need last week's decision, Zep's bitemporal model separates when a fact applied from when it was recorded~\cite{rasmussen2025zep}. Version chains and provenance can help distinguish another member's preference from a revision that supersedes a team decision~\cite{banerjee2026apex,souza2025prov}.

Event sourcing reconstructs a handoff view from a log for retrospective inspection~\cite{dos2026esaa}. Maintaining a current view reduces replay for routine lookup, but revoking an approval requires updating derived records.
For a decision key \(k\) at time \(t\), let \(\mathcal{R}\) be the set of stored records. The current view is given by
\begin{equation}
V_t(k) = \{r \in \mathcal{R} : k_r=k,\ t\in I_r,\ s_r=\mathrm{approved}\},
\end{equation}
where \(k_r\), \(I_r\), and \(s_r\) are the decision key,
effective interval, and status of record \(r\).
If \(V_t(k)=\emptyset\), no stored record meets all three
conditions. If qualifying records conflict, the team must
resolve the discrepancy.
Incremental graph updates can maintain linked
records~\cite{qian2026evograph}, and a database perspective
treats consistency as a maintenance
problem~\cite{orogat2026agent}.

MemoryBank adjusts retention using time and
importance~\cite{zhong2024memorybank}.
Darwinian Memory prunes entries by utility~\cite{mi2026darwinian}. Lowering the priority of a proposal mislabeled as approved still leaves the content to be corrected. Memory Sandbox gives users a manual editing interface~\cite{huang2023memory}. AtomMem learns to perform read, write, and delete operations~\cite{huo2026atommem}. MACE updates adaptive memory graphs using feedback from multi-agent tasks~\cite{yang2026mace}.
Paged memory manages context in exchangeable blocks~\cite{packer2023memgpt}. Encoded histories also give models access to past information~\cite{wang2023augmenting}. After a deadline changes, can members correct the source record and identify summaries that still show the old date?

\subsection{Retrieving and Using Evidence}

\subsubsection{\textbf{Candidate Relevance and Record Validity}}
Lexical matching helps with an exact project identifier. The original retrieval-augmented generation (RAG) system's dense retriever illustrates semantic matching when a member describes a project differently~\cite{lewis2020retrieval}. Hybrid methods use both signals~\cite{mudunuri2026bounded}. MINT co-trains retrieval-augmented generation and generation-augmented retrieval, changing how candidates are produced~\cite{tang2025boosting}.
Personalized reranking adjusts candidate scores using the conversational context~\cite{dong2026apr}. A proposal and approved minutes can both be relevant. A ConvMemory v3-style check asks whether later records update or supersede a candidate~\cite{pan2026convmemoryv3}. The team application can then trace the formal approval and check its scope. Organizing records by constraint or commitment type can help locate material to verify~\cite{abeke2026beyond}.

Retrieval triggering concerns whether history is needed;
routing concerns how to search it.
A Self-RAG-style trigger can skip retrieval,
while controllable memory use addresses when to introduce
history~\cite{asai2024self,huang2026controllable}.
Once retrieval is needed, QA-GraphRAG adapts how it retrieves evidence from the graph~\cite{sheng2026qa}.
When context identifies the project, query rewriting and multi-aspect queries can add search cues~\cite{abbasiantaeb2026generating,mao2023large}. If an abbreviation still denotes two projects, the system can ask for clarification~\cite{kebir2026rac}. If the project is clear and the question contains several conditions, it can \mbox{decompose the question first}~\cite{liang2026goal}.

\subsubsection{\textbf{Tracing and Combining Evidence Across Sources}}
GraphRAG uses community summaries to synthesize themes across a collection~\cite{edge2024local}. Checking conditions attached to an approval calls for finer passages. RAPTOR's tree traversal searches within selected branches, whereas its collapsed-tree strategy ranks summaries and leaf nodes together. Its main experiments used the latter~\cite{sarthi2024raptor}. Other methods organize memory at several levels of granularity~\cite{xu2026single,ye2026h}. Hierarchical teacher memory and explicit structural paths offer additional ways to guide lookup~\cite{kim2026agent,liu2026semantic}. TM-RAG illustrates tree-mapped lookup in construction claim reports~\cite{zhu2026tm}.

Relevant candidates may still need filtering by member and project phase. In an Org-Agent case study, BM25 returned another member's decision from the same phase. Filtering by asker and phase recovered the target record. The system can also follow explicit links to responses or later decisions. With Qwen3-8B on GroupMemBench, overall accuracy was 40.40\% for Org-Agent and 34.36\% for BM25. A GPT-4o-mini ablation removed filtering, relation traversal, and execution-memory management together, measuring their combined effect~\cite{zhuang2026org}.

HippoRAG propagates from query entities in a graph~\cite{gutierrez2024hipporag}. E-mem uses multiple agents to reconstruct relevant episodic context~\cite{wang2026mem}. A-MEM links notes, and MAGMA organizes multiple relation types~\cite{xu2026mem,jiang2026magma}. Grouping records around an event constrains its scope, and structured access helps when the lookup location is known~\cite{wu2026gam,hu2026memory}. MIRROR uses speaker relations and dialogue context to retrieve personas~\cite{lee2025mirror}. Mixed-modal matching adds visual cues~\cite{zhang2026towards}.

When a proposal is available but approval is missing, EviMem illustrates how to assess the retrieved evidence and refine the search to target the gap~\cite{li2026evimem}. Missing-evidence detection offers a related approach in streaming dialogue summarization~\cite{min2026don}. AdaKG-RAG uses hypothesis verification to guide follow-up graph retrieval~\cite{yuan2026adakg}. A-RAG provides retrieval and reading interfaces at different granularities~\cite{du2026rag}. Chain-of-Memory supports revision using evidence chains~\cite{xu2026chain}. If follow-up fails to locate an approval, the answer can mark it as unverified.

Extracting passages or summarizing documents reduces the context supplied for generation~\cite{song2026aligning,jaddoa2026tsqa}. Verification requires access to the original material. OCR-Memory uses visual anchors to recover rendered historical text~\cite{li2026ocr}. Original multimodal messages, video frames, and drawing regions provide evidence specific to the medium~\cite{feng2026m2a,li2026visual,pollack2026colibri}.
Stable-RAG varies the order of a fixed candidate
set~\cite{zhang2026stable}. KGA-LM compares representation-level fusion with
prompt-based subgraph linearization~\cite{li2026kga}.
These studies highlight how evidence ordering and
representation can affect generation. MGPrompt integrates entity, relation, and subgraph knowledge~\cite{gong2026enhancing}, while MoRE-RAG combines results from multiple retrievers~\cite{xu2026more}.
Members' differing interpretations can be presented together with links to speaker-attributed remarks~\cite{sadowski2026rashomon,zheng2026speakermem}. If candidate evidence is unreliable, retrieval and aggregation can check their inputs~\cite{huang2026llm,tan2026rag}. If the generated text conflicts with the record, it can be checked~against~recorded~facts~\cite{saha2026knowledge}.

\subsection{Evaluation Dimensions and Research Evidence}

\subsubsection{\textbf{Attribution and Revision in Multi-Party Benchmarks}}
GroupMemBench uses synthetic multi-party dialogue and assigns each question to a specific asker, separating questions about a member's proposal from those about the team's decision. Hindsight scored 46.01\% overall and 17.76\% on knowledge updates. HippoRAG obtained the highest update score, 27.10\%. On user-implicit questions, A-MEM matched the dense baseline
at 46.94\%. The highest overall score did not coincide with the highest update score, so aggregate accuracy should be accompanied by \mbox{update and asker-specific results}~\cite{yang2026groupmembench}.

Long-dialogue benchmarks test whether assistants can recover relevant information from prior conversations~\cite{wu2024longmemeval,maharana2024evaluating}. Multi-session tasks test whether old records affect later actions~\cite{he2026memoryarena}. Cross-domain personalization and joint dialogue--document question answering supply further comparisons~\cite{zhang2026memorycd,xie2026memorydocdataset}. Multi-party evaluation also needs to check whether each member gets an applicable answer. Other benchmarks evaluate reward models for memory management~\cite{tang2026memoryrewardbench}, continuity~\cite{tanguturi2026atant}, and forgetting in dialogue and parametric memory~\cite{jia2025evaluating,gu2026forgetbench}. The history visible to a simulated user affects the cues in the question~\cite{mirzakhmedova2026simulated}.

\subsubsection{\textbf{Evidence Location and Temporal Reasoning}}
In EverMemBench, Gemini-3-Flash scored 26.51\% on multi-hop recall with full context and 88.37\% with gold evidence given directly. Its temporal reasoning score with gold evidence was 54.33\%~\cite{hu2026evaluating}. How evidence was supplied affected multi-hop performance, and temporal reasoning remained difficult with gold evidence. Attribution is a separate dimension~\cite{zheng2026speakermem}. This comparison cannot isolate the share of errors due to attribution~\cite{hu2026evaluating}. Conversational Gold uses human-annotated information nuggets to assess what a generated answer covers~\cite{abbasiantaeb2025conversational}. RAGTrace traces how retrieved evidence contributes to the answer~\cite{cheng2025ragtrace}. Query performance prediction has also been adapted to assess retrieval quality in relation to the relevance of the generated answer~\cite{sinha2026adaptive}.
Mem-Gallery tests visual and textual memory across sessions~\cite{bei2026mem}. Studies vary the roles of memory used in answering, while OP-Bench and HUSH-Bench examine over-personalization and sensitive history, respectively~\cite{wang2026memory,hu2026op,xu2026hushbenchmeasuringmemoryuseboundaries}.

\subsubsection{\textbf{Observed Team Use and Open Questions}}
In a week-long writing study with 30 participants in 14 groups, members reused agents and their outputs and tended to leave others' agent profiles alone~\cite{lehmann2026collaborative}. REMAP improves persona-consistent retrieval and response continuity with more selective memory updates~\cite{xu2026efficient}. As Table~\ref{tab:core-evidence} summarizes, three team outcomes still need direct observation: time spent verifying records, reliability of handoffs to newcomers, and how quickly corrections reach the views used by different members.
Representation preserves attribution, disagreement, and sources. Update rules distinguish coexisting views from superseded decisions. Retrieval selects evidence at a scope and granularity suited to the question. Evaluating real handoffs can test whether these mechanisms jointly reduce verification work and propagate corrections across the team.

\section{Requirement Processing and Task Planning}
\label{sec:requirements-planning}

\begin{figure}[!t]
  \centering
  \includegraphics[width=\columnwidth]{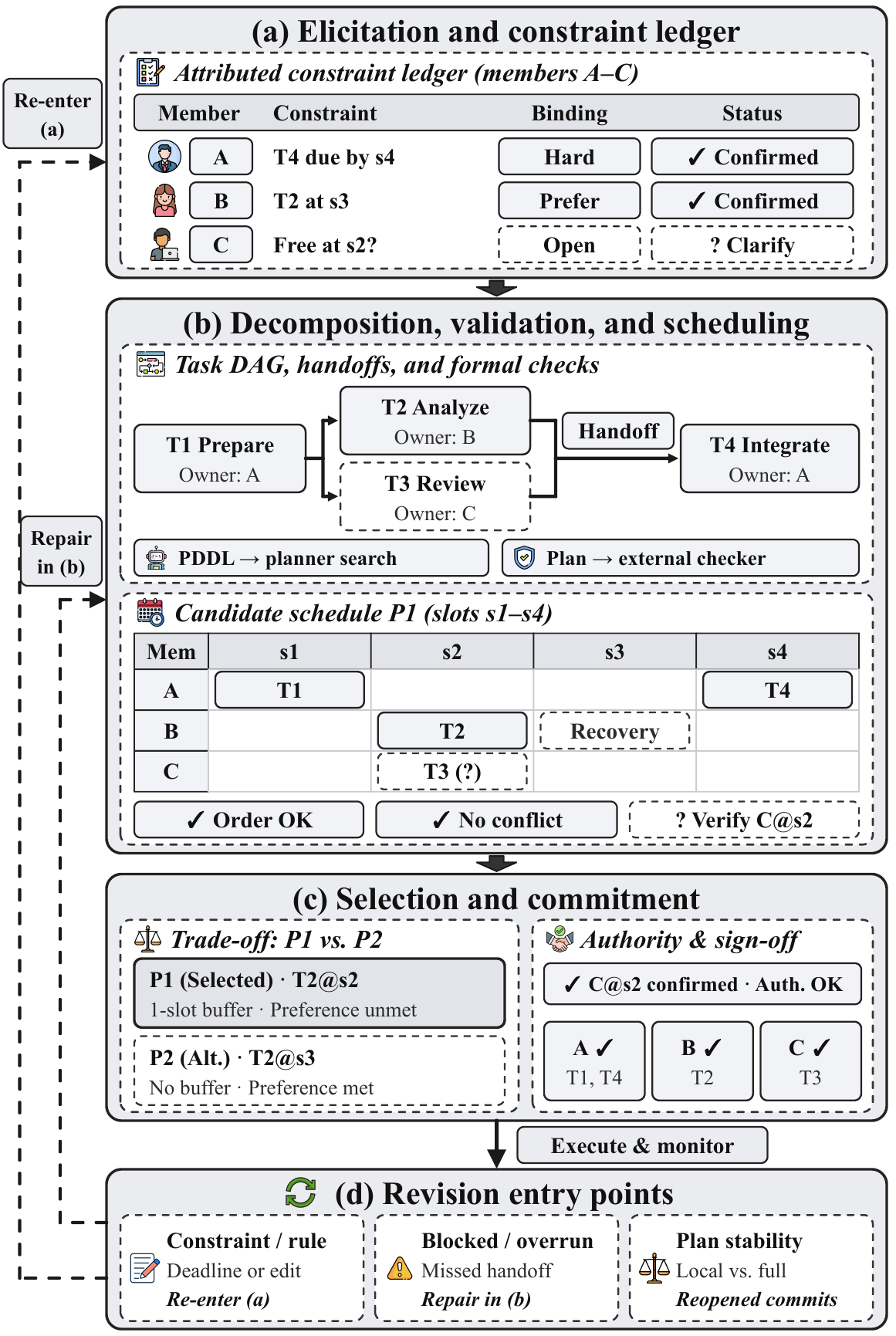}
\caption{From member requirements to a revisable team plan. Panels (a)--(c) trace members A--C, tasks T1--T4, time slots s1--s4, and alternative schedules P1 and P2, where this example selects P1 to preserve a recovery slot; panel (d) shows where revision starts.}
  \label{fig:team-planning}
\end{figure}

Team agents must turn requirements held by different members into a shared plan that the team can execute and revise. SharedPlans theory links collective activity to individual and collaborative commitments \cite{grosz1996sharedplans}. Theories of intention distinguish adopting a goal from committing to pursue it \cite{cohen1990intention}. Multi-user agents also need to track who supplied each piece of information, who has authority to act on it, and how conflicts are resolved \cite{yang2026multiuserlargelanguagemodel,zhuang2026org}. Fig.~\ref{fig:team-planning} illustrates these questions through a constraint ledger, alternative schedules, and member commitments. Throughout, we separate automated checks from decisions bound by team authority and delegation.

\subsection{Requirements Elicitation and Constraint Modeling}

Requirement representations differ in how they preserve attribution, sources, binding strength, and confirmation status; the ledger in Fig.~\ref{fig:team-planning} illustrates these dimensions. In meeting scheduling, the unavailability of a required attendee rules out some slots, while time preferences help rank the remaining slots. GroupTravelBench scores itineraries using four preference levels (must, prefer, avoid, and reject). It records original, agent-inferred, and post-compromise preferences separately, allowing evaluators to distinguish elicitation errors from negotiated changes \cite{cheng2026grouptravelbenchbenchmarkingllmagents}. For a real team, what counts as a binding constraint depends on the team's rules. The four levels in GroupTravelBench define scoring in a simulated setting.

Missing information and conflicting requirements call for different forms of dialogue. In decision-oriented dialogues, decision quality serves as a measure of elicitation when users and the agent hold different information~\cite{lin2024dialogue}. In simulated meeting scheduling, the system solicits feedback on options and scores them against extracted preferences~\cite{papachristou2023collective}. If required attendees have no common slot, relaxing attendance requirements or deadlines depends on the applicable decision authority. Any authorized changes need to be reflected in the planning inputs \cite{zhuang2026org,cheng2026grouptravelbenchbenchmarkingllmagents}.
For team planning, we propose prioritizing clarifications that can change feasibility or responsibility. In Fig.~\ref{fig:team-planning}, C's availability at s2 affects both candidates, so resolving it before confirmation matters. Plans can be compared provisionally if confirmed constraints, unverified assumptions, and proposed concessions stay distinct.

\subsection{Task Decomposition, Validation, and Assignment}

The same constraints can admit several task structures. Plan-and-Solve lists steps before solving, Tree of Thoughts searches and evaluates alternative reasoning states, and ADaPT recursively decomposes a task when the executor cannot complete it \cite{wang2023planandsolve,yao2023tree,prasad2023adapt}. A decomposition that helps a model solve a problem may still be unsuitable for distributing work among members. Team planning additionally requires clear handoffs and independently assessable deliverables. When data cleaning and analysis are split, the handoff should specify the format and quality threshold. Parallel tasks must respect resource capacity and availability~\cite{ghallab2004planning}. Distributed plans also require coordination across agents~\cite{torreno2017cooperative}.

Formal solving and candidate validation address different stages of planning. Given a domain specification, LLM+P translates a natural-language instance into a Planning Domain Definition Language (PDDL) problem and delegates search to a planner. In an LLM-Modulo framework, the model can propose candidates and use feedback from external checkers to correct violations \cite{tantakoun2025formalizers,liu2023llmp,kambhampati2024llmmodulo}. Both operate on the conditions represented in the model. A formally valid meeting schedule may still be unusable if it omits someone's availability. 
In a proposal-and-check loop, \textbf{rejecting one candidate does not establish infeasibility} \cite{liu2023llmp,kambhampati2024llmmodulo}. A validator can flag deadline or handoff violations. A ledger check helps decide whether to move a task, fix an input, or seek a decision.

Assignment depends on how tasks interact and who holds the relevant information. A coordinator with a current view of the full plan can check shared resources and deadlines across tasks. Task announcements and bids can elicit capabilities and availability known only to individual executors \cite{torreno2017cooperative,gerkey2004allocation,smith1980contractnet,dias2006market}. In the latter case, prerequisites and handoff times still need coordination. Multi-agent software development frameworks illustrate how specifications and interfaces support handoffs between roles \cite{hong2024metagpt,qian2024chatdev}. Team plans can use similar deliverables while recording whether assignments require assignee confirmation or approval under existing delegation rules.
Dependency order alone does not determine assignment. In Fig.~\ref{fig:team-planning}, T2 and T3 can run concurrently only if their resource requirements permit it. Assigning both to one executor can remove concurrency, so bids and capability matches must be weighed against other commitments and handoff times.

\subsection{Plan Selection, Confirmation, and Revision}

We first separate feasibility from preference. For task $T$, let $\mathcal{P}_T$ be the set of candidate plans and $H_T$ the set of confirmed hard constraints. Write $p\models h$ if plan $p$ satisfies constraint $h$. The feasible set $\mathcal{F}_T$ contains exactly those plans that satisfy every constraint in $H_T$: \begin{equation} \mathcal{F}_T=\{p\in\mathcal{P}_T\mid p\models h\ \forall h\in H_T\}. \label{eq:plan-filter} \end{equation} We then compare the costs and benefits of feasible plans for the members of $U_T$, the users whose contributions the task requires \cite{cheng2026grouptravelbenchbenchmarkingllmagents,papachristou2023collective,saaty1990ahp}. Group discussion can miss information held by only one member. Eliciting judgments independently and using structured challenges or aggregated feedback can help teams examine consequential trade-offs \cite{stasser1985pooling,dalkey1963delphi,chiang2024devilsadvocate}. Research on drafting shared positions measures agreement with a statement \cite{tessler2024ai}. For a team plan, record who accepts the overall arrangement and who commits to each deliverable.
Once C confirms s2 availability, both plans in Fig.~\ref{fig:team-planning} satisfy~(\ref{eq:plan-filter}), so $P_1,P_2\in\mathcal{F}_T$. Both place integration at s4. $P_2$ honors B's preference for T2 at s3. The team selects $P_1$ because T2 at s2 keeps s3 open if analysis runs late.

RADAR-X offers contrastive explanations and revised options for actions challenged by a user. MAPGEN combines human judgment with temporal constraint propagation to reschedule rover activities \cite{valmeekam2022radar,aichang2004mapgen}. The revision paths in Fig.~\ref{fig:team-planning} illustrate possible entry points, not fixed rules. Revision scope depends on the affected dependencies, resources, and accepted commitments: a local constraint change may permit limited repair, whereas an execution blockage can require broader replanning. Altering accepted handoffs or responsibilities also follows confirmation and delegation rules.

Plan stability provides a second criterion after feasibility. Planning experiments compare plan repair with replanning from scratch by measuring how much each approach changes the original plan \cite{fox2006stability}. In a human team, two changes of similar size can impose different coordination costs. Moving one task across an agreed handoff can require more renegotiation than moving several unassigned tasks. We therefore propose tracking which accepted commitments must be reopened. If keeping them is infeasible, the team can broaden the repair and weigh the added disruption against the benefits of replanning.

\subsection{Evaluation Dimensions and Empirical Evidence}

Existing evaluations address different planning capabilities (summarized across settings in Table~\ref{tab:core-evidence}). GroupTravelBench separates preference elicitation from itinerary outcomes, PlanBench tests planning and reasoning about state changes, and TravelPlanner evaluates plans under real-world travel constraints~\cite{cheng2026grouptravelbenchbenchmarkingllmagents,valmeekam2022planbench,xie2024travelplanner}. On MUSES-Bench with the same GPT-4o-mini backbone, Org-Agent raised simulated meeting success from 37.04\% to 60.19\% against the vanilla agent, while cross-user access utility on the same benchmark dropped from 64.96\% to 56.52\%~\cite{zhuang2026org}. This full-framework comparison shows that gains on one collaborative task do not automatically transfer to another metric, and evaluation with real teams would still need to establish whether members fulfill assignments and how coordination costs are distributed.

Discussion quality and decision quality require separate measures. In a randomized experiment with 1,475 participants across 281 groups, a GPT-4o facilitator increased information sharing in a hidden-profile task. Final choices did not differ significantly across conditions \cite{alsobay2026bringing}. DocuTeam evaluated iterative document work by one human and multiple agents in a within-subjects study with 20 participants \cite{lee2026docuteam}. ProACT evaluated whether and how to intervene using 3,244 turn-level examples \cite{yang2026proact}. These evaluations leave open whether a revised plan remains workable for all affected members. 
Comparisons of local repair and full replanning should distinguish restored feasibility, disruption to accepted commitments, and coordination costs. Tracking handoffs and rework by member can show if a repair shifts the deadline burden to one person.

Evaluation should distinguish requirement fidelity, plan feasibility, and member commitments. An open question is how planning mechanisms preserve responsibilities and limit coordination costs across repeated changes.

\section{Collaborative Execution and Dynamic Coordination}
\label{sec:d-execution}

\begin{figure}[!t]
  \centering
  \includegraphics[width=\columnwidth]{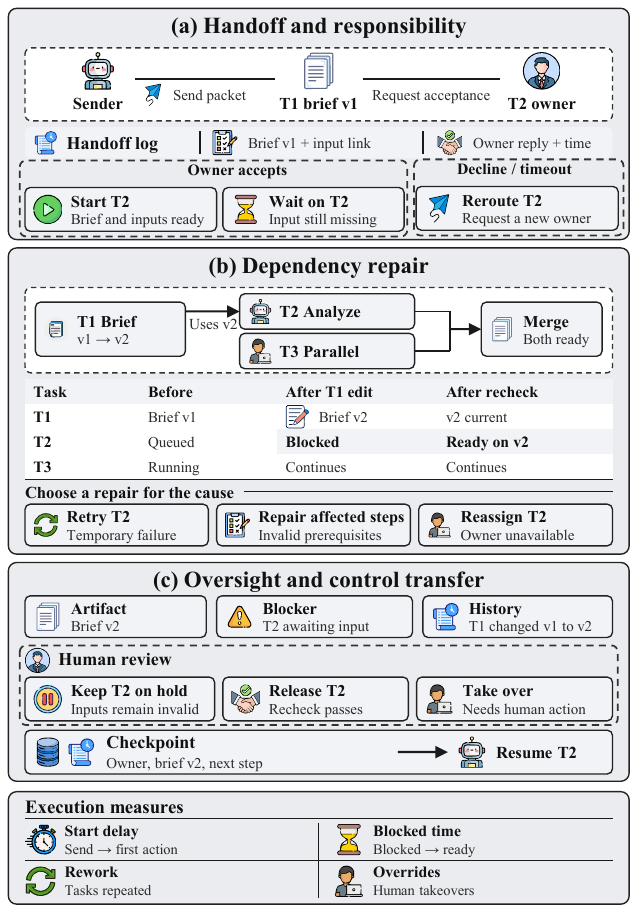}
  \caption{Collaborative execution mechanisms. Panels (a)--(c) summarize versioned handoffs, dependency repair across tasks T1--T3 after an upstream edit (v1 to v2), and human oversight with checkpoint return; the bottom bar lists execution measures.}
  \label{fig:d-execution}
\end{figure}

Collaborative execution coordinates interdependent work after allocation. SharedPlans and STEAM link joint commitments and responsibility monitoring to team action~\cite{grosz1996sharedplans,DEXTSTEAM}. For subtask $i$ at time $t$, the execution state is $x_i(t)=(o_i(t),I_i(t),s_i(t))$, with responsible actor $o_i(t)$, available input versions $I_i(t)$, and execution status $s_i(t)$. We compare state changes at \textbf{handoff, recovery, and control transfer} (Fig.~\ref{fig:d-execution}). Evidence from automated teams and single operators informs mechanism design for teams with multiple human members. Execution keeps these commitments actionable when inputs change, members become unavailable, \mbox{or handoffs remain unacknowledged.}

\subsection{Execution Organization and Handoffs}
\subsubsection{Event Triggers and Handoff Confirmation}
Edits can trigger processing; members decide whether to use the outputs~\cite{lehmann2026collaborative,lee2026docuteam}; execution can wait for replies~\cite{jhamtani2025llm}. ESAA-Conversational surfaces unfinished tasks across sessions, while COLLAGEN's focus stack supports within-session resumption~\cite{dos2026esaa,DEXTCollagen}. Events can update $s_i(t)$ before an owner transfer is confirmed. HAC-ER exposes \textbf{responsibility acceptance} through field members' acceptance or rejection of allocations~\cite{DEXTHACER}. For subtask $i$, let $t_i^{d}$, $t_i^{a}$, and $t_i^{s}$ mark dispatch, acceptance, and start. The handoff delays are
\begin{equation}
\Delta_i^{a}=t_i^{a}-t_i^{d},\qquad \Delta_i^{s}=t_i^{s}-t_i^{a},
\label{eq:d-handoff-delays}
\end{equation}
where $\Delta_i^{a}$ and $\Delta_i^{s}$ measure the waits for acceptance and start, respectively. For a completed handoff, the start delay in Fig.~\ref{fig:d-execution} is $\Delta_i^a+\Delta_i^s$. Missing inputs can delay the start, while rejection triggers redispatch of the subtask for another handoff attempt.

\subsubsection{Stage Progression and Dynamic Transfer}
MetaGPT uses stage deliverables, ChatDev loops review and test results into revision, and AutoGen adds human input, tool execution, and stopping conditions~\cite{hong2024metagpt,qian2024chatdev,wu2023autogen}. AgentVerse revises team composition after evaluation, while CORAL dispatches instructions from progress updates~\cite{DTA0760,DTA0779}. AgentRadio combines background listening with explicit waiting and phase confirmations~\cite{DTA0755}. Dispatch changes who acts next, while listening changes when updates arrive. In AgentRadio's internal comparison on read-only SWE-Atlas QnA tasks, passive listening and a revised phase prompt increased all-criteria task accuracy by 10.5 and 11.3 percentage points for Opus 4.6 and DeepSeek V4 Pro, respectively~\cite{DTA0755}. Stage checkpoints synchronize dependent work, while background reception carries updates during independent work. Dynamic routing determines whether progress warrants reassignment.

\subsection{Dependency and Breakdown Coordination}
\subsubsection{Readiness and Resource Rescheduling}
Let $R_i(t)$ be the input versions required by the active plan. A start is eligible only if $R_i(t)\subseteq I_i(t)$ and the required resources are available. Org-Agent updates dependencies across topological layers, while MAPL monitors action conditions and repairs the nonexecutable suffix, requesting information or help when needed~\cite{zhuang2026org,DTA0566}. An upstream revision can therefore block a successor even after the previous version was delivered.

For tool use, Spec-Cyc permits revisiting earlier subtasks, while its DepDAG baseline permits local retries. Without $n$-shot summaries, Spec-Cyc outperformed DepDAG on ALFWorld but underperformed it on TextCraft-3~\cite[Table~2]{DTA0791}. In assembly, FlexHRC recomputes feasible AND/OR successors, while hierarchical finite-state control revises allocation using capability, availability, and workload~\cite{DTA0616,DTA0521}. The main design choice is how far repair can propagate when local recovery fails. Local retry suits transient failures with valid inputs. Invalidated inputs require tracing which completed or ongoing steps depend on the obsolete version. These results motivate weighing revisitation gains against rework costs.

Resource constraints can prolong waiting after logical readiness. Limited-human-support scheduling jointly arranges robot tasks and operator service times, while CommHG uses information age to select allocations and query recipients in simulations\cite{DTA0545,DTA0562}.  ATA-HRL decides whether to reallocate in simulations, while switch-cost-aware replanning allows rejecting future tasks while preserving ongoing work\cite{DTA0543,DTA0534}. Worse Together studies execution breakdowns among competing principals sharing resources. In the API-key task, Claude teams with a lead instructed to rank jobs by value per unit of resource outperformed the single coordinator in four- and eight-user scenarios~\cite{DTA0068}. For teams with shared goals, we draw a distinction between scheduling resource occupancy and implementing priority rules for yielding resources.

\subsubsection{Diagnosis and Recovery Actions}
Diagnosis needs to connect to corresponding recovery actions. MAST supplies failure categories such as lost history and ignored teammate inputs~\cite{DEXTMAST}. ProACT uses diagnosis for speaking decisions and intervention generation, evaluating whether to speak and the quality of generated interventions offline on given conversation histories~\cite{yang2026proact}. EPike incorporates execution, explanation, questions, and waiting into online search in simulated teams to address discrepant plan beliefs\cite{DTA0730}. ADaPT and Magentic-One change task granularity and progression strategy: the former recursively decomposes after executor failure; the latter detects loops and stalls through a progress ledger before revising plans and \mbox{selecting the next executor\cite{prasad2023adapt,DEXTMagentic}.}

Escape-task facilitation and PeerGPT prompt human teams to monitor or advance work, with limited utility for verbal prompts during physical prototyping~\cite{DTA0037,DTA0038}. Prompts leave recovery to members. Automated repair can change task structure directly, so evaluation should trace both interventions to resumed downstream work. Missing prerequisites call for the artifact or its owner, divergent plan states call for clarification, and executor failure can justify decomposition or reassignment. Offline prompt judgments measure intervention quality, while recovery rates measure resumed work.

\subsection{Human Oversight and Control Transfer}
\subsubsection{Oversight Information and Approval Levels}
AgentCoord links tasks, actions, and artifacts, and observable BDI agents expose intentions and progress~\cite{DTA0742,DTA0887}. Organizational interviews and indie game studies highlight monitoring and creative control~\cite{DTA0066,DTA0039}. HAC-ER separates dispatch approval from field acceptance~\cite{DEXTHACER}. In single-operator classification, Consent requires prior confirmation, while Veto permits later correction~\cite{DTA0912}. Control can apply to ownership $o_i(t)$, as in bid intercession, or to plans, trajectories, and actions, as in mixed-initiative planning and shared autonomy~\cite{DEXTBid,DTA0644,DEXTMutual}. Prior approval suits costly reversals, while later review preserves progress when correction is cheap. Ownership changes also require notifying affected members, whereas action-level corrections may leave assignments intact.

\subsubsection{Waiting Costs and Takeover Timing}
Mixed-initiative interaction balances response value against request costs\cite{horvitz1999principles}; execution transfer additionally concerns what follows waiting. Adjustable autonomy combines requests, waiting, control reclamation, and coordination changes into strategies, for example delaying a meeting to change waiting costs\cite{DEXTScerri}. In DEFACTO's simulated firefighting, performance varies across users and agent counts, and human and agent assignments can override one another\cite{DEXTSchurr}. This extends comparison from individual requests to sequences of requests, responses, \mbox{and subsequent assignments.} CAA-MI uses head pose to estimate availability for autonomy switching, while a mixed observability Markov decision process (MOMDP) uses gaze-estimated availability and uncertain responses to select requests~\cite{DEXTCognitive,DNEW03}. The EMICS study found conflicts between operator and controller switching decisions~\cite{DNEW01}. A takeover should therefore specify which related tasks pause and what state is restored when control returns. The checkpoint in Fig.~\ref{fig:d-execution} captures the task owner, the active input version, and the next action. If a human revises an input during takeover, returning control also requires rechecking tasks that depend on it. Switching costs thus depend on how work resumes and whether downstream tasks remain consistent.

\subsection{Evaluation Dimensions and Evidence}
Handoff evaluation links acceptance to start delay, recovery evaluation measures time to resume once a step is feasible, and takeover evaluation tracks waiting and repeated switches when control changes after a reply or timeout. Pure-agent benchmarks test automated execution, while single-operator experiments test individual control and workload (Table~\ref{tab:core-evidence}). For example, availability-aware requests improved secondary-task scores and reduced perceived workload in a dual-task experiment with 10 individual participants, with no significant change in response ratio or expected task reward~\cite{DNEW03}. Multi-member studies should additionally test whether an accepted transfer or repaired input lets other members resume. Tracking $x_i(t)$ through handoff, blockage, and return of control links local interventions to team progress. A team study can record how often a handoff ends in rejection or timeout, how long tasks stay blocked, and how many previously completed steps must be repeated. These measures distinguish fast local recovery from recovery that transfers work or waiting to others. Report them alongside completion and workload, since a policy that accelerates one task may leave more work for human reviewers or downstream owners.

\section{Privacy Protection and Permission Governance}
\label{sec:privacy-governance}

Contextual Integrity (CI) assesses whether an information flow conforms to the norms of a particular social context, considering the data subject, sender, recipient, information attribute, and transmission principle~\cite{Nissenbaum_2009}. User preferences capture an individual's wishes about how their information should be handled or disclosed. To formalize authorization, let $\mathrm{Auth}_t(p,o,r,c)$ denote the decision at time $t$ for principal $p$ to perform operation $o$ on resource $r$ in context $c$ (purpose and scope). A value of $1$ permits the operation, and $0$ denies it. Data minimization raises a separate question: even when access is authorized, does the task require the information~\cite{NEURIPS2025_c9826b9e}? Differential privacy bounds statistical disclosure. Cryptography protects data during retrieval or computation. Neither determines whether disclosure fits the context~\cite{Benthall_2024}.

\begin{figure}[!t]
\centering
\includegraphics[width=\columnwidth]{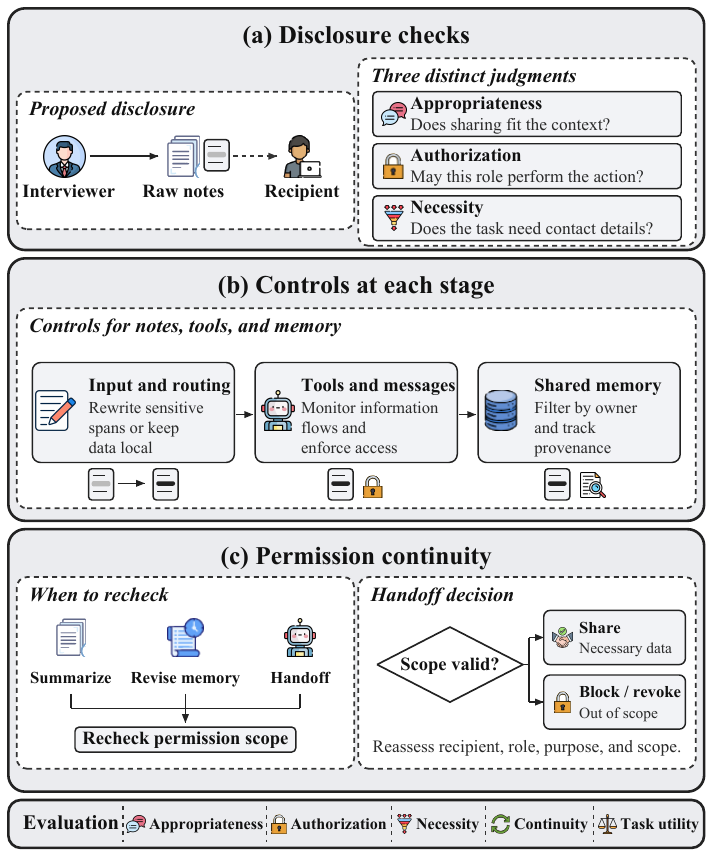}
\caption{Privacy protection and permission governance in multi-user
agent systems. The panels summarize decision boundaries, intervention
points, permission continuity, and evaluation dimensions.}
\label{fig:privacy-governance}
\end{figure}

In a survey of U.S. ChatGPT users, 82\% rated chat histories as sensitive or highly sensitive. In the study's vignette experiment, transmission safeguards such as informed consent and anonymization affected judgments about appropriate sharing, whereas recipient and purpose did not have significant effects\cite{Tran_2025}. Research on personalized access control finds that user statements can improve agreement between model decisions and individual decisions, but strict preference alignment can also reproduce over-permission and lead to less safe outcomes\cite{groschupp2026llmsmakepersonalizedaccess}. Work on multi-user agents further frames multi-principal decision making as compliance with explicit policies, distinguishing it from general preference aggregation\cite{yang2026multiuserlargelanguagemodel}. User preferences can therefore inform authorization without constituting permission on their own, since authorization also depends on information ownership, the principal's role, the operation, purpose, recipient, and scope of validity. Accordingly, privacy preferences, expressions of consent, and executable permissions should be treated as distinct concepts.
Fig.~\ref{fig:privacy-governance} summarizes these governance dimensions.

\subsection{Governance Methods and Their Intervention Points}                

Methods differ in how they limit disclosure before remote processing. GroupGPT rewrites sensitive user messages before cloud transmission~\cite{shen2026groupgpttokenefficientprivacypreservingagentic}, whereas AgentDAM turns task necessity for sensitive information into an end-to-end evaluation target~\cite{NEURIPS2025_c9826b9e}. Need-to-Know identifies and rewrites non-essential spans under CI~\cite{huang-etal-2026-need}, while Privacy-R1 learns to route each semantic chunk to a local or remote model~\cite{hui-etal-2026-privacy}. Compared with fixed redaction, the latter approaches incorporate task necessity and utility into disclosure decisions; input filtering alone, however, does not authorize downstream agents to read, retain, \mbox{or forward the information.}

Runtime controls produce a different set of findings. PrivacySkills compares system-level privacy instructions with skill-level source labels: system instructions alone have limited effect, source labels alone yield a modest reduction, and combining the two roughly halves access to confidential sources~\cite{biechy2026privacyskillsprivacyguidanceshapes}. Privacy in Action introduces PrivacyLens-Live for dynamic Model Context Protocol (MCP) and Agent-to-Agent (A2A) evaluation and PrivacyChecker as a CI-guided runtime mitigation that monitors information flows during tool and agent interactions~\cite{wang-etal-2025-privacy}. Guidance that shapes source selection thus differs from runtime checks on live interactions, because natural-language instructions, source metadata, and enforceable access controls act at separate stages.

Memory research highlights further differences in both the protected object and the operation being evaluated. AIM classifies memories as private or shared according to ownership and applies identity-based filtering during index retrieval~\cite{johnson2026aimprivacyawareinteroperablememory}. SuperLocalMemory focuses on local-first storage, provenance tracking, trust scoring, and deletion~\cite{bhardwaj2026superlocalmemoryprivacypreservingmultiagentmemory}. FragFuse, by contrast, shows how an attacker can split a restricted request across multiple memory operations and later reconstruct it from retrieved fragments, bypassing access controls that inspect only the current query~\cite{320675}. Because these studies target different problems (ownership filtering, provenance and integrity, and cross-turn composition), they should not be treated as a single generic memory-privacy mechanism.

Access-control methods also operate at different layers. Permissioned LLMs and DOMBA examine how to constrain outputs from models trained on access-controlled data or serving users with different privileges~\cite{NEURIPS2025_754612bd,Segal_2025}. Role-Conditioned Refusals compares prompting, explicit verification, and fine-tuning: verification reduces false permits, while increasing policy complexity weakens the reliability of all three approaches~\cite{klisura2026role}. AgentSecBench represents application policy as a projection over the information visible to the model and the capabilities available to it, emphasizing that permission labels in prompts do not replace enforcement at the resource and tool layers~\cite{alpay2026agentsecbenchmeasuringpromptinjection}. Model-based policy interpretation is thus separate from enforcing access to data and actions.
Differentially private synthetic retrieval corpora~\cite{mori-etal-2026-differentially}, encrypted retrieval~\cite{ICLR2026_6529ad2d}, and cryptographic access across agents~\cite{cryptoeprint:2025/2216} address different exposure surfaces: statistical disclosure, queries and documents, and multi-hop processing, respectively. These methods strengthen confidentiality or execution guarantees, but do not replace judgments about the data subject, recipient, purpose, or authorization scope.

\subsection{Permission Continuity Across the Information Lifecycle}

Query rewriting and local-to-cloud routing control what reaches a remote model~\cite{huang-etal-2026-need,hui-etal-2026-privacy}. AIM applies ownership-based distinctions at the memory-index stage~\cite{johnson2026aimprivacyawareinteroperablememory}; SuperLocalMemory emphasizes provenance, trust assessment, and deletion~\cite{bhardwaj2026superlocalmemoryprivacypreservingmultiagentmemory}; FragFuse exploits cross-turn memory reconstruction to bypass access checks applied to the current query~\cite{320675}. CIMemories studies the cumulative disclosure of sensitive attributes across repeated tasks and contexts, measuring cross-task CI risk without tracking \mbox{role or authorization changes}~\cite{ICLR2026_9a2bcfaf}.

Multi-User LLM Agents incorporates conflicts among principals and differences in role and authority~\cite{yang2026multiuserlargelanguagemodel}. AgentLeak examines channels including final outputs, inter-agent messages, and shared memory~\cite{Yagoubi_2026}, while AgentCrypt addresses multi-hop routing from a cryptographic perspective~\cite{cryptoeprint:2025/2216}. Although these studies examine policy conflicts, leakage pathways, and multi-hop protection, their evaluation targets differ and none tracks whether the same authorization state holds before and after a role change.

Single-stage controls leave an open question: how permissions are preserved, reassessed, or revoked as information is summarized, updated in memory, handed off between agents, or affected by role changes. A data-centric survey identifies compositional leakage and cross-session inference as the least protected risks~\cite{lahjouji2026agentsknowmuchdatacentric}, while FragFuse and AgentLeak show that local checks can miss cross-turn memory reconstruction and 
internal agent channels~\cite{320675,Yagoubi_2026}. Consider a request by principal $p$ to perform operation $o$ on resource $r$ in context $c$. The authorization decisions before and after revocation are given by
\begin{equation}
\mathrm{Auth}_{t_1}(p,o,r,c)=1,\qquad
\mathrm{Auth}_{t_2}(p,o,r,c)=0,
\label{eq:permission-revocation}
\end{equation}
where $1$ denotes permission at $t_1$ before revocation and $0$ denotes
denial of the same request at $t_2$ after revocation. Evaluation should check whether later summaries,
retrieval results, or handoffs disclose information derived from $r$ that
$p$ is no longer authorized to receive.

\subsection{Evaluation Dimensions and Interpretation}

Privacy evaluation should distinguish at least four outcomes: whether an information flow is appropriate in context, whether access is authorized, whether the information is necessary for the task, and whether authorization remains consistent after information is transformed or handed off. CI benchmarks focus on appropriate disclosure~\cite{ICLR2024_08305d8b,li-etal-2025-privaci,ICLR2026_9a2bcfaf,tamber2026privacyaligncontextualprivacyalignment}; role-based and multi-user evaluations examine permission decisions~\cite{klisura2026role}; data-minimization benchmarks assess necessity and task utility~\cite{NEURIPS2025_c9826b9e,huang-etal-2026-need}. PiSAs further annotates task-contextual appropriateness separately from each user's visibility scope~\cite{gupta2026pisasbenchmarkingcontextualintegrity}. These dimensions cannot be replaced by a single leakage or refusal rate.

Metric definitions also affect comparisons. AIM reports visibility classification and memory-operation accuracy separately. For GPT-5.4-mini, AIM reports 95.0\% visibility accuracy and 58.8\% strict operation accuracy. The study also distinguishes strict from state-aware operation scoring, so operation results need to be read with their scoring protocol\cite{johnson2026aimprivacyawareinteroperablememory}. AgentLeak's full-scale comparison covers 4,979 traces and primarily reports final outputs (C1), inter-agent messages (C2), and shared memory (C5). Leakage occurs in 27.2\% of traces when only C1 is considered, compared with 68.9\% when a trace is counted as leaked if any of C1, C2, or C5 leaks. Including internal channels increases the share of traces flagged for leakage by 41.7 percentage points. Other channels were assessed separately: tool inputs and system logs on sampled runs, and tool outputs and artifacts through an SDK integration case study. They are outside the full-scale C1/C2/C5 comparison \cite{Yagoubi_2026}. These results (summarized in Table~\ref{tab:core-evidence}) support reporting contextual appropriateness, authorization accuracy, necessary information use, and task utility separately, alongside the evaluated channels, models, and scoring rules.

\section{Result Verification and Feedback-Driven Improvement}
\label{sec:f-results-verification}

\begin{figure}[!t]

  \centering

  \includegraphics[width=\columnwidth]{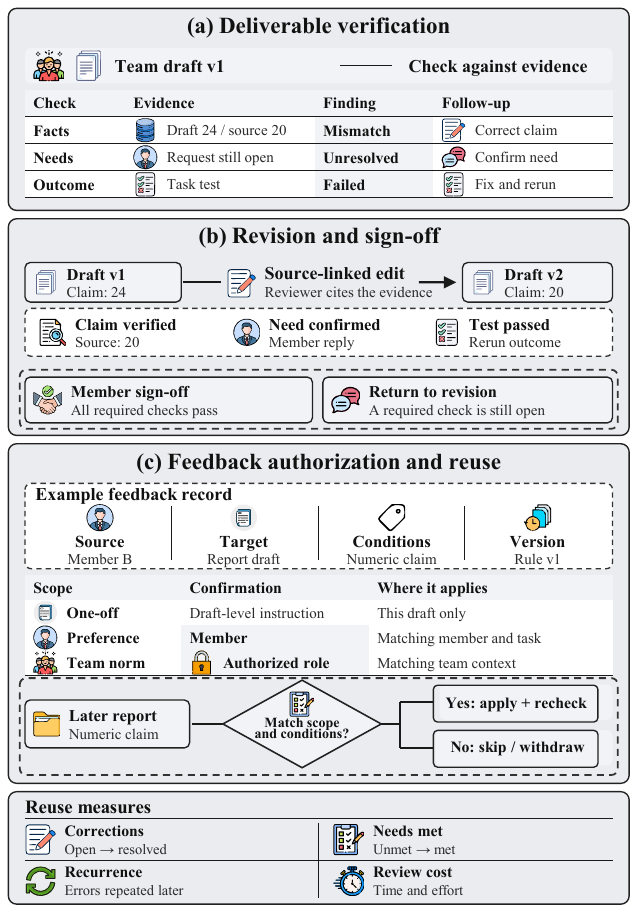}

\caption{Deliverable verification, feedback authorization, and conditional reuse. Panels (a)--(c) illustrate evidence checks on draft v1, traced revision and sign-off on v2, and scoped feedback reuse; the bottom bar lists reuse measures.}

  \label{fig:f-verification}

\end{figure}

We distinguish verification, acceptance, and feedback reuse (Fig.~\ref{fig:f-verification}). For version $y$, $Q(y)=(F(y),R(y),E(y))$ measures \textbf{factual support, requirement satisfaction, and task effectiveness}, respectively. Acceptance requires both conditions:
\begin{equation}
Q(y)\in\mathcal{Q}_{\mathrm{team}},\qquad G(y)=1,
\label{eq:f-acceptance}
\end{equation}
where $\mathcal{Q}_{\mathrm{team}}$ contains acceptable assessments, and $G(y)=1$ records team approval. Mandatory requirements can block approval; preferences allow trade-offs. The recorded criterion traces disputes to evidence, requirements, or~authority.

\subsection{Result Verification for Multi-User Deliverables}

\subsubsection{Objects of Verification and Evaluation Criteria}

The object of verification determines the evaluation criteria. MAP checks plans against multi-user rules and preferences\cite{Lee_2025}, while PEOPLEJOIN evaluates answers and documents produced by aggregating distributed information\cite{jhamtani2025llm}; the Habermas Machine study examines members' expression of positions and their endorsement of a joint statement\cite{tessler2024ai}. RovoDev distinguishes comment quality from the resolution of code issues\cite{tantithamthavorn2026rovodev}, and a ChatGPT-assisted collaborative lesson-design study evaluates a jointly produced artifact\cite{agostini2026chatgpt}.

FActScore measures $F(y)$ by checking atomic claims against a knowledge source~\cite{min2023factscore}. G-Eval scores outputs using rubrics and reasoning steps~\cite{liu2023g}, while lesson design uses domain criteria including reflection, argumentation, and completeness~\cite{agostini2026chatgpt}. These rubrics inform $E(y)$; assessing $R(y)$ requires tracing the output to recorded requirements. In LLM-facilitated group decisions, increased information sharing yielded no significant decision-quality gain~\cite{alsobay2026bringing}, illustrating the need to evaluate the final choice.

\subsubsection{Multi-Source Evidence and Collaborative Review}

CRITIC queries tools such as search and execution before revision~\cite{gou2024critic}. CoVe generates verification questions and can answer them separately from the draft context~\cite{dhuliawala2024chain}. Team-FIRST uses transcripts and a behavioral framework for simulation debriefing~\cite{tscholl2026generative}. Their limitations follow from the evidence they use. Tool-assisted checks depend on tool coverage, model-generated answers can share errors with the draft, and transcript-based assessment relies on domain-specific criteria.

RovoDev separates comment generation, factual judgment, and actionability filtering\cite{tantithamthavorn2026rovodev}, whereas BitsAI-CR uses RuleChecker to detect problems and ReviewFilter to validate comments\cite{sun2025bitsai}; both address quality control for comments in automated code review, but differ in  filtering and evaluation mechanisms. MAMM-Refine applies detection, critique, and revision to faithfulness in summarization and long-form question answering~\cite{wan2025mamm}. ChatEval compares roles and communication configurations\cite{chan2024chateval}, while Voting or Consensus finds task-dependent differences: voting performed better on reasoning tasks and consensus on knowledge tasks in  benchmarks~\cite{kaesberg2025voting}. Benchmark-based methods inform verification design in multi-user systems. Model agreement does not itself establish source support or acceptance by human members. Agreement helps prioritize review, particularly when evidence sources differ. Disputed claims need source checks; disputed requirements rely on recorded constraints or conflict rules.

Interfaces should support efficient correction~\cite{amershi2019guidelines}. Team rules determine who can approve the result. In a nutrition experiment, cognitive forcing reduced overreliance on incorrect AI suggestions for identifying carbohydrate sources relative to simple explainable AI. The overall-decision overreliance difference was nonsignificant, and perceived complexity was higher~\cite{buccinca2021trust}. Review independence also matters: four Team-FIRST study experts reviewed reports from Isaac and ChatGPT-4o while blinded to the producing tool~\cite{tscholl2026generative}. Blinding limits tool-label effects, while external validation requires a separate study.

\subsubsection{Revision, Reassessment, and Acceptance Mechanisms}

Self-Refine iterates feedback and revision, CRITIC uses tool feedback, and RL4F learns critiques from revision rewards~\cite{madaan2023self,gou2024critic,akyurek2023rl4f}. In team use, distinguish the actor who implements a change from the authority who sets $G(y)=1$. RovoDev leaves final decisions to humans, and facilitated group decisions leave the final choice to members~\cite{tantithamthavorn2026rovodev,alsobay2026bringing}.

Reassessment compares $Q(y)$ with $Q(y')$ for revised version $y'$ to identify improvements and regressions. On SWE-bench Lite, Agentless resolved 77 issues with majority voting, 81 after regression-test filtering, and 96 after also filtering by reproduction tests~\cite{xia2025demystifying}. Self-Refine uses task-specific stopping conditions and an iteration limit~\cite{madaan2023self}. A stopping rule bounds cost. Acceptance of the revised version still requires team approval, as indicated by $G(y')=1$.

Intrinsic self-correction can overturn correct answers without external correctness information~\cite{huang2024large}. Agentless reports an additional \$0.25 per issue for its reproduction-test filtering configuration~\cite{xia2025demystifying}, and AI review comments shifted attention without reducing review time~\cite{tufano2025deep}. Human--AI combination performance also varies across tasks~\cite{vaccaro2024combinations}. Evaluation should therefore track both regressions and review effort alongside accepted revisions. A revision log ties each change to its critique. Selective reassessment starts with the edit and extends to affected evidence or requirements, limiting review effort while checking for regressions.

\subsection{Mechanisms for Continuous Feedback-Driven Improvement}

\subsubsection{Feedback Attribution and Scope of Applicability}

Represent a feedback record as $b=(u,z,C,S,a,v)$, with source $u$, target $z$, applicability conditions $C$, scope $S$, authorization status $a$, and version $v$. \textbf{One-off instructions} are scoped to the current deliverable. \textbf{Individual preferences} require confirmation by the member, while \textbf{team norms} require authorized approval and conflict resolution. MAP retains rules and preferences, and the Habermas Machine records member ratings, rankings, and critiques~\cite{Lee_2025,tessler2024ai}. These records support attribution; reuse also requires scope checks and a way to withdraw superseded rules (Section~\ref{sec:team-memory}). Repeated feedback can prompt a preference proposal for the member to confirm. A decision resolving a conflict on one deliverable requires separate approval to become a team norm.

\subsubsection{Experience Extraction and Conditional Reuse}

Reflexion uses reflection for retries, and ExpeL abstracts experience across tasks~\cite{shinn2023reflexion,zhao2024expel}. MemPrompt uses simulated user feedback to correct understanding, while AutoGuide derives conditional guidelines for new tasks~\cite{madaan2022memory,fu2024autoguide}. Their single-agent or single-user evaluations motivate conditional retrieval. For team reuse, apply $b$ only when the new case matches $z$ and $C$, lies within $S$, and $a$ remains valid for version $v$.

RovoDev trains its quality gate on past review comments labeled by whether the issue was resolved, while BitsAI-CR updates rules using human labels and developer responses~\cite{tantithamthavorn2026rovodev,sun2025bitsai}. Team systems should also link feedback to the resulting revision, reassessment, and effects on other members. The lesson-design study examines immediate persistence after AI withdrawal~\cite{agostini2026chatgpt}; RovoDev and BitsAI-CR report deployment trends~\cite{tantithamthavorn2026rovodev,sun2025bitsai}. Claims about lasting gains require follow-up across tasks and controls for concurrent changes. Before reusing report-format feedback on another project, check its readers, requirements, and approval rules. Recording the outcome helps identify rules that need narrowing or withdrawal.

\begin{table*}[!t]
\centering
\caption{Evidence and Limits Across Collaboration Settings}
\label{tab:core-evidence}
\footnotesize
\setlength{\tabcolsep}{4pt}
\renewcommand{\arraystretch}{1.13}
\begin{tabular*}{\textwidth}{@{\extracolsep{\fill}}p{.222\textwidth}p{.428\textwidth}p{.31\textwidth}@{}}
\hline
\raggedright\textbf{Setting and studies} &
\raggedright\textbf{Observed result or measure} &
\raggedright\textbf{Limits of the evidence}
\tabularnewline
\hline

\raggedright\textbf{Human team discussions}\newline
LLM facilitation~\cite{alsobay2026bringing}, MeetMap~\cite{chen2025meetmap} &
\raggedright LLM facilitation increased fact coverage over no facilitation without significantly improving optimal choices. Editing AI maps in MeetMap shifted work toward review without a significant change in task load. &
\raggedright Broader coverage alone does not establish better decisions. A shift in work does not establish lower workload.
\tabularnewline
\hline

\raggedright\textbf{Deliberation and writing}\newline
Habermas Machine~\cite{tessler2024ai}, Shared writing agents~\cite{lehmann2026collaborative} &
\raggedright Participants preferred statements revised with critiques. In a separate writing study, teams reused agents and outputs but rarely changed colleagues' agent profiles. &
\raggedright Preference does not establish correctness. Reuse alone cannot establish faster verification, reliable handoffs to newcomers, or prompt corrections.
\tabularnewline
\hline

\raggedright\textbf{One human with agents}\newline
DocuTeam~\cite{lee2026docuteam}, MOMDP~\cite{DNEW03} &
\raggedright DocuTeam studied delegation and review. In a dual-task study (MOMDP), availability-aware requests improved secondary-task scores and reduced perceived workload. &
\raggedright Single-user studies cannot establish how teams resolve conflicts or distribute waiting time.
\tabularnewline
\hline

\raggedright\textbf{Code review}\newline
AI-assisted review~\cite{tufano2025deep}, RovoDev~\cite{tantithamthavorn2026rovodev}, BitsAI-CR~\cite{sun2025bitsai} &
\raggedright In a controlled study, AI comments shifted attention without reducing review time. RovoDev tracks issue resolution, whereas BitsAI-CR tracks subsequent edits to referenced lines. &
\raggedright Resolution and later edits use different denominators. An edit alone does not show that a defect was fixed.
\tabularnewline
\hline

\raggedright\textbf{Chat logs and offline turns}\newline
GroupGPT~\cite{shen2026groupgpttokenefficientprivacypreservingagentic}, ProACT~\cite{yang2026proact} &
\raggedright GroupGPT made fewer large-model calls but had higher end-to-end latency than the LLM-only baseline. ProACT improved intervention appropriateness over direct replies. &
\raggedright Neither result establishes shorter waits, faster recovery, or less rework in live teams.
\tabularnewline
\hline

\raggedright\textbf{Memory benchmarks}\newline
GroupMemBench~\cite{yang2026groupmembench}, EverMemBench~\cite{hu2026evaluating} &
\raggedright On GroupMemBench, Hindsight scored 46.01\% overall but 17.76\% on updates. On EverMemBench, Gemini-3-Flash scored 26.51\% on multi-hop recall with full context and 88.37\% with gold evidence. &
\raggedright Scores do not isolate attribution errors or measure the effort of checking records in live teams.
\tabularnewline
\hline

\raggedright\textbf{Simulated planning}\newline
Org-Agent~\cite{zhuang2026org}, GroupTravelBench~\cite{cheng2026grouptravelbenchbenchmarkingllmagents} &
\raggedright On MUSES-Bench with GPT-4o-mini, Org-Agent raised meeting success from 37.04\% to 60.19\% while cross-user access utility fell from 64.96\% to 56.52\%. GroupTravelBench separates inferred preferences from negotiated changes. &
\raggedright Simulations do not establish who can approve a compromise or whether members will honor it.
\tabularnewline
\hline

\raggedright\textbf{Privacy benchmarks}\newline
AIM~\cite{johnson2026aimprivacyawareinteroperablememory}, AgentLeak~\cite{Yagoubi_2026} &
\raggedright AIM reports 95.0\% visibility accuracy and 58.8\% strict operation accuracy for GPT-5.4-mini. AgentLeak detected leakage in 27.2\% of traces for outputs alone and 68.9\% when also checking messages and shared memory. &
\raggedright Visibility and operation scores measure different tasks. Trace leakage does not measure revocation after a role change.
\tabularnewline
\hline

\raggedright\textbf{Agent-only execution}\newline
AgentRadio~\cite{DTA0755} &
\raggedright On read-only SWE-Atlas QnA tasks, passive listening and a revised phase prompt raised all-criteria accuracy by 10.5 and 11.3 percentage points on two models. &
\raggedright Agent accuracy does not establish human handoff acceptance or waiting time.
\tabularnewline
\hline
\end{tabular*}
\end{table*}
\subsection{Evaluation Dimensions and Evidential Boundaries}

Habermas Machine statements generated with member critiques received higher preference rankings than those generated without them~\cite{tessler2024ai}. FeedbackGPT improved feedback relevance and specificity, with no significant gains in clarity, subjective output quality, or perceived productivity~\cite{sharma2026feedback}. These outcomes capture preference and feedback quality. Team evaluation should separately check $F(y)$, $R(y)$, $E(y)$, and approval $G(y)$. Preference-based reinforcement learning and RL4F show how comparisons or revision rewards can train models~\cite{christiano2017deep,akyurek2023rl4f}; the value of team reuse requires testing on later deliverables.

RovoDev's resolution rate is the share of comments followed by a next-commit code change that resolves the issue; it also reports PR cycle time and human comments~\cite{tantithamthavorn2026rovodev}. BitsAI-CR's Outdated Rate is the share of comments viewed within a one-week window for which a later commit modifies a referenced line~\cite{sun2025bitsai}. The former captures resolution, the latter subsequent modification. Their denominators and outcomes limit direct comparison (Table~\ref{tab:core-evidence}).

Team evaluation should measure errors fixed, requirements met, similar errors on new tasks, and resource cost. Report system versions and controls, and assess subsequent performance on cases distinct from the training feedback. A useful comparison holds the base workflow fixed and varies access to approved prior feedback on later tasks. Report recurrence of the targeted errors, changes in $Q(y)$, and human review load together. This distinguishes apparent improvement due to changed task mix or extra review effort from improvement associated with reuse.

The same review trail should tie evidence and approval to a deliverable version, then tie any reusable rule to its source and authorization. Evidence on escalation, independent review, and long-term effects in multi-user teams is limited.

\section{Open Challenges and Future Directions}
\label{sec:open-challenges}

Across the six themes, improvements in individual mechanisms do not necessarily translate into better team outcomes (Table~\ref{tab:core-evidence}). For example, an agent may retrieve a proposed delivery date correctly while losing track of who proposed it, whether it was approved, and who must correct the schedule if the proposal is mistaken for a commitment. 

\textbf{Preserving decision status.} Summarization and handoffs can obscure who contributed a statement, whether others disagreed, and whether a proposal was approved~\cite{chen2025meetmap,zheng2026speakermem,rasmussen2025zep,tessler2024ai}. When might a system mistake one member's exception for a team-wide rule? Future studies should examine how often agents act on unapproved proposals, how quickly corrections reach affected members, and whether feedback reuse reduces recurring errors without compromising other members' tasks.

\textbf{Maintaining permissions across stages.} Access controls often operate at individual stages~\cite{shen2026groupgpttokenefficientprivacypreservingagentic,johnson2026aimprivacyawareinteroperablememory,klisura2026role}, yet restricted information may be reconstructed through repeated queries~\cite{320675} or exposed through inter-agent messages and shared memory~\cite{Yagoubi_2026}. Role changes further complicate authorization~\cite{yang2026multiuserlargelanguagemodel}. Open questions include whether permission changes propagate to summaries, stored records, and delegated tasks, and how tool- and resource-level checks enforce policy when prompts fail~\cite{klisura2026role,alpay2026agentsecbenchmeasuringpromptinjection}.

\textbf{Measuring human effort and commitment stability.} Gains in information coverage~\cite{alsobay2026bringing} or computational efficiency~\cite{shen2026groupgpttokenefficientprivacypreservingagentic,zhang2025cut} may leave substantial verification work to members~\cite{chen2025meetmap,tufano2025deep}. Automated repairs can also disrupt existing commitments~\cite{fox2006stability,DEXTScerri,DEXTHACER}. Evaluations should jointly measure computational costs, member availability~\cite{DEXTCognitive,DNEW03}, and the distribution of checking and rework across roles. One measure of plan stability is the number of confirmed handoffs reopened by a repair.

\textbf{Evaluating sustained collaboration.} Simulated and offline benchmarks isolate specific mechanisms under controlled conditions~\cite{jhamtani2025llm,cheng2026grouptravelbenchbenchmarkingllmagents,zhuang2026org,yang2026groupmembench,yang2026proact}. Multi-user benchmarks should represent distinct roles and decision authority, while longitudinal studies should track commitment fulfillment, memory drift, permission changes, and the lasting effects of feedback reuse. Controlled comparisons could test how these mechanisms affect task quality and member workloads over time.

\section{Conclusion}
\label{sec:conclusion}

Team agents help people coordinate work when knowledge, responsibilities, and decision authority are distributed across members. This survey distinguishes the number of human participants from the number of software agents and organizes prior work around six themes. We trace how teams share information, maintain team memory, translate requirements into plans, and coordinate execution. Across these activities, we examine who may access information, approve changes, verify results, and authorize feedback reuse. We compare evidence from human studies, simulations, and agent benchmarks. Broader information coverage need not improve group decisions, and fewer model calls need not reduce members' workloads. Future studies should track whether decisions remain traceable, permissions remain valid, and affected members renew their commitments after replanning. They should also measure whether automation reduces the work of checking and correcting results or shifts it to other members.


%

\ifCLASSOPTIONcaptionsoff
  \newpage
\fi



%
\bibliographystyle{IEEEtran}
\bibliography{refs_AE_abbr,refs_b_abbr,refs_C_abbr,refs_d,refs_f}

@article{stasser1985pooling,
  title={Pooling of unshared information in group decision making: Biased information sampling during discussion.},
  author={Stasser, Garold and Titus, William},
  journal={Journal of personality and social psychology},
  volume={48},
  number={6},
  pages={1467},
  year={1985},
  publisher={American Psychological Association}
}

@article{clark1991grounding,
  title={Grounding in communication.},
  author={Clark, Herbert H and Brennan, Susan E},
  year={1991},
  publisher={American Psychological Association}
}

@inproceedings{yeo2026group,
  title={Group Conversational Agents: A Review of Designs that Support and Shape Group Interaction},
  author={Yeo, ShunYi and Zhang, Tianyi and Bateman, Scott and Hsieh, Gary and Kim, Young-Ho and Perrault, Simon Tangi and Li, Jiannan and Tang, Anthony},
  booktitle={Proceedings of the 2026 Designing Interactive Systems Conference},
  pages={2765--2779},
  year={2026}
}

@article{yan2025beyond,
  title={Beyond self-talk: A communication-centric survey of llm-based multi-agent systems},
  author={Yan, Bingyu and Zhou, Zhibo and Zhang, Litian and Zhang, Lian and Zhou, Ziyi and Miao, Dezhuang and Li, Zhoujun and Li, Chaozhuo and Zhang, Xiaoming},
  journal={arXiv preprint arXiv:2502.14321},
  year={2025}
}

@article{alsobay2026bringing,
  title={Bringing everyone to the table: An experimental study of LLM-facilitated group decision making},
  author={Alsobay, Mohammed and Rothschild, David M and Hofman, Jake M and Goldstein, Daniel G},
  journal={Proceedings of the ACM on Human-Computer Interaction},
  volume={10},
  number={6},
  pages={1--36},
  year={2026},
  publisher={ACM, New York, NY}
}

@inproceedings{kim2020bot,
  title={Bot in the bunch: Facilitating group chat discussion by improving efficiency and participation with a chatbot},
  author={Kim, Soomin and Eun, Jinsu and Oh, Changhoon and Suh, Bongwon and Lee, Joonhwan},
  booktitle={Proceedings of the 2020 CHI Conference on Human Factors in Computing Systems},
  pages={1--13},
  year={2020}
}

@article{li2023improving,
  title={Improving non-native speakers' participation with an automatic agent in multilingual groups},
  author={Li, Xiaoyan and Yamashita, Naomi and Duan, Wen and Shirai, Yoshinari and Fussell, Susan R},
  journal={Proceedings of the ACM on Human-Computer Interaction},
  volume={7},
  number={GROUP},
  pages={1--28},
  year={2023},
  publisher={ACM, New York, NY, USA}
}

@article{do2022should,
  title={How should the agent communicate to the group? Communication strategies of a conversational agent in group chat discussions},
  author={Do, Hyo Jin and Kong, Ha-Kyung and Lee, Jaewook and Bailey, Brian P},
  journal={Proceedings of the ACM on Human-Computer Interaction},
  volume={6},
  number={CSCW2},
  pages={1--23},
  year={2022},
  publisher={ACM, New York, NY, USA}
}

@article{do2023err,
  title={To Err is AI: imperfect interventions and repair in a conversational agent facilitating group chat discussions},
  author={Do, Hyo Jin and Kong, Ha-Kyung and Tetali, Pooja and Lee, Jaewook and Bailey, Brian P},
  journal={Proceedings of the ACM on Human-Computer Interaction},
  volume={7},
  number={CSCW1},
  pages={1--23},
  year={2023},
  publisher={ACM, New York, NY, USA}
}

@article{do2023inform,
  title={Inform, explain, or control: techniques to adjust end-user performance expectations for a conversational agent facilitating group chat discussions},
  author={Do, Hyo Jin and Kong, Ha-Kyung and Tetali, Pooja and Karahalios, Karrie and Bailey, Brian P},
  journal={Proceedings of the ACM on Human-Computer Interaction},
  volume={7},
  number={CSCW2},
  pages={1--26},
  year={2023},
  publisher={ACM, New York, NY, USA}
}

@article{duan2021bridging,
  title={Bridging fluency disparity between native and nonnative speakers in multilingual multiparty collaboration using a clarification agent},
  author={Duan, Wen and Yamashita, Naomi and Shirai, Yoshinari and Fussell, Susan R},
  journal={Proceedings of the ACM on Human-Computer Interaction},
  volume={5},
  number={CSCW2},
  pages={1--31},
  year={2021},
  publisher={ACM, New York, NY, USA}
}

@article{chen2025echomind,
  title={Echomind: supporting real-time complex problem discussions through human-ai collaborative facilitation},
  author={Chen, Weihao and Yu, Chun and Wang, Yukun and Chen, Meizhu and Xu, Yipeng and Shi, Yuanchun},
  journal={Proceedings of the ACM on Human-Computer Interaction},
  volume={9},
  number={7},
  pages={1--38},
  year={2025},
  publisher={ACM, New York, NY, USA}
}

@article{chen2025meetmap,
  title={Meetmap: Real-time collaborative dialogue mapping with LLMs in online meetings},
  author={Chen, Xinyue and Yap, Nathan and Lu, Xinyi and Gunal, Aylin and Wang, Xu},
  journal={Proceedings of the ACM on Human-Computer Interaction},
  volume={9},
  number={2},
  pages={1--35},
  year={2025},
  publisher={ACM, New York, NY, USA}
}

@article{tessler2024ai,
  title={AI can help humans find common ground in democratic deliberation},
  author={Tessler, Michael Henry and Bakker, Michiel A and Jarrett, Daniel and Sheahan, Hannah and Chadwick, Martin J and Koster, Raphael and Evans, Georgina and Campbell-Gillingham, Lucy and Collins, Tantum and Parkes, David C and others},
  journal={Science},
  volume={386},
  number={6719},
  pages={eadq2852},
  year={2024},
  publisher={American Association for the Advancement of Science}
}

@inproceedings{horvitz1999principles,
  title={Principles of mixed-initiative user interfaces},
  author={Horvitz, Eric},
  booktitle={Proceedings of the SIGCHI conference on Human Factors in Computing Systems},
  pages={159--166},
  year={1999}
}

@article{mao2024multi,
  title={Multi-user chat assistant (MUCA): a framework using LLMS to facilitate group conversations},
  author={Mao, Manqing and Ting, Paishun and Xiang, Yijian and Xu, Mingyang and Chen, Julia and Lin, Jianzhe},
  journal={arXiv preprint arXiv:2401.04883},
  year={2024}
}

@misc{shen2026groupgpttokenefficientprivacypreservingagentic,
      title={GroupGPT: A Token-efficient and Privacy-preserving Agentic Framework for Multi-User Chat Assistant}, 
      author={Zhuokang Shen and Yifan Wang and Hanyu Chen and Yunhang Shen and Wenxuan Huang and Gaoqi He and Jiao Xie and Rongrong Ji and Shaohui Lin},
      year={2026},
      eprint={2603.01059},
      archivePrefix={arXiv},
      primaryClass={cs.CL},
      url={https://arxiv.org/abs/2603.01059}, 
}

@inproceedings{jhamtani2025llm,
  title={LLM agents for coordinating multi-user information gathering},
  author={Jhamtani, Harsh and Andreas, Jacob and Van Durme, Benjamin},
  booktitle={Findings of the Association for Computational Linguistics: ACL 2025},
  pages={17800--17826},
  year={2025}
}

@article{yang2026proact,
  title={ProACT: Towards Breakdown-Aware Proactive Agent in Multi-User Collaboration},
  author={Yang, Shu and Xu, Difei and Pei, Jiaxin and Wang, Di},
  journal={arXiv preprint arXiv:2607.03730},
  year={2026}
}

@article{schelble2026should,
  title={Should AI Teammates Give All the Answers? Examining the Role of Different AI Information-Sharing Techniques on Team Cognition in Human-AI Teams},
  author={Schelble, Beau G and Mallick, Rohit and Hauptman, Allyson and McNeese, Nathan},
  journal={International Journal of Human--Computer Interaction},
  volume={42},
  number={4},
  pages={2463--2488},
  year={2026},
  publisher={Taylor \& Francis}
}

@article{schelble2022let,
  title={Let's think together! Assessing shared mental models, performance, and trust in human-agent teams},
  author={Schelble, Beau G and Flathmann, Christopher and McNeese, Nathan J and Freeman, Guo and Mallick, Rohit},
  journal={Proceedings of the ACM on Human-Computer Interaction},
  volume={6},
  number={GROUP},
  pages={1--29},
  year={2022},
  publisher={ACM, New York, NY, USA}
}

@article{riedl2026cognitive,
  title={Cognitive Spillover in Human--AI Teams},
  author={Riedl, Christoph and Savage, Saiph and Zvelebilova, Josie},
  journal={ACM Transactions on Computer-Human Interaction},
  volume={33},
  number={3},
  pages={1--33},
  year={2026},
  publisher={ACM, New York, NY}
}

@article{andrews2023role,
  title={The role of shared mental models in human-AI teams: a theoretical review},
  author={Andrews, Robert W and Lilly, J Mason and Srivastava, Divya and Feigh, Karen M},
  journal={Theoretical Issues in Ergonomics Science},
  volume={24},
  number={2},
  pages={129--175},
  year={2023},
  publisher={Taylor \& Francis}
}

@article{cooke2013interactive,
  title={Interactive team cognition},
  author={Cooke, Nancy J and Gorman, Jamie C and Myers, Christopher W and Duran, Jasmine L},
  journal={Cognitive science},
  volume={37},
  number={2},
  pages={255--285},
  year={2013},
  publisher={Wiley Online Library}
}

@article{li2023camel,
  title={Camel: Communicative agents for" mind" exploration of large language model society},
  author={Li, Guohao and Hammoud, Hasan and Itani, Hani and Khizbullin, Dmitrii and Ghanem, Bernard},
  journal={Advances in neural information processing systems},
  volume={36},
  pages={51991--52008},
  year={2023}
}

@article{wu2023autogen,
  title={Autogen: Enabling next-gen llm applications via multi-agent conversation},
  author={Wu, Qingyun and Bansal, Gagan and Zhang, Jieyu and Wu, Yiran and Li, Beibin and Zhu, Erkang and Jiang, Li and Zhang, Xiaoyun and Zhang, Shaokun and Liu, Jiale and others},
  journal={arXiv preprint arXiv:2308.08155},
  year={2023}
}

@inproceedings{hong2024metagpt,
  title={MetaGPT: Meta programming for a multi-agent collaborative framework},
  author={Hong, Sirui and Zhuge, Mingchen and Chen, Jonathan and Zheng, Xiawu and Cheng, Yuheng and Wang, Jinlin and Zhang, Ceyao and Yau, Steven and Lin, Zijuan and Zhou, Liyang and others},
  booktitle={International Conference on Learning Representations},
  volume={2024},
  pages={23247--23275},
  year={2024}
}

@inproceedings{qian2024chatdev,
  title={Chatdev: Communicative agents for software development},
  author={Qian, Chen and Liu, Wei and Liu, Hongzhang and Chen, Nuo and Dang, Yufan and Li, Jiahao and Yang, Cheng and Chen, Weize and Su, Yusheng and Cong, Xin and others},
  booktitle={Proceedings of the 62nd annual meeting of the association for computational linguistics (volume 1: Long papers)},
  pages={15174--15186},
  year={2024}
}

@article{liu2023dynamic,
  title={A dynamic LLM-powered agent network for task-oriented agent collaboration},
  author={Liu, Zijun and Zhang, Yanzhe and Li, Peng and Liu, Yang and Yang, Diyi},
  journal={arXiv preprint arXiv:2310.02170},
  year={2023}
}

@inproceedings{das2019tarmac,
  title={Tarmac: Targeted multi-agent communication},
  author={Das, Abhishek and Gervet, Th{\'e}ophile and Romoff, Joshua and Batra, Dhruv and Parikh, Devi and Rabbat, Mike and Pineau, Joelle},
  booktitle={International Conference on machine learning},
  pages={1538--1546},
  year={2019},
  organization={PMLR}
}

@inproceedings{zhang2025cut,
  title={Cut the crap: An economical communication pipeline for llm-based multi-agent systems},
  author={Zhang, Guibin and Yue, Yanwei and Li, Zhixun and Yun, Sukwon and Wan, Guancheng and Wang, Kun and Cheng, Dawei and Yu, Jeffrey and Chen, Tianlong},
  booktitle={International Conference on Learning Representations},
  volume={2025},
  pages={75389--75428},
  year={2025}
}

@article{foerster2016learning,
  title={Learning to communicate with deep multi-agent reinforcement learning},
  author={Foerster, Jakob and Assael, Ioannis Alexandros and De Freitas, Nando and Whiteson, Shimon},
  journal={Advances in neural information processing systems},
  volume={29},
  year={2016}
}

@book{Nissenbaum_2009,
  title={Privacy in Context: Technology, Policy, and the Integrity of Social Life},
  author={Nissenbaum, Helen},
  year={2009},
  publisher={Stanford University Press},
  isbn={9780804772891},
  doi={10.1515/9780804772891},
  url={https://www.degruyterbrill.com/document/doi/10.1515/9780804772891/html}
}

@misc{johnson2026aimprivacyawareinteroperablememory,
  title={{AIM}: A Privacy-Aware Interoperable Memory Framework for Multi-Agent Multi-User {LLM} Systems},
  author={Johnson, Zachary and Kumankumah, Nigel Boachie and Chatterjee, Somya and Sathyamurthi, Tejas and Chen, Min and Li, Xinyi Alice and Wang, Xiao and Gelchie, Emily Morgan and Lin, Jessica and Hasan, Sadid A. and Vesal, Sulaiman},
  howpublished={arXiv:2609.12320},
  year={2026},
  archivePrefix={arXiv},
  eprint={2609.12320},
  primaryClass={cs.AI},
  url={https://arxiv.org/abs/2609.12320}
}

@misc{yang2026multiuserlargelanguagemodel,
  title={Multi-User Large Language Model Agents},
  author={Yang, Shu and Zhu, Shenzhe and Zhu, Hao and Enríquez, José Ramón and Wang, Di and Pentland, Alex and Bakker, Michiel A. and Pei, Jiaxin},
  howpublished={arXiv:2604.08567},
  year={2026},
  archivePrefix={arXiv},
  eprint={2604.08567},
  primaryClass={cs.CL},
  url={https://arxiv.org/abs/2604.08567}
}

@inproceedings{ICLR2024_08305d8b,
  title={Can {LLMs} Keep a Secret? Testing Privacy Implications of Language Models via Contextual Integrity Theory},
  author={Mireshghallah, Niloofar and Kim, Hyunwoo and Zhou, Xuhui and Tsvetkov, Yulia and Sap, Maarten and Shokri, Reza and Choi, Yejin},
  booktitle={International Conference on Learning Representations},
  year={2024},
  pages={1892--1915},
  url={https://proceedings.iclr.cc/paper_files/paper/2024/hash/08305d8b2ddab98932c163ea73df065f-Abstract-Conference.html}
}

@inproceedings{ICLR2026_9a2bcfaf,
  title={{CIMemories}: A Compositional Benchmark For Contextual Integrity In {LLMs}},
  author={Mireshghallah, Niloofar and Mangaokar, Neal and Kokhlikyan, Narine and Zharmagambetov, Arman and Zaheer, Manzil and Mahloujifar, Saeed and Chaudhuri, Kamalika},
  booktitle={International Conference on Learning Representations},
  year={2026},
  pages={95513--95532},
  url={https://proceedings.iclr.cc/paper_files/paper/2026/hash/9a2bcfaf383638e166162a25b6dff125-Abstract-Conference.html}
}

@inproceedings{Segal_2025,
  title={{DOMBA}: Double Model Balancing for Access-Controlled Language Models via Minimum-Bounded Aggregation},
  author={Segal, Tom and Shabtai, Asaf and Elovici, Yuval},
  booktitle={Proceedings of the AAAI Conference on Artificial Intelligence},
  year={2025},
  volume={39},
  number={23},
  pages={25101--25109},
  publisher={Association for the Advancement of Artificial Intelligence (AAAI)},
  doi={10.1609/aaai.v39i23.34695},
  url={https://ojs.aaai.org/index.php/AAAI/article/view/34695}
}

@misc{lahjouji2026agentsknowmuchdatacentric,
  title={Agents That Know Too Much: A Data-Centric Survey of Privacy in {LLM} Agents},
  author={Lahjouji, Nada and Colaco, Ashwin Gerard},
  howpublished={arXiv:2606.26627},
  year={2026},
  archivePrefix={arXiv},
  eprint={2606.26627},
  primaryClass={cs.CR},
  url={https://arxiv.org/abs/2606.26627}
}

@inproceedings{Benthall_2024,
  title={Integrating Differential Privacy and Contextual Integrity},
  author={Benthall, Sebastian and Cummings, Rachel},
  booktitle={Proceedings of the Symposium on Computer Science and Law},
  year={2024},
  pages={9--15},
  publisher={ACM},
  doi={10.1145/3614407.3643702},
  url={https://dl.acm.org/doi/10.1145/3614407.3643702}
}

@inproceedings{Tran_2025,
  title={Understanding Privacy Norms Around {LLM}-Based Chatbots: A Contextual Integrity Perspective},
  author={Tran, Sarah and Lu, Hongfan and Slaughter, Isaac and Herman, Bernease and Dangol, Aayushi and Fu, Yue and Chen, Lufei and Gebreyohannes, Biniyam and Howe, Bill and Hiniker, Alexis and Weber, Nicholas and Wolfe, Robert},
  booktitle={Proceedings of the AAAI/ACM Conference on AI, Ethics, and Society},
  year={2025},
  volume={8},
  number={3},
  pages={2522--2534},
  publisher={Association for the Advancement of Artificial Intelligence (AAAI)},
  doi={10.1609/aies.v8i3.36735},
  url={https://ojs.aaai.org/index.php/AIES/article/view/36735}
}

@misc{groschupp2026llmsmakepersonalizedaccess,
  title={Can {LLMs} Make (Personalized) Access Control Decisions?},
  author={Groschupp, Friederike and Lain, Daniele and Dhar, Aritra and Lazier, Lara Magdalena and Čapkun, Srdjan},
  howpublished={arXiv:2511.20284},
  year={2025},
  archivePrefix={arXiv},
  eprint={2511.20284},
  primaryClass={cs.CR},
  url={https://arxiv.org/abs/2511.20284}
}

@inproceedings{NEURIPS2025_c9826b9e,
  title={{AgentDAM}: Privacy Leakage Evaluation for Autonomous Web Agents},
  author={Zharmagambetov, Arman and Guo, Chuan and Evtimov, Ivan and Pavlova, Maya and Salakhutdinov, Ruslan and Chaudhuri, Kamalika},
  booktitle={Advances in Neural Information Processing Systems},
  year={2025},
  volume={38},
  pages={153145--153170},
  publisher={Neural Information Processing Systems Foundation, Inc. (NeurIPS)},
  doi={10.52202/085713-4609},
  url={https://proceedings.neurips.cc/paper_files/paper/2025/hash/c9826b9ea5e1b49b256329934a578d83-Abstract-Datasets_and_Benchmarks_Track.html}
}

@inproceedings{huang-etal-2026-need,
  title={Need to Know: Contextual-Integrity-Grounded Query Rewriting for Privacy-Conscious {LLM} Delegation},
  author={Huang, Xinyue and Yang, Wenyuan and Cao, Xiaochun},
  booktitle={Proceedings of the 2026 Conference on Empirical Methods in Natural Language Processing},
  year={2026},
  pages={6904--6919},
  publisher={Association for Computational Linguistics},
  doi={10.18653/2026.emnlp-main.300},
  url={https://aclanthology.org/2026.emnlp-main.300/}
}

@inproceedings{hui-etal-2026-privacy,
  title={Privacy-R1: Privacy-Aware Multi-{LLM} Agent Collaboration via Reinforcement Learning},
  author={Hui, Zheng and Dong, Yijiang River and Sivapiromrat, Sanhanat and Shareghi, Ehsan and Collier, Nigel},
  booktitle={Proceedings of the 64th Annual Meeting of the Association for Computational Linguistics (Volume 1: Long Papers)},
  year={2026},
  pages={45924--45937},
  publisher={Association for Computational Linguistics},
  doi={10.18653/v1/2026.acl-long.2130},
  url={https://aclanthology.org/2026.acl-long.2130/}
}

@inproceedings{wang-etal-2025-privacy,
  title={Privacy in Action: Towards Realistic Privacy Mitigation and Evaluation for {LLM}-Powered Agents},
  author={Wang, Shouju and Yu, Fenglin and Liu, Xirui and Qin, Xiaoting and Zhang, Jue and Lin, Qingwei and Zhang, Dongmei and Rajmohan, Saravan},
  booktitle={Findings of the Association for Computational Linguistics: EMNLP 2025},
  year={2025},
  pages={17055--17074},
  publisher={Association for Computational Linguistics},
  doi={10.18653/v1/2025.findings-emnlp.925},
  url={https://aclanthology.org/2025.findings-emnlp.925/}
}

@misc{biechy2026privacyskillsprivacyguidanceshapes,
  title={{PrivacySkills}: How Privacy Guidance Shapes Source Selection in {LLM} Agents},
  author={Biechy, Lucas and Eichler, Cédric and Arcolezi, Héber H. and Anciaux, Nicolas},
  howpublished={arXiv:2609.35937},
  year={2026},
  archivePrefix={arXiv},
  eprint={2609.35937},
  primaryClass={cs.CR},
  url={https://arxiv.org/abs/2609.35937}
}

@misc{bhardwaj2026superlocalmemoryprivacypreservingmultiagentmemory,
  title={{SuperLocalMemory}: Privacy-Preserving Multi-Agent Memory with Bayesian Trust Defense Against Memory Poisoning},
  author={Bhardwaj, Varun Pratap},
  howpublished={arXiv:2603.02240},
  year={2026},
  archivePrefix={arXiv},
  eprint={2603.02240},
  primaryClass={cs.AI},
  url={https://arxiv.org/abs/2603.02240}
}

@inproceedings{320675,
  title={{FragFuse}: Bypassing Access Control of Large Language Model Agents via {Memory-Based} Query Fragmentation and Fusion},
  author={Zixin Rao and Wentian Zhu and Chan Aristella Lu and Zhaorun Chen and Wei Niu and Le Guan and Bo Li and Zhen Xiang},
  booktitle={35th USENIX Security Symposium (USENIX Security 26)},
  year={2026},
  pages={4761--4780},
  url={https://www.usenix.org/conference/usenixsecurity26/presentation/rao}
}

@inproceedings{ICLR2026_6529ad2d,
  title={Pisces: Cryptography-based Private Retrieval-Augmented Generation with Dual-Path Retrieval},
  author={Liang, Xiaojian and Song, Lushan and Du, Shishuai and Zhu, Weicheng and Faith, Tan and Sim, Jun Jie and Jin, Haibing and Wu, Zhenghao and Liu, Yingting and Zhang, Xin and Yang, Jiangming and Duan, Pu},
  booktitle={International Conference on Learning Representations},
  year={2026},
  pages={61885--61904},
  url={https://proceedings.iclr.cc/paper_files/paper/2026/hash/6529ad2d7e2cf7bbc76785684b794d57-Abstract-Conference.html}
}

@inproceedings{mori-etal-2026-differentially,
  title={Differentially Private Synthetic Text Generation for Retrieval-Augmented Generation ({RAG})},
  author={Mori, Junki and Kakizaki, Kazuya and Miyagawa, Taiki and Sakuma, Jun},
  booktitle={Findings of the Association for Computational Linguistics: ACL 2026},
  year={2026},
  pages={1216--1235},
  publisher={Association for Computational Linguistics},
  doi={10.18653/v1/2026.findings-acl.62},
  url={https://aclanthology.org/2026.findings-acl.62/}
}

@misc{cryptoeprint:2025/2216,
  title={{AgentCrypt}: Advancing Privacy and (Secure) Computation in {AI} Agent Collaboration},
  author={Harish Karthikeyan and Yue Guo and Leo de Castro and Antigoni Polychroniadou and Leo Ardon and Udari Madhushani Sehwag and Sumitra Ganesh and Manuela Veloso},
  howpublished={IACR Cryptology ePrint Archive, Paper 2025/2216},
  year={2025},
  url={https://eprint.iacr.org/2025/2216}
}

@inproceedings{NEURIPS2025_754612bd,
  title={Permissioned {LLMs}: Enforcing Access Control in Large Language Models},
  author={Jayaraman, Bargav and Marathe, Virendra and Mozaffari, Hamid and Shen, William and Kenthapadi, Krishnaram},
  booktitle={Advances in Neural Information Processing Systems},
  year={2025},
  volume={38},
  pages={81743--81773},
  publisher={Neural Information Processing Systems Foundation, Inc. (NeurIPS)},
  doi={10.52202/085713-2731},
  url={https://proceedings.neurips.cc/paper_files/paper/2025/hash/754612bde73a8b65ad8743f1f6d8ddf6-Abstract-Conference.html}
}

@inproceedings{klisura2026role,
  title={Role-Conditioned Refusals: Evaluating Access Control Reasoning in Large Language Models},
  author={Klisura, Đorđe and Khoury, Joseph and Kundu, Ashish and Krishnan, Ram and Rios, Anthony},
  booktitle={Findings of the Association for Computational Linguistics: EACL 2026},
  year={2026},
  pages={6018--6034},
  publisher={Association for Computational Linguistics},
  doi={10.18653/v1/2026.findings-eacl.316},
  url={https://aclanthology.org/2026.findings-eacl.316/}
}

@misc{alpay2026agentsecbenchmeasuringpromptinjection,
  title={{AgentSecBench}: Measuring Prompt Injection, Privacy Leakage, and Tool-Use Integrity in {LLM} Agents},
  author={Alpay, Faruk and Alpay, Taylan},
  howpublished={arXiv:2605.26269},
  year={2026},
  archivePrefix={arXiv},
  eprint={2605.26269},
  primaryClass={cs.CR},
  url={https://arxiv.org/abs/2605.26269}
}

@inproceedings{li-etal-2025-privaci,
  title={{PrivaCI}-Bench: Evaluating Privacy with Contextual Integrity and Legal Compliance},
  author={Li, Haoran and Hu, Wenbin and Jing, Huihao and Chen, Yulin and Hu, Qi and Han, Sirui and Chu, Tianshu and Hu, Peizhao and Song, Yangqiu},
  booktitle={Proceedings of the 63rd Annual Meeting of the Association for Computational Linguistics (Volume 1: Long Papers)},
  year={2025},
  pages={10544--10559},
  publisher={Association for Computational Linguistics},
  doi={10.18653/v1/2025.acl-long.518},
  url={https://aclanthology.org/2025.acl-long.518/}
}

@misc{tamber2026privacyaligncontextualprivacyalignment,
  title={{PrivacyAlign}: Contextual Privacy Alignment for {LLM} Agents},
  author={Tamber, Manveer Singh and Puri, Abhay and Brunet, Marc-Etienne and Taslakian, Perouz and Lin, Jimmy and Gella, Spandana},
  howpublished={arXiv:2606.21710},
  year={2026},
  archivePrefix={arXiv},
  eprint={2606.21710},
  primaryClass={cs.CL},
  url={https://arxiv.org/abs/2606.21710}
}

@article{Yagoubi_2026,
  title={{AgentLeak}: A Benchmark for Internal-Channel Privacy Leakage in Multi-Agent {LLM} Systems},
  author={Yagoubi, Faouzi El and Badu-Marfo, Godwin and Mallah, Ranwa Al},
  journal={IEEE Access},
  year={2026},
  volume={14},
  pages={94960--94978},
  publisher={Institute of Electrical and Electronics Engineers (IEEE)},
  doi={10.1109/access.2026.3704541},
  url={https://ieeexplore.ieee.org/document/11569042/}
}

@misc{gupta2026pisasbenchmarkingcontextualintegrity,
  title={{PiSAs}: Benchmarking Contextual Integrity in Multi-User Agentic Systems},
  author={Gupta, Shubham and Sepahvand, Nazanin Mohammadi and Kumar, Abhinav and Subakan, Cem and Gella, Spandana and Noël, Pierre-André and Taslakian, Perouz and Bagdasarian, Eugene and Zantedeschi, Valentina},
  howpublished={arXiv:2607.05318},
  year={2026},
  archivePrefix={arXiv},
  eprint={2607.05318},
  primaryClass={cs.MA},
  url={https://arxiv.org/abs/2607.05318}
}

@article{kim2021moderator,
  title={Moderator Chatbot for Deliberative Discussion: Effects of Discussion Structure and Discussant Facilitation},
  author={Kim, Soomin and Eun, Jinsu and Seering, Joseph and Lee, Joonhwan},
  journal={Proceedings of the ACM on Human-Computer Interaction},
  year={2021},
  volume={5},
  number={CSCW1},
  pages={1--26},
  publisher={Association for Computing Machinery (ACM)},
  doi={10.1145/3449161},
  url={https://dl.acm.org/doi/10.1145/3449161}
}

@IEEEtranBSTCTL{compactNoDash,
  CTLdash_repeated_names = "no"
}

@article{grosz1996sharedplans,
  title={Collaborative plans for complex group action},
  author={Grosz, Barbara J and Kraus, Sarit},
  journal={Artif. Intell.},
  year={1996},
  publisher={Elsevier}
}

@article{cohen1990intention,
  author = {Philip R. Cohen and Hector J. Levesque},
  title = {{Intention is choice with commitment}},
  year = {1990},
  journal = {Artif. Intell.}
}

@article{cheng2026grouptravelbenchbenchmarkingllmagents,
  title={{GroupTravelBench}: Benchmarking {LLM} Agents on Multi-Person Travel Planning},
  author={Cheng, Xiang and Hu, Yulan and others},
  journal={arXiv preprint},
  year={2026}
}

@article{lin2024dialogue,
  title={Decision-oriented dialogue for human-{AI} collaboration},
  author={Lin, Jessy and Tomlin, Nicholas and others},
  journal={Trans. Assoc. Comput. Linguist.},
  year={2024},
  publisher={MIT Press}
}

@article{papachristou2023collective,
  author={Papachristou, Marios and Yang, Longqi and others},
  title={{Leveraging Large Language Models for Collective Decision-Making}},
  journal={Proc. ACM Hum.-Comput. Interact.},
  year={2025}
}

@inproceedings{wang2023planandsolve,
  author={Wang, Lei and Xu, Wanyu and others},
  title={{Plan-and-Solve Prompting: Improving Zero-Shot Chain-of-Thought Reasoning by Large Language Models}},
  booktitle={ACL},
  year={2023}
}

@inproceedings{yao2023tree,
  author={Yao, Shunyu and Yu, Dian and others},
  title={{Tree of Thoughts: Deliberate Problem Solving with Large Language Models}},
  booktitle={NeurIPS},
  year={2023}
}

@inproceedings{prasad2023adapt,
  author={Prasad, Archiki and Koller, Alexander and others},
  title={{ADaPT: As-Needed Decomposition and Planning with Language Models}},
  booktitle={Findings of NAACL},
  year={2024}
}

@book{ghallab2004planning,
  author={Malik Ghallab and Dana Nau and others},
  title={{Automated Planning: Theory and Practice}},
  publisher={Morgan Kaufmann},
  year={2004}
}

@article{torreno2017cooperative,
  author = {Alejandro Torreño and Eva Onaindia and others},
  title = {{Cooperative Multi-Agent Planning: A Survey}},
  year = {2017},
  journal = {ACM Comput. Surv.}
}

@inproceedings{tantakoun2025formalizers,
  author = {Marcus Tantakoun and Christian Muise and others},
  title = {{LLMs as Planning Formalizers: A Survey for Leveraging Large Language Models to Construct Automated Planning Models}},
  year = {2025},
  booktitle = {Findings of ACL}
}

@article{liu2023llmp,
  author={Liu, Bo and Jiang, Yuqian and others},
  title={{LLM+P: Empowering Large Language Models with Optimal Planning Proficiency}},
  journal={arXiv preprint},
  year={2023}
}

@inproceedings{kambhampati2024llmmodulo,
  author={Kambhampati, Subbarao and Valmeekam, Karthik and others},
  title={{LLMs Can't Plan, But Can Help Planning in LLM-Modulo Frameworks}},
  booktitle={ICML},
  year={2024}
}

@article{gerkey2004allocation,
  author = {Brian P. Gerkey and Maja J. Matari{\'c}},
  title = {{A Formal Analysis and Taxonomy of Task Allocation in Multi-Robot Systems}},
  year = {2004},
  journal = {Int. J. Robot. Res.}
}

@article{smith1980contractnet,
  author = {Reid G. Smith},
  title = {{The Contract Net Protocol: High-Level Communication and Control in a Distributed Problem Solver}},
  year = {1980},
  journal = {IEEE Trans. Comput.}
}

@article{dias2006market,
  author = {M.B. Dias and R. Zlot and others},
  title = {{Market-Based Multirobot Coordination: A Survey and Analysis}},
  year = {2006},
  journal = {Proc. IEEE}
}

@article{saaty1990ahp,
  author = {Thomas L. Saaty},
  title = {{How to make a decision: The analytic hierarchy process}},
  year = {1990},
  journal = {Eur. J. Oper. Res.}
}

@article{dalkey1963delphi,
  author = {Norman Dalkey and Olaf Helmer},
  title = {{An Experimental Application of the DELPHI Method to the Use of Experts}},
  year = {1963},
  journal = {Manag. Sci.}
}

@inproceedings{chiang2024devilsadvocate,
  author = {Chun-Wei Chiang and Zhuoran Lu and others},
  title = {{Enhancing AI-Assisted Group Decision Making through LLM-Powered Devil's Advocate}},
  year = {2024},
  booktitle = {IUI}
}

@inproceedings{valmeekam2022radar,
  author = {Karthik Valmeekam and Sarath Sreedharan and others},
  title = {{RADAR-X: An Interactive Mixed Initiative Planning Interface Pairing Contrastive Explanations and Revised Plan Suggestions}},
  year = {2022},
  booktitle = {ICAPS}
}

@article{aichang2004mapgen,
  title={{MAPGEN}: mixed-initiative planning and scheduling for the {Mars Exploration Rover} mission},
  author={Ai-Chang, Mitchell and Bresina, John and others},
  journal={IEEE Intell. Syst.},
  year={2004},
  publisher={IEEE}
}

@inproceedings{valmeekam2022planbench,
  author={Valmeekam, Karthik and Marquez, Matthew and others},
  title={{PlanBench: An Extensible Benchmark for Evaluating Large Language Models on Planning and Reasoning about Change}},
  booktitle={NeurIPS},
  year={2023}
}

@inproceedings{xie2024travelplanner,
  author={Xie, Jian and Zhang, Kai and others},
  title={{TravelPlanner: A Benchmark for Real-World Planning with Language Agents}},
  booktitle={ICML},
  year={2024}
}

@article{lee2026docuteam,
  author={Lee, Heechan and Choi, Juhyeon and others},
  title={{DocuTeam: Mixed-Initiative Multi-Agent Discussions around Evolving Documents}},
  journal={arXiv preprint},
  year={2026}
}

@inproceedings{fox2006stability,
  author = {Maria Fox and Alfonso Gerevini and others},
  title = {{Plan Stability: Replanning versus Plan Repair}},
  booktitle = {ICAPS},
  year = {2006}
}

@article{sen2026chronos,
  title={Chronos: Temporal-Aware Conversational Agents with Structured Event Retrieval for Long-Term Memory},
  author={Sen, Sahil and Lumer, Elias and Gulati, Anmol and Subbiah, Vamse Kumar},
  journal={arXiv preprint arXiv:2603.16862},
  year={2026},
  url={https://arxiv.org/abs/2603.16862}
}

@inproceedings{zhou2026amory,
  title={Amory: Building Coherent Narrative-Driven Agent Memory through Agentic Reasoning},
  author={Zhou, Yue and Guo, Xiaobo and Bayar, Belhassen and Sengamedu, Srinivasan H.},
  booktitle={Proceedings of the 19th Conference of the European Chapter of the Association for Computational Linguistics (Volume 1: Long Papers)},
  pages={3926--3938},
  year={2026},
  publisher={Association for Computational Linguistics},
  doi={10.18653/v1/2026.eacl-long.183},
  url={https://aclanthology.org/2026.eacl-long.183/}
}

@article{rasmussen2025zep,
  title={Zep: A Temporal Knowledge Graph Architecture for Agent Memory},
  author={Rasmussen, Preston and Paliychuk, Pavlo and Beauvais, Travis and Ryan, Jack and Chalef, Daniel},
  journal={arXiv preprint arXiv:2501.13956},
  year={2025},
  url={https://arxiv.org/abs/2501.13956}
}

@article{zheng2026speakermem,
  title={{SpeakerMem}-R1: Speaker-Centered Dual-Track Memory for Multi-Party Dialogue},
  author={Zheng, Haobo and Tang, Tan and Chen, Yan and Wang, Weijie and Wu, Yingcai},
  journal={arXiv preprint arXiv:2609.26780},
  year={2026},
  url={https://arxiv.org/abs/2609.26780}
}

@article{lu2023memochat,
  title={{MemoChat}: Tuning {LLMs} to Use Memos for Consistent Long-Range Open-Domain Conversation},
  author={Lu, Junru and An, Siyu and Lin, Mingbao and Pergola, Gabriele and He, Yulan and Yin, Di and Sun, Xing and Wu, Yunsheng},
  journal={arXiv preprint arXiv:2308.08239},
  year={2023},
  url={https://arxiv.org/abs/2308.08239}
}

@inproceedings{kim2026retrieval,
  title={Retrieval-Augmented Generation with Retrieval-optimized {TRA} Structure},
  author={JungHyoun Kim and Soohyeong Kim and Seok Jun Hwang and Jeonghyeon Park and Yong Suk Choi},
  booktitle={Proceedings of the 2026 Conference on Empirical Methods in Natural Language Processing},
  pages={2735--2762},
  year={2026},
  publisher={Association for Computational Linguistics},
  doi={10.18653/2026.emnlp-main.118},
  url={https://aclanthology.org/2026.emnlp-main.118/}
}

@article{elvir2017remembering,
  title={Remembering a Conversation -- A Conversational Memory Architecture for Embodied Conversational Agents},
  author={Elvir, Miguel and Gonzalez, Avelino J. and Walls, Christopher and Wilder, Bryan},
  journal={Journal of Intelligent Systems},
  volume={26},
  number={1},
  pages={1--21},
  year={2017},
  publisher={Walter de Gruyter GmbH},
  doi={10.1515/jisys-2015-0094},
  url={https://www.degruyterbrill.com/document/doi/10.1515/jisys-2015-0094/html}
}

@article{biswal2026agentsm,
  title={{AgentSM}: Semantic Memory for Agentic Text-to-{SQL}},
  author={Biswal, Asim and Lei, Chuan and Qin, Xiao and Li, Aodong and Narayanaswamy, Balakrishnan and Kraska, Tim},
  journal={arXiv preprint arXiv:2601.15709},
  year={2026},
  url={https://arxiv.org/abs/2601.15709}
}

@inproceedings{park2023generative,
  title={Generative Agents: Interactive Simulacra of Human Behavior},
  author={Park, Joon Sung and O'Brien, Joseph and Cai, Carrie Jun and Morris, Meredith Ringel and Liang, Percy and Bernstein, Michael S.},
  booktitle={Proceedings of the 36th Annual ACM Symposium on User Interface Software and Technology},
  pages={1--22},
  year={2023},
  publisher={ACM},
  doi={10.1145/3586183.3606763},
  url={https://dl.acm.org/doi/10.1145/3586183.3606763}
}

@inproceedings{yang2025coarse,
  title={Coarse-to-Fine Grounded Memory for {LLM} Agent Planning},
  author={Wei Yang and Jinwei Xiao and Hongming Zhang and Qingyang Zhang and Yanna Wang and Bo Xu},
  booktitle={Proceedings of the 2025 Conference on Empirical Methods in Natural Language Processing},
  pages={13029--13056},
  year={2025},
  publisher={Association for Computational Linguistics},
  doi={10.18653/v1/2025.emnlp-main.659},
  url={https://aclanthology.org/2025.emnlp-main.659/}
}

@inproceedings{wang2026samem,
  title={{SAMem}: State-Aware Memory as a Fine-Grained Memory for {LLM} Agents in Decision-Making},
  author={Wang, Tong and Xu, Pei and Cao, Shiyue and Yang, Likun and Li, Daipeng and Jiao, Jianbin and Huang, Kaiqi},
  booktitle={Findings of the Association for Computational Linguistics: ACL 2026},
  pages={14691--14710},
  year={2026},
  publisher={Association for Computational Linguistics},
  doi={10.18653/v1/2026.findings-acl.722},
  url={https://aclanthology.org/2026.findings-acl.722/}
}

@article{shinwari2026memory,
  title={Memory-Augmented Architecture for Long-Term Context Handling in Large Language Models},
  author={Shinwari, Haseeb Ullah Khan and Usama, Muhammad},
  journal={IEEE Transactions on Artificial Intelligence},
  volume={7},
  number={10},
  pages={5830--5837},
  year={2026},
  publisher={Institute of Electrical and Electronics Engineers (IEEE)},
  doi={10.1109/tai.2026.3701680},
  url={https://ieeexplore.ieee.org/document/11554975/}
}

@article{rezazadeh2025collaborative,
  title={Collaborative Memory: Multi-User Memory Sharing in {LLM} Agents with Dynamic Access Control},
  author={Rezazadeh, Alireza and Li, Zichao and Lou, Ange and Zhao, Yuying and Wei, Wei and Bao, Yujia},
  journal={arXiv preprint arXiv:2505.18279},
  year={2025},
  url={https://arxiv.org/abs/2505.18279}
}

@inproceedings{liu2024autonomous,
  title={Autonomous Agents for Collaborative Task under Information Asymmetry},
  author={Liu, Wei and Wang, Chenxi and Wang, Yifei and Xie, Zihao and Qiu, Rennai and Dang, Yufan and Du, Zhuoyun and Chen, Weize and Yang, Cheng and Qian, Chen},
  booktitle={Advances in Neural Information Processing Systems},
  volume={37},
  pages={2734--2765},
  year={2024},
  doi={10.52202/079017-0090},
  url={https://proceedings.neurips.cc/paper/2024/hash/0534abc9e6db91683d82186ef0d68202-Abstract-Conference.html}
}

@inproceedings{wang2026mem,
  title={E-mem: Multi-Agent Based Episodic Context Reconstruction for {LLM} Agent Memory},
  author={Kaixiang Wang and Yidan Lin and Zihan Wang and Bunyod Suvonov and Zhaojiacheng Zhou and Yuxiang Zheng and Jiaxi Cao and Zhiheng Dong and Chentao Wu and Jiong Lou and Jie Li},
  booktitle={International Conference on Machine Learning},
  series={Proceedings of Machine Learning Research},
  pages={128082--128103},
  year={2026},
  publisher={PMLR},
  url={https://proceedings.mlr.press/v306/wang26ee.html}
}

@article{yuen2025intrinsic,
  title={Intrinsic Memory Agents: Heterogeneous Multi-Agent {LLM} Systems through Structured Contextual Memory},
  author={Yuen, Sizhe and Medina, Francisco Gomez and Su, Ting and Du, Yali and Sobey, Adam J.},
  journal={arXiv preprint arXiv:2508.08997},
  year={2025},
  url={https://arxiv.org/abs/2508.08997}
}

@article{piskala2026maple,
  title={{MAPLE}: A Sub-Agent Architecture for Memory, Learning, and Personalization in Agentic {AI} Systems},
  author={Piskala, Deepak Babu},
  journal={arXiv preprint arXiv:2602.13258},
  year={2026},
  url={https://arxiv.org/abs/2602.13258}
}

@article{alake2026oracle,
  title={Oracle Agent Memory as an Enterprise Memory Substrate for Long-Horizon {AI} Agents},
  author={Alake, Richmond and Bernardis, Cesare and Cayet, Paul and Engel, Luca and Hilloulin, Damien and Hong, Sungpack and Hosler, Allen and Kavantzas, Nickolas and Kossyk, Ingo and Le, Son and Patra, Rhicheek and Talamadupula, Kartik and Venzin, Valentin},
  journal={arXiv preprint arXiv:2607.13157},
  year={2026},
  url={https://arxiv.org/abs/2607.13157}
}

@article{pan2026memory,
  title={Memory as Asset: From Agent-centric to Human-centric Memory Management},
  author={Pan, Yanqi and Huang, Qinghao and Yang, Weihao},
  journal={arXiv preprint arXiv:2603.14212},
  year={2026},
  url={https://arxiv.org/abs/2603.14212}
}

@inproceedings{jo2024understanding,
  title={Understanding the Impact of Long-Term Memory on Self-Disclosure with Large Language Model-Driven Chatbots for Public Health Intervention},
  author={Jo, Eunkyung and Jeong, Yuin and Park, Sohyun and Epstein, Daniel A. and Kim, Young-Ho},
  booktitle={Proceedings of the CHI Conference on Human Factors in Computing Systems},
  pages={1--21},
  year={2024},
  publisher={ACM},
  doi={10.1145/3613904.3642420},
  url={https://dl.acm.org/doi/10.1145/3613904.3642420}
}

@inproceedings{liu2026simplemem,
  title={{SimpleMem}: Efficient Lifelong Memory for {LLM} Agents},
  author={Jiaqi Liu and Yaofeng Su and Peng Xia and Siwei Han and Zeyu Zheng and Cihang Xie and Mingyu Ding and Huaxiu Yao},
  booktitle={International Conference on Machine Learning},
  series={Proceedings of Machine Learning Research},
  pages={78500--78513},
  year={2026},
  publisher={PMLR},
  url={https://proceedings.mlr.press/v306/liu26dx.html}
}

@inproceedings{fu2024msi,
  title={{MSI}-Agent: Incorporating Multi-Scale Insight into Embodied Agents for Superior Planning and Decision-Making},
  author={Fu, Dayuan and Qi, Biqing and Gao, Yihuai and Jiang, Che and Dong, Guanting and Zhou, Bowen},
  booktitle={Proceedings of the 2024 Conference on Empirical Methods in Natural Language Processing},
  pages={643--659},
  year={2024},
  publisher={Association for Computational Linguistics},
  doi={10.18653/v1/2024.emnlp-main.38},
  url={https://aclanthology.org/2024.emnlp-main.38/}
}

@inproceedings{ma2026deserves,
  title={What Deserves Memory: Adaptive Memory Distillation for {LLM} Agents},
  author={Ma, Wenquan and Nan, Jiayan and Wu, WenLong},
  booktitle={Proceedings of the 64th Annual Meeting of the Association for Computational Linguistics (Volume 1: Long Papers)},
  pages={34789--34812},
  year={2026},
  publisher={Association for Computational Linguistics},
  doi={10.18653/v1/2026.acl-long.1607},
  url={https://aclanthology.org/2026.acl-long.1607/}
}

@article{wang2025recursively,
  title={Recursively summarizing enables long-term dialogue memory in large language models},
  author={Wang, Qingyue and Fu, Yanhe and Cao, Yanan and Wang, Shuai and Tian, Zhiliang and Ding, Liang},
  journal={Neurocomputing},
  volume={639},
  pages={130193},
  year={2025},
  publisher={Elsevier BV},
  doi={10.1016/j.neucom.2025.130193},
  url={https://linkinghub.elsevier.com/retrieve/pii/S0925231225008653}
}

@inproceedings{fang2026lightmem,
  title={{LightMem}: Lightweight and Efficient Memory-Augmented Generation},
  author={Fang, Jizhan and Deng, Xinle and Xu, Haoming and Jiang, Ziyan and Tang, Yuqi and Xu, Ziwen and Deng, Shumin and Yao, Yunzhi and Wang, Mengru and Qiao, Shuofei and Chen, Huajun and Zhang, Ningyu},
  booktitle={International Conference on Learning Representations},
  pages={98706--98729},
  year={2026},
  url={https://proceedings.iclr.cc/paper_files/paper/2026/hash/a05b72653ec5b473732129829ae04195-Abstract-Conference.html}
}

@inproceedings{li2026timem,
  title={{TiMem}: Temporal-Hierarchical Memory Consolidation for Long-Horizon Conversational Agents},
  author={Kai Li and Xuanqing Yu and Ziyi Ni and Yi Zeng and Yao Xu and Zheqing Zhang and Xin Li and Jitao Sang and Xiaogang Duan and Xuelei Wang and Chengbao Liu and Jie Tan},
  booktitle={Findings of the Association for Computational Linguistics: ACL 2026},
  pages={21700--21720},
  year={2026},
  publisher={Association for Computational Linguistics},
  doi={10.18653/v1/2026.findings-acl.1091},
  url={https://aclanthology.org/2026.findings-acl.1091/}
}

@inproceedings{yu2026agentic,
  title={Agentic Memory: Learning Unified Long-Term and Short-Term Memory Management for Large Language Model Agents},
  author={Yi Yu and Liuyi Yao and Yuexiang Xie and Qingquan Tan and Jiaqi Feng and Yaliang Li and Libing Wu},
  booktitle={Proceedings of the 64th Annual Meeting of the Association for Computational Linguistics (Volume 1: Long Papers)},
  pages={21457--21483},
  year={2026},
  publisher={Association for Computational Linguistics},
  doi={10.18653/v1/2026.acl-long.981},
  url={https://aclanthology.org/2026.acl-long.981/}
}

@inproceedings{butts2026consistent,
  title={Consistent Conversational State for Virtual Agents: Slot-Based Memory for Accurate Fact Retrieval},
  author={Butts, Erica and Daher, Salam},
  booktitle={26th ACM International Conference on Intelligent Virtual Agents},
  year={2026},
  url={https://iva.acm.org/2026/accepted-papers/},
  note={Conference program record}
}

@inproceedings{banerjee2026apex,
  title={{APEX}-{MEM}: Agentic Semi-Structured Memory with Temporal Reasoning for Long-Term Conversational {AI}},
  author={Banerjee, Pratyay and Moshtaghi, Masud and Subramanian, Shivashankar and Misra, Amita and Chadha, Ankit},
  booktitle={Proceedings of the 64th Annual Meeting of the Association for Computational Linguistics (Volume 1: Long Papers)},
  pages={16470--16489},
  year={2026},
  publisher={Association for Computational Linguistics},
  doi={10.18653/v1/2026.acl-long.749},
  url={https://aclanthology.org/2026.acl-long.749/}
}

@inproceedings{souza2025prov,
  title={{PROV}-{AGENT}: Unified Provenance for Tracking {AI} Agent Interactions in Agentic Workflows},
  author={Souza, Renan and Gueroudji, Amal and DeWitt, Stephen and Rosendo, Daniel and Ghosal, Tirthankar and Ross, Robert and Balaprakash, Prasanna and Da Silva, Rafael Ferreira},
  booktitle={2025 IEEE International Conference on eScience (eScience)},
  pages={467--473},
  year={2025},
  publisher={IEEE},
  doi={10.1109/escience65000.2025.00093},
  url={https://ieeexplore.ieee.org/document/11181558/}
}

@article{dos2026esaa,
  title={{ESAA}-Conversational: An Event-Sourced Memory Layer for Continuity, Handoff, and Curation Across Heterogeneous {LLM} Coding Agents},
  author={Filho, Elzo Brito dos Santos},
  journal={arXiv preprint arXiv:2606.23752},
  year={2026},
  url={https://arxiv.org/abs/2606.23752}
}

@article{qian2026evograph,
  title={{EvoGraph}-Mem: Failure-Aware Editable Graph Memory for Long-Term Language Agents},
  author={Qian, Yuxi and Ren, Yuxiang},
  journal={arXiv preprint arXiv:2608.11248},
  year={2026},
  url={https://arxiv.org/abs/2608.11248}
}

@article{orogat2026agent,
  title={Is Agent Memory a Database? Rethinking Data Foundations for Long-Term {AI} Agent Memory},
  author={Orogat, Abdelghny and Mansour, Essam},
  journal={arXiv preprint arXiv:2605.26252},
  year={2026},
  url={https://arxiv.org/abs/2605.26252}
}

@inproceedings{zhong2024memorybank,
  title={{MemoryBank}: Enhancing Large Language Models with Long-Term Memory},
  author={Zhong, Wanjun and Guo, Lianghong and Gao, Qiqi and Ye, He and Wang, Yanlin},
  booktitle={Proceedings of the AAAI Conference on Artificial Intelligence},
  volume={38},
  number={17},
  pages={19724--19731},
  year={2024},
  publisher={Association for the Advancement of Artificial Intelligence (AAAI)},
  doi={10.1609/aaai.v38i17.29946},
  url={https://ojs.aaai.org/index.php/AAAI/article/view/29946}
}

@inproceedings{mi2026darwinian,
  title={Darwinian Memory: A Training-Free Self-Regulating Memory System for {GUI} Agent Evolution},
  author={Hongze Mi and Yibo Feng and Wenjie Lu and Song Cao and Jinyuan Li and Yanming Li and Xuelin Zhang and Haotian Luo and Songyang Peng and He Cui and Tengfei Tian and Jun Fang and Hua Chai and Naiqiang Tan},
  booktitle={International Conference on Machine Learning},
  series={Proceedings of Machine Learning Research},
  pages={88535--88553},
  year={2026},
  publisher={PMLR},
  url={https://proceedings.mlr.press/v306/mi26b.html}
}

@inproceedings{huo2026atommem,
  title={{AtomMem}: Learnable Dynamic Agentic Memory with Atomic Memory Operation},
  author={Huo, Yupeng and Lu, Yaxi and Zhang, Zhong and Chen, Haotian and Lin, Yankai},
  booktitle={Proceedings of the 2026 Conference on Empirical Methods in Natural Language Processing},
  pages={32684--32699},
  year={2026},
  publisher={Association for Computational Linguistics},
  doi={10.18653/2026.emnlp-main.1431},
  url={https://aclanthology.org/2026.emnlp-main.1431/}
}

@inproceedings{huang2023memory,
  title={Memory Sandbox: Transparent and Interactive Memory Management for Conversational Agents},
  author={Huang, Ziheng and Gutierrez, Sebastian and Kamana, Hemanth and Macneil, Stephen},
  booktitle={Adjunct Proceedings of the 36th Annual ACM Symposium on User Interface Software and Technology},
  pages={1--3},
  year={2023},
  publisher={ACM},
  doi={10.1145/3586182.3615796},
  url={https://dl.acm.org/doi/10.1145/3586182.3615796}
}

@inproceedings{xu2026chain,
  title={Chain-of-Memory: Lightweight Memory Construction with Dynamic Evolution for {LLM} Agents},
  author={Xu, Xiucheng and Xu, Bingbing and Xueyun, Tian and Huang, Zihe and Chen, Rongxin and Yunfan, Li and Shen, Huawei},
  booktitle={Proceedings of the 64th Annual Meeting of the Association for Computational Linguistics (Volume 1: Long Papers)},
  pages={11618--11631},
  year={2026},
  publisher={Association for Computational Linguistics},
  doi={10.18653/v1/2026.acl-long.534},
  url={https://aclanthology.org/2026.acl-long.534/}
}

@article{yang2026mace,
  title={{MACE}: Memory-Agent Co-Evolution with Adaptive Memory Graphs for Multi-Agent Systems},
  author={Yang, Kairui and An, Minghao and Li, Xunkai and Yi, Ziheng and Chen, Zekai and He, Guangyuan and Li, Rong-Hua},
  journal={arXiv preprint arXiv:2609.21533},
  year={2026},
  url={https://arxiv.org/abs/2609.21533}
}

@article{packer2023memgpt,
  title={{MemGPT}: Towards {LLMs} as Operating Systems},
  author={Packer, Charles and Wooders, Sarah and Lin, Kevin and Fang, Vivian and Patil, Shishir G. and Stoica, Ion and Gonzalez, Joseph E.},
  journal={arXiv preprint arXiv:2310.08560},
  year={2023},
  url={https://arxiv.org/abs/2310.08560}
}

@inproceedings{wang2023augmenting,
  title={Augmenting Language Models with Long-Term Memory},
  author={Wang, Weizhi and Dong, Li and Cheng, Hao and Liu, Xiaodong and Yan, Xifeng and Gao, Jianfeng and Wei, Furu},
  booktitle={Advances in Neural Information Processing Systems},
  volume={36},
  pages={74530--74543},
  year={2023},
  doi={10.52202/075280-3259},
  url={https://proceedings.neurips.cc/paper/2023/hash/ebd82705f44793b6f9ade5a669d0f0bf-Abstract-Conference.html}
}

@inproceedings{lewis2020retrieval,
  title={Retrieval-Augmented Generation for Knowledge-Intensive {NLP} Tasks},
  author={Lewis, Patrick and Perez, Ethan and Piktus, Aleksandra and Petroni, Fabio and Karpukhin, Vladimir and Goyal, Naman and Küttler, Heinrich and Lewis, Mike and Yih, Wen-tau and Rocktäschel, Tim and Riedel, Sebastian and Kiela, Douwe},
  booktitle={Advances in Neural Information Processing Systems},
  volume={33},
  pages={9459--9474},
  year={2020},
  url={https://proceedings.neurips.cc/paper/2020/hash/6b493230205f780e1bc26945df7481e5-Abstract.html}
}

@inproceedings{mudunuri2026bounded,
  title={Bounded Conversational Memory with Hybrid Retrieval and Evidence Highlighting for Multi-Session Dialogue Systems},
  author={Mudunuri, Manasa and Guntupalli, Chandra Kiran and Pokharel, Shiraj and Patterson, Murray and Kubek, Mario M.},
  booktitle={Proceedings of the 27th Annual Meeting of the Special Interest Group on Discourse and Dialogue},
  pages={786--794},
  year={2026},
  publisher={Association for Computational Linguistics},
  doi={10.18653/v1/2026.sigdial-1.55},
  url={https://aclanthology.org/2026.sigdial-1.55/}
}

@inproceedings{tang2025boosting,
  title={Boosting Retrieval-Augmented Generation with Generation-Augmented Retrieval: A Co-Training Approach},
  author={Tang, Yubao and Zhang, Ruqing and Guo, Jiafeng and de Rijke, Maarten and Fan, Yixing and Cheng, Xueqi},
  booktitle={Proceedings of the 48th International ACM SIGIR Conference on Research and Development in Information Retrieval},
  pages={2441--2451},
  year={2025},
  publisher={ACM},
  doi={10.1145/3726302.3729907},
  url={https://dl.acm.org/doi/10.1145/3726302.3729907}
}

@inproceedings{dong2026apr,
  title={{APR}: Adaptive Personalised Reranking For Conversational Search},
  author={Dong, Shen and Ounis, Iadh and Ganguly, Debasis},
  booktitle={Proceedings of the 49th International ACM SIGIR Conference on Research and Development in Information Retrieval},
  pages={3694--3699},
  year={2026},
  publisher={ACM},
  doi={10.1145/3805712.3809914},
  url={https://dl.acm.org/doi/10.1145/3805712.3809914}
}

@article{pan2026convmemoryv3,
  title={{ConvMemory} v3: A Validity Context Layer for Conversational Memory via Target-Conditioned Relation Verification},
  author={Pan, Taiheng},
  journal={arXiv preprint arXiv:2606.26753},
  year={2026},
  url={https://arxiv.org/abs/2606.26753}
}

@article{abeke2026beyond,
  title={Beyond similarity retrieval: governance fidelity, consistency, and minimality in long-term conversational memory},
  author={Abeke, Oghenenefe and Mohammad, Rasheed and Mahmoud, Haitham},
  journal={International Journal of Data Science and Analytics},
  volume={22},
  number={1},
  pages={328},
  year={2026},
  publisher={Springer International Publishing},
  doi={10.1007/s41060-026-01290-8},
  url={https://link.springer.com/article/10.1007/s41060-026-01290-8}
}

@inproceedings{asai2024self,
  title={Self-{RAG}: Learning to Retrieve, Generate, and Critique through Self-Reflection},
  author={Asai, Akari and Wu, Zeqiu and Wang, Yizhong and Sil, Avi and Hajishirzi, Hannaneh},
  booktitle={International Conference on Learning Representations},
  pages={9112--9141},
  year={2024},
  url={https://proceedings.iclr.cc/paper_files/paper/2024/hash/25f7be9694d7b32d5cc670927b8091e1-Abstract-Conference.html}
}

@inproceedings{huang2026controllable,
  title={Controllable Memory Usage: Balancing Anchoring and Innovation in Long-Term Human--Agent Interaction},
  author={Huang, Zisu and Tian, Muzhao and Wang, Xiaohua and Xu, Jingwen and Guo, Zhengkang and Qian, Qi and Song, Kaitao and Yuan, Jiakang and Lv, Changze and Zheng, Xiaoqing},
  booktitle={Proceedings of the 64th Annual Meeting of the Association for Computational Linguistics (Volume 1: Long Papers)},
  pages={14699--14719},
  year={2026},
  publisher={Association for Computational Linguistics},
  doi={10.18653/v1/2026.acl-long.670},
  url={https://aclanthology.org/2026.acl-long.670/}
}

@article{sheng2026qa,
  title={{QA}-{GraphRAG}: Query-Adaptive Plug-and-Play Retrieval Integration for Graph-based Retrieval-Augmented Generation},
  author={Sheng, Zeang and Sun, Ruihong and Xu, Jiahao and Luo, Hanmei and Chen, Peng and Zhang, Wentao and Cui, Bin},
  journal={Proceedings of the VLDB Endowment},
  volume={19},
  number={9},
  pages={2224--2233},
  year={2026},
  publisher={Association for Computing Machinery (ACM)},
  doi={10.14778/3819518.3819546},
  url={https://www.vldb.org/pvldb/vol19/p2224-sheng.pdf}
}

@inproceedings{abbasiantaeb2026generating,
  title={Generating Multi-Aspect Queries for Conversational Search},
  author={Abbasiantaeb, Zahra and Lupart, Simon and Aliannejadi, Mohammad},
  booktitle={Proceedings of the 19th Conference of the European Chapter of the Association for Computational Linguistics (Volume 1: Long Papers)},
  pages={8201--8217},
  year={2026},
  publisher={Association for Computational Linguistics},
  doi={10.18653/v1/2026.eacl-long.383},
  url={https://aclanthology.org/2026.eacl-long.383/}
}

@inproceedings{mao2023large,
  title={Large Language Models Know Your Contextual Search Intent: A Prompting Framework for Conversational Search},
  author={Mao, Kelong and Dou, Zhicheng and Mo, Fengran and Hou, Jiewen and Chen, Haonan and Qian, Hongjin},
  booktitle={Findings of the Association for Computational Linguistics: EMNLP 2023},
  pages={1211--1225},
  year={2023},
  publisher={Association for Computational Linguistics},
  doi={10.18653/v1/2023.findings-emnlp.86},
  url={https://aclanthology.org/2023.findings-emnlp.86/}
}

@inproceedings{kebir2026rac,
  title={{RAC}: Retrieval-Augmented Clarification for Faithful Conversational Search},
  author={Kebir, Ahmed Rayane and Guigue, Vincent and Said Lhadj, Lynda and Soulier, Laure},
  booktitle={European Conference on Information Retrieval},
  pages={614--628},
  year={2026},
  publisher={Springer, Cham},
  doi={10.1007/978-3-032-21289-4_39},
  url={https://link.springer.com/chapter/10.1007/978-3-032-21289-4_39}
}

@article{liang2026goal,
  title={Goal-Oriented Reasoning for {RAG}-based Memory in Conversational Agentic {LLM} Systems},
  author={Liang, Jiazhou and Toroghi, Armin and Liu, Yifan Simon and Kalarde, Faeze Moradi and Gallagher, Liam and Sanner, Scott},
  journal={arXiv preprint arXiv:2605.12213},
  year={2026},
  url={https://arxiv.org/abs/2605.12213}
}

@article{edge2024local,
  title={From Local to Global: A Graph {RAG} Approach to Query-Focused Summarization},
  author={Edge, Darren and Trinh, Ha and Cheng, Newman and Bradley, Joshua and Chao, Alex and Mody, Apurva and Truitt, Steven and Metropolitansky, Dasha and Ness, Robert Osazuwa and Larson, Jonathan},
  journal={arXiv preprint arXiv:2404.16130},
  year={2024},
  url={https://arxiv.org/abs/2404.16130}
}

@inproceedings{sarthi2024raptor,
  title={{RAPTOR}: Recursive Abstractive Processing for Tree-Organized Retrieval},
  author={Sarthi, Parth and Abdullah, Salman and Tuli, Aditi and Khanna, Shubh and Goldie, Anna and Manning, Christopher},
  booktitle={International Conference on Learning Representations},
  pages={32628--32649},
  year={2024},
  url={https://proceedings.iclr.cc/paper_files/paper/2024/hash/8a2acd174940dbca361a6398a4f9df91-Abstract-Conference.html}
}

@inproceedings{xu2026single,
  title={From Single to Multi-Granularity: Toward Long-Term Memory Association and Selection of Conversational Agents},
  author={Xu, Derong and Wen, Yi and Jia, Pengyue and Zhang, Yingyi and Zhang, Wenlin and Wang, Yichao and Guo, Huifeng and Tang, Ruiming and Zhao, Xiangyu and Chen, Enhong and Xu, Tong},
  booktitle={The Fourteenth International Conference on Learning Representations},
  year={2026},
  url={https://iclr.cc/virtual/2026/poster/10008001}
}

@inproceedings{ye2026h,
  title={H-Mem: Hybrid Multi-Dimensional Memory Management for Long-Context Conversational Agents},
  author={Zihe Ye and Jingyuan Huang and Weixin Chen and Yongfeng Zhang},
  booktitle={Proceedings of the 19th Conference of the European Chapter of the Association for Computational Linguistics (Volume 1: Long Papers)},
  pages={7756--7775},
  year={2026},
  publisher={Association for Computational Linguistics},
  doi={10.18653/v1/2026.eacl-long.363},
  url={https://aclanthology.org/2026.eacl-long.363/}
}

@inproceedings{kim2026agent,
  title={Agent Memory Distillation: Empowering Small {LLM} Agents with Hierarchical Teacher Memory},
  author={Taeil Kim and Kangsan Kim and Sung Ju Hwang},
  booktitle={Findings of the Association for Computational Linguistics: EMNLP 2026},
  pages={51693--51719},
  year={2026},
  publisher={Association for Computational Linguistics},
  doi={10.18653/2026.findings-emnlp.2407},
  url={https://aclanthology.org/2026.findings-emnlp.2407/}
}

@article{zhu2026tm,
  title={{TM}-{RAG}: A Tree-Mapped Retrieval-Augmented generation framework for construction claim report generation},
  author={Zhu, Wentao and Li, Xiao and Wang, Liang and Wang, Juan and Wei, Yinyi},
  journal={Advanced Engineering Informatics},
  volume={69},
  pages={104092},
  year={2026},
  publisher={Elsevier BV},
  doi={10.1016/j.aei.2025.104092},
  url={https://linkinghub.elsevier.com/retrieve/pii/S1474034625009851}
}

@inproceedings{liu2026semantic,
  title={Semantic {XPath}: Structured Agentic Memory Access for Conversational {AI}},
  author={Yifan Simon Liu and Ruifan Wu and Liam Gallagher and Jiazhou Liang and Armin Toroghi and Scott Sanner},
  booktitle={Proceedings of the 64th Annual Meeting of the Association for Computational Linguistics (Volume 3: System Demonstrations)},
  pages={286--296},
  year={2026},
  publisher={Association for Computational Linguistics},
  doi={10.18653/v1/2026.acl-demo.28},
  url={https://aclanthology.org/2026.acl-demo.28/}
}

@article{zhuang2026org,
  title={Org-Agent: Beyond Personal Assistants Towards Organizational Agents},
  author={Zhuang, Luyao and Zhang, Yujing and Hong, Zijin and Xiao, Yilin and Huang, Xiao},
  journal={arXiv preprint arXiv:2609.34392},
  year={2026},
  url={https://arxiv.org/abs/2609.34392}
}

@inproceedings{xu2026mem,
  title={A-Mem: Agentic Memory for {LLM} Agents},
  author={Xu, Wujiang and Liang, Zujie and Mei, Kai and Gao, Hang and Tan, Juntao and Zhang, Yongfeng},
  booktitle={Advances in Neural Information Processing Systems},
  volume={38},
  pages={17577--17604},
  year={2025},
  doi={10.52202/085713-0593},
  url={https://proceedings.neurips.cc/paper_files/paper/2025/hash/19909c36f51abc4856b4560aff3d36d6-Abstract-Conference.html}
}

@inproceedings{jiang2026magma,
  title={{MAGMA}: A Multi-Graph based Agentic Memory Architecture for {AI} Agents},
  author={Jiang, Dongming and Li, Yi and Li, Guanpeng and Li, Bingzhe},
  booktitle={Proceedings of the 64th Annual Meeting of the Association for Computational Linguistics (Volume 1: Long Papers)},
  pages={36848--36865},
  year={2026},
  publisher={Association for Computational Linguistics},
  doi={10.18653/v1/2026.acl-long.1709},
  url={https://aclanthology.org/2026.acl-long.1709/}
}

@inproceedings{gutierrez2024hipporag,
  title={{HippoRAG}: Neurobiologically Inspired Long-Term Memory for Large Language Models},
  author={Gutiérrez, Bernal and Shu, Yiheng and Gu, Yu and Yasunaga, Michihiro and Su, Yu},
  booktitle={Advances in Neural Information Processing Systems},
  volume={37},
  pages={59532--59569},
  year={2024},
  publisher={Neural Information Processing Systems Foundation, Inc. (NeurIPS)},
  doi={10.52202/079017-1902},
  url={https://proceedings.neurips.cc/paper_files/paper/2024/hash/6ddc001d07ca4f319af96a3024f6dbd1-Abstract-Conference.html}
}

@inproceedings{wu2026gam,
  title={{GAM}: Hierarchical Graph-based Agentic Memory for {LLM} Agents},
  author={Wu, Zhaofen and Zhang, Hanrong and Lin, Fulin and Xu, Wujiang and Xu, Xinran and Chen, Yankai and Zou, Henry Peng and Chen, Shaowen and Zhang, Weizhi and Liu, Xue and Yu, Philip S. and Wang, Hongwei},
  booktitle={Proceedings of the 64th Annual Meeting of the Association for Computational Linguistics (Volume 1: Long Papers)},
  pages={34647--34664},
  year={2026},
  publisher={Association for Computational Linguistics},
  doi={10.18653/v1/2026.acl-long.1600},
  url={https://aclanthology.org/2026.acl-long.1600/}
}

@inproceedings{hu2026memory,
  title={Memory Matters More: Event-Centric Memory as a Logic Map for Agent Searching and Reasoning},
  author={Hu, Yuyang and Liu, Jiongnan and Tan, Jiejun and Zhu, Yutao and Dou, Zhicheng},
  booktitle={Findings of the Association for Computational Linguistics: ACL 2026},
  pages={22389--22407},
  year={2026},
  publisher={Association for Computational Linguistics},
  doi={10.18653/v1/2026.findings-acl.1123},
  url={https://aclanthology.org/2026.findings-acl.1123/}
}

@article{lee2025mirror,
  title={{MIRROR}: Multi-party dialogue generation based on interpersonal relationship-aware persona retrieval},
  author={Lee, Seungmi and Shim, Midan and Lee, Kyong-Ho},
  journal={Expert Systems with Applications},
  volume={276},
  pages={127141},
  year={2025},
  publisher={Elsevier BV},
  doi={10.1016/j.eswa.2025.127141},
  url={https://linkinghub.elsevier.com/retrieve/pii/S0957417425007638}
}

@inproceedings{zhang2026towards,
  title={Towards Mixed-Modal Retrieval for Universal Retrieval-Augmented Generation},
  author={Zhang, Chenghao and Dong, Guanting and Yang, Xinyu and Dou, Zhicheng},
  booktitle={Proceedings of the 49th International ACM SIGIR Conference on Research and Development in Information Retrieval},
  pages={2308--2319},
  year={2026},
  publisher={ACM},
  doi={10.1145/3805712.3809716},
  url={https://dl.acm.org/doi/10.1145/3805712.3809716}
}

@article{li2026evimem,
  title={{EviMem}: Evidence-Gap-Driven Iterative Retrieval for Long-Term Conversational Memory},
  author={Li, Yuyang and He, Yime and Zhang, Zeyu and Gong, Dong},
  journal={arXiv preprint arXiv:2604.27695},
  year={2026},
  url={https://arxiv.org/abs/2604.27695}
}

@inproceedings{min2026don,
  title={Don't Scroll Back: Missing-Evidence Memory for Streaming Dialogue Summarization},
  author={Min, Hyangsuk and Song, Hwanjun},
  booktitle={Findings of the Association for Computational Linguistics: EMNLP 2026},
  pages={22728--22760},
  year={2026},
  publisher={Association for Computational Linguistics},
  doi={10.18653/2026.findings-emnlp.1075},
  url={https://aclanthology.org/2026.findings-emnlp.1075/}
}

@article{yuan2026adakg,
  title={{AdaKG}-{RAG}: Adaptive {KG}-guided retrieval-augmented generation with hypothesis-and-verification retrieval for multi-hop question answering},
  author={Yuan, Mengsi and Wang, Tao and Qian, Yurong},
  journal={Journal of King Saud University Computer and Information Sciences},
  volume={38},
  number={6},
  pages={605},
  year={2026},
  publisher={Springer International Publishing},
  doi={10.1007/s44443-026-01028-3},
  url={https://link.springer.com/article/10.1007/s44443-026-01028-3}
}

@article{du2026rag,
  title={A-{RAG}: Scaling Agentic Retrieval-Augmented Generation via Hierarchical Retrieval Interfaces},
  author={Du, Mingxuan and Xu, Benfeng and Zhu, Chiwei and Wang, Shaohan and Wang, Pengyu and Wang, Xiaorui and Mao, Zhendong},
  journal={arXiv preprint arXiv:2602.03442},
  year={2026},
  url={https://arxiv.org/abs/2602.03442}
}

@inproceedings{song2026aligning,
  title={Aligning Extraction and Generation for Robust Retrieval-Augmented Generation},
  author={Song, Hwanjun and Choi, Jeonghwan and Kim, Minseok},
  booktitle={Proceedings of the Nineteenth ACM International Conference on Web Search and Data Mining},
  pages={596--606},
  year={2026},
  publisher={ACM},
  doi={10.1145/3773966.3777939},
  url={https://dl.acm.org/doi/10.1145/3773966.3777939}
}

@article{jaddoa2026tsqa,
  title={{TSQA}: Integrating Text Summarization and Question Answering to Improve Information Retrieval from Documents Using Retrieval-Augmented Generation},
  author={Jaddoa, Ahmed Sami and Karimpour, Jaber and Salehpour, Pedram},
  journal={Information},
  volume={17},
  number={4},
  pages={372},
  year={2026},
  publisher={Multidisciplinary Digital Publishing Institute},
  doi={10.3390/info17040372},
  url={https://www.mdpi.com/2078-2489/17/4/372}
}

@inproceedings{li2026ocr,
  title={{OCR}-Memory: Optical Context Retrieval for Long-Horizon Agent Memory},
  author={Li, Jinze and Zhang, Yang and Yang, Xin and QU, Jiayi and Xu, Jinfeng and Yang, Shuo and Ding, Junhua and Ngai, Edith Cheuk-Han},
  booktitle={Proceedings of the 64th Annual Meeting of the Association for Computational Linguistics (Volume 1: Long Papers)},
  pages={10409--10420},
  year={2026},
  publisher={Association for Computational Linguistics},
  doi={10.18653/v1/2026.acl-long.474},
  url={https://aclanthology.org/2026.acl-long.474/}
}

@article{feng2026m2a,
  title={M2A: Multimodal Memory Agent with Dual-Layer Hybrid Memory for Long-Term Personalized Interactions},
  author={Feng, Junyu and Xu, Binxiao and Chen, Jiayi and Dai, Mengyu and Wu, Cenyang and Li, Haodong and Zeng, Bohan and Xie, Yunliu and Liang, Hao and Lu, Ming and Zhang, Wentao},
  journal={arXiv preprint arXiv:2602.07624},
  year={2026},
  url={https://arxiv.org/abs/2602.07624}
}

@article{li2026visual,
  title={Visual Agentic Memory: Enabling Online Long Video Understanding via Online Indexing, Hierarchical Memory, and Agentic Retrieval},
  author={Li, Aiden Yiliu and Numan, Nels and Steed, Anthony},
  journal={arXiv preprint arXiv:2605.16481},
  year={2026},
  url={https://arxiv.org/abs/2605.16481}
}

@inproceedings{pollack2026colibri,
  title={{CoLIBRi}: Supporting Quotation Through Multi-Modal Retrieval and Conversational Search on Manufacturing Drawings},
  author={Pollack, Jacob and Peter, Lucas and Täschner, Matthias and Ahnert, Carmen},
  booktitle={2026 IEEE 42nd International Conference on Data Engineering (ICDE)},
  pages={3901--3914},
  year={2026},
  publisher={IEEE},
  doi={10.1109/icde65706.2026.00290},
  url={https://ieeexplore.ieee.org/document/11629237/}
}

@inproceedings{zhang2026stable,
  title={Stable-{RAG}: Mitigating Retrieval-Permutation-Induced Hallucinations in Retrieval-Augmented Generation},
  author={Zhang, Qianchi and Zhang, Hainan and Pang, Liang and Zheng, Hong-Wei and Zheng, Zhiming},
  booktitle={Proceedings of the 64th Annual Meeting of the Association for Computational Linguistics (Volume 1: Long Papers)},
  pages={25907--25926},
  year={2026},
  publisher={Association for Computational Linguistics},
  doi={10.18653/v1/2026.acl-long.1188},
  url={https://aclanthology.org/2026.acl-long.1188/}
}

@inproceedings{li2026kga,
  title={{KGA}-{LM}: Representation-Level Grounding for Conversational Search over Knowledge Graphs},
  author={Li, Yunfei and Liu, Chengfei and Zhou, Rui and Xu, Zhiyu and Zhang, Siyu and Wei, Jin},
  booktitle={Proceedings of the 32nd ACM SIGKDD Conference on Knowledge Discovery and Data Mining V.2},
  pages={2873--2884},
  year={2026},
  publisher={ACM},
  doi={10.1145/3770855.3817824},
  url={https://dl.acm.org/doi/10.1145/3770855.3817824}
}

@article{gong2026enhancing,
  title={Enhancing large language models for knowledge graph question answering via multi-granularity knowledge injection and structured reasoning path-augmented prompting},
  author={Gong, Chuanyang and Wei, Zhihua and Tao, Wenhao and Miao, Duoqian},
  journal={Information Processing \& Management},
  volume={63},
  number={4},
  pages={104614},
  year={2026},
  publisher={Elsevier BV},
  doi={10.1016/j.ipm.2026.104614},
  url={https://linkinghub.elsevier.com/retrieve/pii/S0306457326000063}
}

@article{xu2026more,
  title={{MoRE}-{RAG}: Bayesian optimal fusion of multiple retrieval experts for retrieval-augmented generation},
  author={Xu, Jixin and Li, Xingxin and Song, Qingqing and Zhu, Senlin},
  journal={Neurocomputing},
  volume={701},
  pages={134536},
  year={2026},
  publisher={Elsevier BV},
  doi={10.1016/j.neucom.2026.134536},
  url={https://linkinghub.elsevier.com/retrieve/pii/S092523122601934X}
}

@inproceedings{sadowski2026rashomon,
  title={Rashomon Memory: Towards Argumentation-Driven Retrieval for Multi-perspective Agent Memory},
  author={Sadowski, Albert and Chudziak, Jaros{\l}aw A.},
  booktitle={Explainable, Trustworthy, and Responsible {AI} and Multi-Agent Systems},
  series={Lecture Notes in Computer Science},
  volume={16910},
  pages={369--387},
  year={2027},
  publisher={Springer Nature Switzerland},
  address={Cham},
  doi={10.1007/978-3-032-38436-2_19},
  url={https://link.springer.com/chapter/10.1007/978-3-032-38436-2_19},
  note={{EXTRAAMAS} 2026, forthcoming}
}

@inproceedings{huang2026llm,
  title={{LLM}-Generated Text May Harm Your Retrieval! A Robust Detection Strategy for Retrieval-Augmented Generation},
  author={Huang, Zhaoheng and Zhu, Yutao and Wen, Ji-Rong and Dou, Zhicheng},
  booktitle={Proceedings of the 64th Annual Meeting of the Association for Computational Linguistics (Volume 1: Long Papers)},
  pages={31973--31988},
  year={2026},
  publisher={Association for Computational Linguistics},
  doi={10.18653/v1/2026.acl-long.1475},
  url={https://aclanthology.org/2026.acl-long.1475/}
}

@inproceedings{tan2026rag,
  title={{PRA}-{RAG}: Provably Robust Aggregation in Retrieval-Augmented Generation against Retrieval Corruption},
  author={Xue Tan and Yi Zheng and Chang Huo and Yunruo Zhang and Yu Liu and Hao Luan and Zhuyang Yu and Jun Dai and Xiaoyan Sun and Ping Chen},
  booktitle={Findings of the Association for Computational Linguistics: ACL 2026},
  pages={36002--36017},
  year={2026},
  publisher={Association for Computational Linguistics},
  doi={10.18653/v1/2026.findings-acl.1794},
  url={https://aclanthology.org/2026.findings-acl.1794/}
}

@inproceedings{saha2026knowledge,
  title={Knowledge-Aware Self-correction in Language Models via Structured Memory Graphs},
  author={Saha, Swayamjit and Das, Subhabrata and Sangani, Devansh and Chakrabarti, Aritra and Majumder, Niladri},
  booktitle={International Conference on Smart Trends for Information Technology and Computer Communications},
  pages={260--270},
  year={2026},
  publisher={Springer, Cham},
  doi={10.1007/978-3-032-25483-2_26},
  url={https://link.springer.com/chapter/10.1007/978-3-032-25483-2_26}
}

@article{yang2026groupmembench,
  title={{GroupMemBench}: Benchmarking {LLM} Agent Memory in Multi-Party Conversations},
  author={Yang, Jingbo and Lai, Kwei-Herng and Wang, Xiaowen and Chang, Shiyu and Harari, Yaar and Gabrilovich, Evgeniy},
  journal={arXiv preprint arXiv:2605.14498},
  year={2026},
  url={https://arxiv.org/abs/2605.14498}
}

@inproceedings{wu2024longmemeval,
  title={{LongMemEval}: Benchmarking Chat Assistants on Long-Term Interactive Memory},
  author={Wu, Di and Wang, Hongwei and Yu, Wenhao and Zhang, Yuwei and Chang, Kai-Wei and Yu, Dong},
  booktitle={International Conference on Learning Representations},
  pages={86809--86836},
  year={2025},
  url={https://proceedings.iclr.cc/paper_files/paper/2025/hash/d813d324dbf0598bbdc9c8e79740ed01-Abstract-Conference.html}
}

@inproceedings{maharana2024evaluating,
  title={Evaluating Very Long-Term Conversational Memory of {LLM} Agents},
  author={Adyasha Maharana and Dong-Ho Lee and Sergey Tulyakov and Mohit Bansal and Francesco Barbieri and Yuwei Fang},
  booktitle={Proceedings of the 62nd Annual Meeting of the Association for Computational Linguistics (Volume 1: Long Papers)},
  pages={13851--13870},
  year={2024},
  publisher={Association for Computational Linguistics},
  doi={10.18653/v1/2024.acl-long.747},
  url={https://aclanthology.org/2024.acl-long.747/}
}

@inproceedings{he2026memoryarena,
  title={Benchmarking Agent Memory in Interdependent Multi-Session Agentic Tasks},
  author={Zexue He and Yu Wang and Churan Zhi and Yuanzhe Hu and Tzu-Ping Chen and Lang Yin and Ze Chen and Tong Arthur Wu and Siru Ouyang and Zihan Wang and Jiaxin Pei and Julian Mcauley and Yejin Choi and Alex Pentland},
  booktitle={International Conference on Machine Learning},
  series={Proceedings of Machine Learning Research},
  pages={41975--42005},
  year={2026},
  publisher={PMLR},
  url={https://proceedings.mlr.press/v306/he26am.html}
}

@inproceedings{zhang2026memorycd,
  title={{MemoryCD}: Benchmarking Long-Context User Memory of {LLM} Agents for Lifelong Cross-Domain Personalization},
  author={Weizhi Zhang and Xiaokai Wei and Wei-Chieh Huang and Zheng Hui and Chen Wang and Michelle Gong and Philip S. Yu},
  booktitle={Findings of the Association for Computational Linguistics: EMNLP 2026},
  pages={38554--38575},
  year={2026},
  publisher={Association for Computational Linguistics},
  doi={10.18653/2026.findings-emnlp.1804},
  url={https://aclanthology.org/2026.findings-emnlp.1804/}
}

@article{xie2026memorydocdataset,
  title={{MemoryDocDataSet}: A Benchmark for Joint Conversational Memory and Long Document Reasoning},
  author={Xie, Qiyang and Wu, Jialun and He, Xinjie and Liu, Su and Xiao, Shuai and Lin, Zhiyuan and Zhou, Weikai},
  journal={arXiv preprint arXiv:2606.04442},
  year={2026},
  url={https://arxiv.org/abs/2606.04442}
}

@inproceedings{tang2026memoryrewardbench,
  title={{MemoryRewardBench}: Benchmarking Reward Models for Long-Term Memory Management in Large Language Models},
  author={Tang, Zecheng and Ji, Baibei and Sun, Ruoxi and Wang, Haitian and Li, Juntao and Zhang, Min},
  booktitle={Proceedings of the 2026 Conference on Empirical Methods in Natural Language Processing},
  pages={58484--58516},
  year={2026},
  publisher={Association for Computational Linguistics},
  doi={10.18653/2026.emnlp-main.2574},
  url={https://aclanthology.org/2026.emnlp-main.2574/}
}

@article{tanguturi2026atant,
  title={{ATANT} v1.1: Positioning Continuity Evaluation Against Memory, Long-Context, and Agentic-Memory Benchmarks},
  author={Tanguturi, Samuel Sameer},
  journal={arXiv preprint arXiv:2604.10981},
  year={2026},
  url={https://arxiv.org/abs/2604.10981}
}

@inproceedings{jia2025evaluating,
  title={Evaluating the Long-Term Memory of Large Language Models},
  author={Jia, Zixi and Liu, Qinghua and Li, Hexiao and Chen, Yuyan and Liu, Jiqiang},
  booktitle={Findings of the Association for Computational Linguistics: ACL 2025},
  pages={19759--19777},
  year={2025},
  publisher={Association for Computational Linguistics},
  doi={10.18653/v1/2025.findings-acl.1014},
  url={https://aclanthology.org/2025.findings-acl.1014/}
}

@article{gu2026forgetbench,
  title={{ForgetBench}: Benchmarking Forgetting Dynamics of Long-Term Parametric Memory in Language Models},
  author={Gu, Ruxi and Zhang, Zhenliang and Wang, Zilei and Wang, Wei},
  journal={arXiv preprint arXiv:2607.26455},
  year={2026},
  url={https://arxiv.org/abs/2607.26455}
}

@inproceedings{mirzakhmedova2026simulated,
  title={Do Simulated Users Need to Remember? Analyzing the Impact of Memory Models in Conversational Search Evaluation},
  author={Mirzakhmedova, Nailia and Gohsen, Marcel and Kiesel, Johannes and Hagen, Matthias and Stein, Benno},
  booktitle={Proceedings of the 49th International ACM SIGIR Conference on Research and Development in Information Retrieval},
  pages={1359--1370},
  year={2026},
  publisher={ACM},
  doi={10.1145/3805712.3809556},
  url={https://dl.acm.org/doi/10.1145/3805712.3809556}
}

@inproceedings{hu2026evaluating,
  title={Evaluating Long-Horizon Memory for Multi-Party Collaborative Dialogues},
  author={Hu, Chuanrui and Li, Tong and Gao, Xingze and Chen, Hongda and Bai, Yi and Xu, Dannong and Lin, Tianwei and Li, Xiaohong and Han, Yunyun and Pei, Jian and Deng, Yafeng},
  booktitle={Proceedings of the 32nd ACM SIGKDD Conference on Knowledge Discovery and Data Mining V.2},
  pages={9082--9090},
  year={2026},
  publisher={ACM},
  doi={10.1145/3770855.3817589},
  url={https://dl.acm.org/doi/10.1145/3770855.3817589}
}

@inproceedings{abbasiantaeb2025conversational,
  title={Conversational Gold: Evaluating Personalized Conversational Search System Using Gold Nuggets},
  author={Abbasiantaeb, Zahra and Lupart, Simon and Azzopardi, Leif and Dalton, Jeffrey and Aliannejadi, Mohammad},
  booktitle={Proceedings of the 48th International ACM SIGIR Conference on Research and Development in Information Retrieval},
  pages={3455--3465},
  year={2025},
  publisher={ACM},
  doi={10.1145/3726302.3730316},
  url={https://dl.acm.org/doi/10.1145/3726302.3730316}
}

@inproceedings{cheng2025ragtrace,
  title={{RAGTrace}: Understanding and Refining Retrieval-Generation Dynamics in Retrieval-Augmented Generation},
  author={Cheng, Sizhe and Li, Jiaping and Wang, Huanchen and Ma, Yuxin},
  booktitle={Proceedings of the 38th Annual ACM Symposium on User Interface Software and Technology},
  pages={1--20},
  year={2025},
  publisher={ACM},
  doi={10.1145/3746059.3747741},
  url={https://dl.acm.org/doi/10.1145/3746059.3747741}
}

@article{sinha2026adaptive,
  title={Adaptive Query Performance Prediction for Retrieval-Augmented Generation: Bridging Retrieval Quality and Generation Relevance},
  author={Sinha, Aparajita and Chakma, Kunal},
  journal={ACM Transactions on Information Systems},
  volume={44},
  number={6},
  pages={1--56},
  year={2026},
  publisher={Association for Computing Machinery (ACM)},
  doi={10.1145/3827605},
  url={https://dl.acm.org/doi/10.1145/3827605}
}

@inproceedings{bei2026mem,
  title={Mem-Gallery: Benchmarking Multimodal Long-Term Conversational Memory for {MLLM} Agents},
  author={Bei, Yuanchen and Wei, Tianxin and Ning, Xuying and Zhao, Yanjun and Liu, Zhining and Lin, Xiao and Zhu, Yada and Hamann, Hendrik and He, Jingrui and Tong, Hanghang},
  booktitle={Proceedings of the 64th Annual Meeting of the Association for Computational Linguistics (Volume 1: Long Papers)},
  pages={40750--40784},
  year={2026},
  publisher={Association for Computational Linguistics},
  doi={10.18653/v1/2026.acl-long.1892},
  url={https://aclanthology.org/2026.acl-long.1892/}
}

@inproceedings{wang2026memory,
  title={Memory Makes the Difference: Evaluating How Different Memory Roles Shape Conversational Agents},
  author={Wang, Yuxin and Thomas, Paul and Yu, Zhiwei and Gao, Yuan and Hassanpour, Saeed and Vosoughi, Soroush and Sim, Robert and Craswell, Nick},
  booktitle={Proceedings of the 1st Workshop on Grounding Language Models: Learning Faithfully and Efficiently (GroundLM 2026)},
  pages={378--401},
  year={2026},
  publisher={Association for Computational Linguistics},
  doi={10.18653/2026.groundlm-1.30},
  url={https://aclanthology.org/2026.groundlm-1.30/}
}

@inproceedings{hu2026op,
  title={{OP}-Bench: Benchmarking Over-Personalization for Memory-Augmented Personalized Conversational Agents},
  author={Hu, Yulin and Long, Zimo and Guo, Jiahe and Sui, Xingyu and Fu, Xing and Zhao, Weixiang and Zhao, Yanyan and Qin, Bing},
  booktitle={Proceedings of the 2026 Conference on Empirical Methods in Natural Language Processing},
  pages={26770--26827},
  year={2026},
  publisher={Association for Computational Linguistics},
  doi={10.18653/2026.emnlp-main.1168},
  url={https://aclanthology.org/2026.emnlp-main.1168/}
}

@misc{xu2026hushbenchmeasuringmemoryuseboundaries,
  title={{HUSH}-Bench: Measuring Memory-Use Boundaries for Sensitive History in Conversational Agents},
  author={Xu, Lingxiang and Yang, Jiaoyun and Hu, Min and An, Ning},
  howpublished={arXiv:2606.06055},
  year={2026},
  eprint={2606.06055},
  archivePrefix={arXiv},
  primaryClass={cs.AI},
  url={https://arxiv.org/abs/2606.06055}
}

@inproceedings{lehmann2026collaborative,
  title={Collaborative Document Editing with Multiple Users and {AI} Agents},
  author={Lehmann, Florian and Shauchenka, Krystsina and Buschek, Daniel},
  booktitle={Proceedings of the 2026 CHI Conference on Human Factors in Computing Systems},
  pages={1--27},
  year={2026},
  publisher={ACM},
  doi={10.1145/3772318.3790648},
  url={https://dl.acm.org/doi/10.1145/3772318.3790648}
}

@inproceedings{xu2026efficient,
  title={Efficient Memory Alignment for Long-term Conversational Information Seeking},
  author={Xu, Qingyang and Liu, Xiao and Fang, Zhouhua and Li, Yong and Liu, Zhiwei and Lee, Vincent and Wang, Haishuai},
  booktitle={Proceedings of the 49th International ACM SIGIR Conference on Research and Development in Information Retrieval},
  pages={4291--4297},
  year={2026},
  publisher={ACM},
  doi={10.1145/3805712.3809926},
  url={https://dl.acm.org/doi/10.1145/3805712.3809926}
}

@article{DEXTCollagen,
  title={{COLLAGEN}: A collaboration manager for software interface agents},
  author={Rich, Charles and Sidner, Candace L},
  journal={User Model. User-Adapt. Interact.},
  year={1998}
}

@inproceedings{DTA0760,
  title={{AgentVerse}: Facilitating multi-agent collaboration and exploring emergent behaviors},
  author={Chen, Weize and Su, Yusheng and others},
  booktitle={ICLR},
  year={2024}
}

@article{DTA0779,
  title={Beyond Rule-Based Workflows: An Information-Flow-Orchestrated Multi-Agents Paradigm via Agent-to-Agent Communication from {CORAL}},
  author={Ren, Xinxing and Zang, Quagmire and others},
  journal={arXiv preprint},
  year={2026}
}

@article{DTA0755,
  title={{AgentRadio}: Passive Awareness for Long-Horizon Multi-Agent Collaboration},
  author={Ren, Xinxing and Zang, Qianbo and others},
  journal={arXiv preprint},
  year={2026}
}

@article{DTA0791,
  title={Complete Cyclic Subtask Graphs for Tool-Using {LLM} Agents: Flexibility, Cost, and Bottlenecks in Long-Horizon Workflows},
  author={Gharzeddine, Luay and Saab Jr, Samer},
  journal={Trans. Mach. Learn. Res.},
  year={2026}
}

@article{DTA0562,
  title={Communication-Aware Heterogeneous Graph Learning for Decentralized Multi-Human Multi-Robot Task Allocation},
  author={Yuan, Ziqin and Wang, Ruiqi and others},
  journal={arXiv preprint},
  year={2026}
}

@inproceedings{DTA0543,
  title={Adaptive task allocation in multi-human multi-robot teams under team heterogeneity and dynamic information uncertainty},
  author={Yuan, Ziqin and Wang, Ruiqi and others},
  booktitle={ICRA},
  year={2025}
}

@article{DTA0545,
  title={An approximation algorithm for a task allocation, sequencing and scheduling problem involving a human-robot team},
  author={Hari, Sai Krishna Kanth and Nayak, Abhishek and others},
  journal={IEEE Robot. Autom. Lett.},
  year={2020}
}

@inproceedings{DTA0616,
  title={Interleaved online task planning, simulation, task allocation and motion control for flexible human-robot cooperation},
  author={Darvish, Kourosh and Bruno, Barbara and others},
  booktitle={RO-MAN},
  year={2018}
}

@inproceedings{DTA0534,
  title={A task allocation framework for human multi-robot collaborative settings},
  author={Lippi, Martina and Di Lillo, Paolo and others},
  booktitle={ICRA},
  year={2023}
}

@inproceedings{DTA0521,
  title={A hierarchical finite-state machine-based task allocation framework for human-robot collaborative assembly tasks},
  author={El Makrini, Ilias and Omidi, Mohsen and others},
  booktitle={IROS},
  year={2022}
}

@inproceedings{DTA0037,
  title={Exploring the impact of proactive generative {AI} agent roles in time-sensitive collaborative problem-solving tasks},
  author={Mukhopadhyay, Anirban and Salubre, Kevin and others},
  booktitle={CHI},
  year={2026}
}

@inproceedings{DTA0038,
  title={{PeerGPT}: Probing the roles of {LLM}-based peer agents as team moderators and participants in children's collaborative learning},
  author={Liu, Jiawen and Yao, Yuanyuan and others},
  booktitle={CHI EA},
  year={2024}
}

@article{DTA0068,
  title={Worse Together: How Performance Breaks Down in Multi-User Multi-Agent Teams},
  author={Paliskara, Sahan and Namchittai, Nattaput and others},
  journal={arXiv preprint},
  year={2026}
}

@inproceedings{DTA0730,
  title={Adaptation and communication in human-robot teaming to handle discrepancies in agents’ beliefs about plans},
  author={Zhang, Yuening and Williams, Brian},
  booktitle={ICAPS},
  year={2023}
}

@article{DEXTMagentic,
  title={{Magentic-One}: A generalist multi-agent system for solving complex tasks},
  author={Fourney, Adam and Bansal, Gagan and others},
  journal={arXiv preprint},
  year={2024}
}

@inproceedings{DEXTMAST,
  title={Why do multi-agent {LLM} systems fail?},
  author={Cemri, Mert and Pan, Melissa Z and others},
  booktitle={NeurIPS},
  year={2025}
}

@article{DEXTSTEAM,
  title={Towards flexible teamwork},
  author={Tambe, Milind},
  journal={J. Artif. Intell. Res.},
  year={1997}
}

@article{DTA0066,
  title={Working with Agentic `Teammates': When a New Organizational Actor Collides with the Human Ecosystem of Work},
  author={Qadri, Rida and Denton, Remi and others},
  journal={arXiv preprint},
  year={2026}
}

@article{DTA0742,
  title={{AgentCoord}: Visually exploring coordination strategy for {LLM}-based multi-agent collaboration},
  author={Pan, Bo and Lu, Jiaying and others},
  journal={Comput. Graph.},
  year={2025}
}

@inproceedings{DTA0887,
  title={Observable and attention-directing {BDI} agents for human-autonomy teaming},
  author={Archibald, Blair and Calder, Muffy and others},
  booktitle={FMAS},
  year={2021}
}

@article{DTA0912,
  title={Teammates instead of tools: The impacts of level of autonomy on mission performance and human--agent teaming dynamics in multi-agent distributed teams},
  author={Rebensky, Summer and Carmody, Kendall and others},
  journal={Front. Robot. AI},
  year={2022}
}

@inproceedings{DTA0039,
  title={A Potential Teammate?: Understanding How Indie Game Developers Approach Generative {AI}’s Involvement in Their Small-Scale Creative Teamwork},
  author={Panchanadikar, Ruchi and Freeman, Guo},
  booktitle={CHI},
  year={2026}
}

@article{DEXTHACER,
  title={A disaster response system based on human-agent collectives},
  author={Ramchurn, Sarvapali D and Huynh, Trung Dong and others},
  journal={J. Artif. Intell. Res.},
  year={2016}
}

@inproceedings{DEXTBid,
  title={Extending Consensus-based Task Allocation Algorithms with Bid Intercession to Foster Mixed-Initiative},
  author={Guillet, Victor and Grand, Christophe and others},
  booktitle={AAMAS},
  year={2025}
}

@inproceedings{DEXTMutual,
  title={Human-robot mutual adaptation in shared autonomy},
  author={Nikolaidis, Stefanos and Zhu, Yu Xiang and others},
  booktitle={HRI},
  year={2017}
}

@article{DEXTScerri,
  title={Towards adjustable autonomy for the real world},
  author={Scerri, Paul and Pynadath, David V and others},
  journal={J. Artif. Intell. Res.},
  year={2002}
}

@article{DEXTSchurr,
  title={Towards flexible coordination of human-agent teams},
  author={Schurr, Nathan and Marecki, Janusz and others},
  journal={Multiagent Grid Syst.},
  year={2005}
}

@inproceedings{DEXTCognitive,
  title={Human operator cognitive availability aware mixed-initiative control},
  author={Petousakis, Giannis and Chiou, Manolis and others},
  booktitle={ICHMS},
  year={2020}
}

@inproceedings{DTA0644,
  title={Mixed-initiative planning and execution for multiple drones in search and rescue missions},
  author={Bevacqua, Giuseppe and Cacace, Jonathan and others},
  booktitle={ICAPS},
  year={2015}
}

@inproceedings{DTA0566,
  title={Continual collaborative planning for mixed-initiative action and interaction},
  author={Brenner, Michael},
  booktitle={AAMAS},
  year={2008}
}

@article{DNEW01,
  title={Mixed-initiative variable autonomy for remotely operated mobile robots},
  author={Chiou, Manolis and Hawes, Nick and others},
  journal={ACM Trans. Hum.-Robot Interact.},
  year={2021}
}

@inproceedings{DNEW03,
  title={Considering human's non-deterministic behavior and his availability state when designing a collaborative human-robots system},
  author={Gateau, Thibault and Chanel, Caroline P Carvalho and others},
  booktitle={IROS},
  year={2016}
}

@inproceedings{Lee_2025,
  title={{MAP: Multi-user Personalization with Collaborative LLM-powered Agents}},
  author={Lee, Christine P. and Choi, Jihye and others},
  booktitle={CHI EA},
  year={2025}
}

@inproceedings{tantithamthavorn2026rovodev,
  title={{RovoDev Code Reviewer: A Large-Scale Online Evaluation of LLM-based Code Review Automation at Atlassian}},
  author={Tantithamthavorn, Kla and Zou, Yaotian and others},
  booktitle={ICSE-SEIP},
  year={2026}
}

@article{agostini2026chatgpt,
  title={{When ChatGPT joins the team: a mixed-methods study of AI-mediated collaborative lesson design}},
  author={Agostini, Daniele and Serbati, Anna and others},
  journal={Front. Educ.},
  year={2026}
}

@inproceedings{min2023factscore,
  title={{FActScore: Fine-grained atomic evaluation of factual precision in long form text generation}},
  author={Min, Sewon and Krishna, Kalpesh and others},
  booktitle={EMNLP},
  year={2023}
}

@inproceedings{liu2023g,
  title={{G-Eval}: {NLG} evaluation using {GPT-4} with better human alignment},
  author={Liu, Yang and Iter, Dan and others},
  booktitle={EMNLP},
  year={2023}
}

@inproceedings{gou2024critic,
  title={{CRITIC: Large language models can self-correct with tool-interactive critiquing}},
  author={Gou, Zhibin and Shao, Zhihong and others},
  booktitle={ICLR},
  year={2024}
}

@inproceedings{dhuliawala2024chain,
  title={{Chain-of-verification reduces hallucination in large language models}},
  author={Dhuliawala, Shehzaad and Komeili, Mojtaba and others},
  booktitle={Findings of ACL},
  year={2024}
}

@article{tscholl2026generative,
  title={{Generative AI in simulation debriefings: an exploratory study using the Team-FIRST framework and qualitative feedback from simulation experts and learners}},
  author={Tscholl, David W and Ebensperger, Max and others},
  journal={Adv. Simul.},
  year={2026}
}

@inproceedings{sun2025bitsai,
  title={{BitsAI-CR: Automated code review via LLM in practice}},
  author={Sun, Tao and Xu, Jian and others},
  booktitle={FSE Companion},
  year={2025}
}

@inproceedings{wan2025mamm,
  title={{MAMM-Refine: A recipe for improving faithfulness in generation with multi-agent collaboration}},
  author={Wan, David and Chen, Justin and others},
  booktitle={NAACL},
  year={2025}
}

@inproceedings{amershi2019guidelines,
  title={Guidelines for human-{AI} interaction},
  author={Amershi, Saleema and Weld, Dan and others},
  booktitle={CHI},
  year={2019}
}

@article{buccinca2021trust,
  title={{To trust or to think: cognitive forcing functions can reduce overreliance on AI in AI-assisted decision-making}},
  author={Bu{\c{c}}inca, Zana and Malaya, Maja Barbara and others},
  journal={Proc. ACM Hum.-Comput. Interact.},
  year={2021}
}

@inproceedings{tufano2025deep,
  title={{Deep learning-based code reviews: A paradigm shift or a double-edged sword?}},
  author={Tufano, Rosalia and Martin-Lopez, Alberto and others},
  booktitle={ICSE},
  year={2025}
}

@article{vaccaro2024combinations,
  title={{When combinations of humans and AI are useful: A systematic review and meta-analysis}},
  author={Vaccaro, Michelle and Almaatouq, Abdullah and others},
  journal={Nat. Hum. Behav.},
  year={2024}
}

@inproceedings{chan2024chateval,
  title={{ChatEval: Towards better LLM-based evaluators through multi-agent debate}},
  author={Chan, Chi-Min and Chen, Weize and others},
  booktitle={ICLR},
  year={2024}
}

@inproceedings{kaesberg2025voting,
  title={{Voting or consensus? decision-making in multi-agent debate}},
  author={Kaesberg, Lars Benedikt and Becker, Jonas and others},
  booktitle={Findings of ACL},
  year={2025}
}

@inproceedings{madaan2023self,
  title={{Self-Refine: Iterative refinement with self-feedback}},
  author={Madaan, Aman and Tandon, Niket and others},
  booktitle={NeurIPS},
  year={2023}
}

@inproceedings{akyurek2023rl4f,
  title={{RL4F: Generating natural language feedback with reinforcement learning for repairing model outputs}},
  author={Aky{\"u}rek, Afra Feyza and Aky{\"u}rek, Ekin and others},
  booktitle={ACL},
  year={2023}
}

@article{xia2025demystifying,
  title={{Demystifying LLM-based software engineering agents}},
  author={Xia, Chunqiu Steven and Deng, Yinlin and others},
  journal={Proc. ACM Softw. Eng.},
  year={2025}
}

@inproceedings{huang2024large,
  title={{Large language models cannot self-correct reasoning yet}},
  author={Huang, Jie and Chen, Xinyun and others},
  booktitle={ICLR},
  year={2024}
}

@inproceedings{christiano2017deep,
  title={{Deep reinforcement learning from human preferences}},
  author={Christiano, Paul F and Leike, Jan and others},
  booktitle={NeurIPS},
  year={2017}
}

@inproceedings{sharma2026feedback,
  title={{Feedback by design: Understanding and overcoming user feedback barriers in conversational agents}},
  author={Sharma, Nikhil and Zhang, Zheng and others},
  booktitle={CHI},
  year={2026}
}

@inproceedings{shinn2023reflexion,
  title={{Reflexion: Language agents with verbal reinforcement learning}},
  author={Shinn, Noah and Cassano, Federico and others},
  booktitle={NeurIPS},
  year={2023}
}

@inproceedings{zhao2024expel,
  title={{ExpeL: LLM agents are experiential learners}},
  author={Zhao, Andrew and Huang, Daniel and others},
  booktitle={AAAI},
  year={2024}
}

@inproceedings{madaan2022memory,
  title={{Memory-assisted prompt editing to improve GPT-3 after deployment}},
  author={Madaan, Aman and Tandon, Niket and others},
  booktitle={EMNLP},
  year={2022}
}

@inproceedings{fu2024autoguide,
  title={{AutoGuide: Automated generation and selection of context-aware guidelines for large language model agents}},
  author={Fu, Yao and Kim, Dong-Ki and others},
  booktitle={NeurIPS},
  year={2024}
}

%




\onecolumn
\appendices

\section{Selected Code and Data Resources}
\label{app:open-source-resources}

Table~\ref{tab:open-source-resources} summarizes selected code implementations, datasets, and benchmarks associated with the mechanisms reviewed in Sections~\ref{sec:sharing}--\ref{sec:f-results-verification}, and identifies the studies that evaluated the listed methods on those resources.
\begin{table}[!ht]
\centering
\caption{Selected Code and Data Resources for Multi-User Collaboration and Governance}
\label{tab:open-source-resources}
\footnotesize
\setlength{\tabcolsep}{4pt}
\renewcommand{\arraystretch}{1.15}
\newcommand{\SurveyResourceMark}[1]{%
  \ifcsname hyperlink\endcsname
    \hyperlink{survey-resource-#1}{\textsuperscript{#1}}%
  \else
    \textsuperscript{#1}%
  \fi}
\newcommand{\SurveyResourceNote}[2]{%
  \noindent
  \ifcsname hypertarget\endcsname
    \hypertarget{survey-resource-#1}{\textsuperscript{#1}}%
  \else
    \textsuperscript{#1}%
  \fi\enspace\url{#2}\par}
\begin{tabular}{@{}p{.15\textwidth}p{.30\textwidth}p{.19\textwidth}p{.31\textwidth}@{}}
\hline
\raggedright \textbf{Method} & \raggedright \textbf{Method description} & \raggedright
\textbf{Dataset / benchmark} & \raggedright \textbf{Dataset / benchmark description} \tabularnewline
\hline
\raggedright PEOPLEJOIN (Reactive)\SurveyResourceMark{1} &
\raggedright Decides whom to contact and what to ask as teammates provide new information~\cite{jhamtani2025llm}. &
\raggedright PEOPLEJOIN-QA\SurveyResourceMark{2} &
\raggedright Tests tabular question answering when evidence is distributed across simulated teammates. \tabularnewline
\hline
\raggedright iAgents\SurveyResourceMark{3} &
\raggedright Lets each person's agent retrieve local evidence and exchange relevant clues with other agents~\cite{liu2024autonomous}. &
\raggedright InformativeBench\SurveyResourceMark{4} &
\raggedright Tests information retrieval, reasoning, and scheduling when collaborators hold different information. \tabularnewline
\hline
\raggedright SpeakerMem-R1\SurveyResourceMark{5} &
\raggedright Retrieves evidence from speaker-attributed messages and derived person- and group-level memories~\cite{zheng2026speakermem}. &
\raggedright GroupMemBench\SurveyResourceMark{6}, EverMemBench\SurveyResourceMark{7} &
\raggedright GroupMemBench tests group-history QA. EverMemBench tests recall and reasoning over evolving multi-party conversations~\cite{yang2026groupmembench,hu2026evaluating}. \tabularnewline
\hline
\raggedright Need-to-Know\SurveyResourceMark{8} &
\raggedright Rewrites queries before delegation to preserve task-essential details and remove unnecessary sensitive content~\cite{huang-etal-2026-need}. &
\raggedright DelegateCI-Bench\SurveyResourceMark{9} &
\raggedright Labels sensitive spans by task necessity to evaluate disclosure and preservation of essential information. \tabularnewline
\hline
\raggedright Habermas Machine\SurveyResourceMark{10} &
\raggedright Ranks candidate group statements by predicted member preferences and revises them using member critiques~\cite{tessler2024ai}. &
\raggedright Habermas Machine data\SurveyResourceMark{11} &
\raggedright Deliberation prompts, individual opinions, candidate group statements, and human feedback for training and evaluation. \tabularnewline
\hline
\raggedright SimpleMem\SurveyResourceMark{12} &
\raggedright Compresses dialogue into indexed memory units and consolidates related entries~\cite{liu2026simplemem}. &
\raggedright GroupMemBench\SurveyResourceMark{6} &
\raggedright The Org-Agent study uses this group-history QA benchmark to evaluate SimpleMem on cross-user memory and knowledge use~\cite{zhuang2026org}. \tabularnewline
\hline
\raggedright ChatDev\SurveyResourceMark{13} &
\raggedright Coordinates design, coding, and testing through role-specific dialogues and artifact handoffs~\cite{qian2024chatdev}. &
\raggedright SRDD\SurveyResourceMark{14} &
\raggedright Software requirement prompts spanning education, work, daily life, games, and creative tools. \tabularnewline
\hline
\raggedright ADaPT\SurveyResourceMark{15} &
\raggedright Recursively decomposes tasks when a single executor cannot complete them~\cite{prasad2023adapt}. &
\raggedright WebShop\SurveyResourceMark{16} &
\raggedright Interactive shopping tasks that require searching and selecting products under user-specified constraints. \tabularnewline
\hline
\raggedright AgentRadio\SurveyResourceMark{17} &
\raggedright Delivers teammates' messages in the background so agents can incorporate new findings during execution~\cite{DTA0755}. &
\raggedright SWE-Atlas QnA\SurveyResourceMark{18} &
\raggedright Read-only codebase questions over production repositories, scored against task-specific answer rubrics. \tabularnewline
\hline
\raggedright Magentic-One\SurveyResourceMark{19} &
\raggedright Uses a progress ledger to detect stalls, revise plans, and select the next specialist agent~\cite{DEXTMagentic}. &
\raggedright AssistantBench\SurveyResourceMark{20} &
\raggedright Realistic web tasks that require finding information across pages and synthesizing answers. \tabularnewline
\hline
\end{tabular}

\vspace{4pt}
\begin{minipage}{\textwidth}
\raggedright
\footnotesize
Method--benchmark pairings follow the evaluations reported in the cited studies.
\par\smallskip
\begin{minipage}[t]{.44\linewidth}
\raggedright\scriptsize
\SurveyResourceNote{1}{https://github.com/microsoft/peoplejoin}
\SurveyResourceNote{2}{https://github.com/microsoft/peoplejoin/tree/main/data}
\SurveyResourceNote{3}{https://github.com/thunlp/iAgents}
\SurveyResourceNote{4}{https://github.com/thunlp/iAgents/tree/main/data}
\SurveyResourceNote{5}{https://github.com/2022hpsk/SpeakerMemR1}
\SurveyResourceNote{6}{https://github.com/UCSB-NLP-Chang/GroupMemBench}
\SurveyResourceNote{7}{https://github.com/EverMind-AI/EverMemBench}
\SurveyResourceNote{8}{https://github.com/QianFan625/Need2know}
\SurveyResourceNote{9}{https://huggingface.co/datasets/Qianfan625/DelegateCI}
\SurveyResourceNote{10}{https://github.com/google-deepmind/habermas_machine}
\end{minipage}\hfill%
\begin{minipage}[t]{.54\linewidth}
\raggedright\scriptsize
\SurveyResourceNote{11}{https://zenodo.org/records/13821140}
\SurveyResourceNote{12}{https://github.com/aiming-lab/SimpleMem}
\SurveyResourceNote{13}{https://github.com/OpenBMB/ChatDev/tree/chatdev1.0}
\SurveyResourceNote{14}{https://github.com/OpenBMB/ChatDev/tree/chatdev1.0/SRDD}
\SurveyResourceNote{15}{https://github.com/archiki/ADaPT}
\SurveyResourceNote{16}{https://github.com/princeton-nlp/WebShop}
\SurveyResourceNote{17}{https://github.com/Coral-Protocol/AgentRadio}
\SurveyResourceNote{18}{https://huggingface.co/datasets/ScaleAI/SWE-Atlas-QnA}
\SurveyResourceNote{19}{https://github.com/microsoft/autogen/tree/v0.4.4/python/packages/autogen-magentic-one}
\SurveyResourceNote{20}{https://huggingface.co/datasets/AssistantBench/AssistantBench}
\end{minipage}
\end{minipage}
\end{table}

\clearpage
\section{Comparison of Representative Approaches}
\label{app:mechanism-comparison}

Table~\ref{tab:mechanism-comparison} illustrates how mechanisms relate to the six themes in Sections~\ref{sec:sharing}--\ref{sec:f-results-verification}. Table~\ref{tab:core-evidence} groups studies by evaluation setting and reports selected findings. Here, we classify each mechanism by the collaborative functions it supports.

\begin{table}[!ht]
\centering
\caption{Selected Mechanisms Across the Six Collaborative Themes}
\label{tab:mechanism-comparison}
\small
\setlength{\tabcolsep}{3pt}
\renewcommand{\arraystretch}{1.45}
\newcommand{\ThemeMark}{\ensuremath{\bullet}}
\begin{tabular*}{\linewidth}{@{\extracolsep{\fill}}p{0.166\linewidth}p{0.282\linewidth}ccccccp{0.195\linewidth}@{}}
\hline
\raggedright\textbf{Approach} & \raggedright\textbf{Mechanism compared} &
\textbf{III} & \textbf{IV} & \textbf{V} & \textbf{VI} & \textbf{VII} & \textbf{VIII} &
\raggedright\textbf{Evaluation setting}\tabularnewline
\hline
\raggedright MUCA~\cite{mao2024multi} &
\raggedright Selects when to respond, whom to address, and what to say. &
\ThemeMark & & & & & &
\raggedright Small-group discussions with human participants\tabularnewline
\hline
\raggedright Reactive on PEOPLEJOIN~\cite{jhamtani2025llm} &
\raggedright Adapts follow-up questions to information gathered from users. &
\ThemeMark & & & & & &
\raggedright Question answering with simulated users\tabularnewline
\hline
\raggedright GroupGPT~\cite{shen2026groupgpttokenefficientprivacypreservingagentic} &
\raggedright Gates replies locally and processes sensitive content before cloud generation. &
\ThemeMark & & & & \ThemeMark & &
\raggedright Annotated group chats and system tests\tabularnewline
\hline
\raggedright ProACT~\cite{yang2026proact} &
\raggedright Detects coordination breakdowns and selects an intervention or stays silent. &
\ThemeMark & & & \ThemeMark & & &
\raggedright Offline evaluation of dialogue turns\tabularnewline
\hline
\raggedright SpeakerMem-R1~\cite{zheng2026speakermem} &
\raggedright Links speaker-labeled messages to individual and group memory records. &
& \ThemeMark & & & & &
\raggedright Multi-party dialogue memory benchmarks\tabularnewline
\hline
\raggedright Org-Agent~\cite{zhuang2026org} &
\raggedright Orders subtasks by dependency and uses cross-user memory and access constraints during execution. &
& \ThemeMark & \ThemeMark & \ThemeMark & \ThemeMark & &
\raggedright MUSES-Bench and GroupMemBench\tabularnewline
\hline
\raggedright AutoGen~\cite{wu2023autogen} &
\raggedright Coordinates tool use and code execution through agent conversations. &
\ThemeMark & & & \ThemeMark & & &
\raggedright Example applications including coding tasks\tabularnewline
\hline
\raggedright MetaGPT~\cite{hong2024metagpt} &
\raggedright Divides work among roles and passes structured artifacts between stages. &
\ThemeMark & & \ThemeMark & \ThemeMark & & &
\raggedright Software engineering benchmarks\tabularnewline
\hline
\raggedright Habermas Machine~\cite{tessler2024ai} &
\raggedright Revises a group statement in response to members' critiques. &
\ThemeMark & & & & & \ThemeMark &
\raggedright Human group deliberation\tabularnewline
\hline
\end{tabular*}

\smallskip
\begin{minipage}{\linewidth}
\footnotesize
\textit{Reading the table.} III = information sharing, IV = team memory, V = planning, VI = execution and coordination, VII = privacy and permissions, VIII = verification and feedback.
A dot marks a theme explicitly addressed by the mechanism described in that row. A blank leaves coverage unassessed. The marks do not indicate performance or evidence of benefit to human teams.
\end{minipage}
\end{table}

GroupGPT and ProACT both make intervention decisions, but the decisions have different consequences. GroupGPT controls what reaches a cloud model, whereas ProACT selects a response to a coordination breakdown. Evaluating the former calls for tracing what information leaves the device. Evaluating the latter calls for checking whether the intervention helps members resume their work. Response quality alone cannot answer either question.

SpeakerMem-R1 and Org-Agent illustrate why memory and planning require separate checks. A system may retrieve the right statement and identify its speaker yet still schedule a task on the basis of an unapproved proposal. When decisions rest on prior commitments, checks should verify that the plan respects the retrieved record's authority and current status.

\end{document}